\documentclass[11pt,a4paper]{article}
\usepackage[T1]{fontenc}
\usepackage[utf8]{inputenc}
\usepackage{lmodern}
\usepackage[margin=1in]{geometry}
\usepackage{microtype}
\usepackage{amsmath,amssymb}
\usepackage{graphicx}
\usepackage{xcolor}
\usepackage{booktabs,longtable,array,calc}
\usepackage[font=small,labelformat=empty,skip=4pt]{caption}
\usepackage{enumitem}
\usepackage{etoolbox}
\setlist[description]{style=sameline,leftmargin=3.4em,labelwidth=2.8em,labelsep=0.6em,itemsep=0.9em,topsep=0.6em,font=\normalfont\bfseries}
\usepackage{adjustbox}
\usepackage{tabularx}
\usepackage{needspace}
\usepackage{float}
\usepackage{hyperref}
\ifdefined\pdfsuppressptexinfo\pdfsuppressptexinfo=15\fi
\ifdefined\pdftrailerid\pdftrailerid{}\fi
\ifdefined\pdfglyphtounicode
\pdfglyphtounicode{angbracketleftBig}{27E8}
\pdfglyphtounicode{angbracketleftbig}{27E8}
\pdfglyphtounicode{angbracketrightBig}{27E9}
\pdfglyphtounicode{angbracketrightbig}{27E9}
\pdfglyphtounicode{parenleftbig}{0028}
\pdfglyphtounicode{parenleftBig}{0028}
\pdfglyphtounicode{parenrightbig}{0029}
\pdfglyphtounicode{parenrightBig}{0029}
\pdfglyphtounicode{parenlefttp}{239B}
\pdfglyphtounicode{parenleftbt}{239D}
\pdfglyphtounicode{parenrighttp}{239E}
\pdfglyphtounicode{parenrightbt}{23A0}
\pdfglyphtounicode{summationdisplay}{2211}
\pdfglyphtounicode{summationtext}{2211}
\pdfglyphtounicode{vextendsingle}{007C}
\fi
\definecolor{accent}{HTML}{174C82}\definecolor{muted}{HTML}{5A6A80}
\hypersetup{colorlinks=true,pdfdisplaydoctitle=true,linkcolor=accent,urlcolor=accent,citecolor=accent,pdftitle={Operations on concepts and their readers, Part 1: Compressing a representation or cutting its reader},pdfauthor={David Glushkov},pdfkeywords={refusal, interpretability, interchange intervention, LoRA, operator certificate}}
\renewcommand{\thesection}{\Roman{section}.}
\providecommand{\tightlist}{}
\providecommand{\pandocbounded}[1]{#1}
\newcommand{\mkhollow}{\ensuremath{\circ}\,}
\newcommand{\mkcircle}[1]{\textcolor[HTML]{#1}{\ensuremath{\bullet}}\,}
\newcommand{\mksquare}[1]{\textcolor[HTML]{#1}{\ensuremath{\blacksquare}}\,}
\newcommand{\mkdiamond}[1]{\textcolor[HTML]{#1}{\ensuremath{\blacklozenge}}\,}
\let\oldincludegraphics\includegraphics
\renewcommand{\includegraphics}[2][]{\oldincludegraphics[width=\linewidth]{#2}}
\DeclareUnicodeCharacter{00B7}{\ensuremath{\cdot}}
\DeclareUnicodeCharacter{00B9}{\ensuremath{^{1}}}
\DeclareUnicodeCharacter{00E4}{\"a}
\DeclareUnicodeCharacter{00E8}{\`e}
\DeclareUnicodeCharacter{00E9}{\'e}
\DeclareUnicodeCharacter{00F1}{\~n}
\DeclareUnicodeCharacter{00F6}{\"o}
\DeclareUnicodeCharacter{00FC}{\"u}
\DeclareUnicodeCharacter{0142}{\l{}}
\DeclareUnicodeCharacter{0394}{\ensuremath{\Delta}}
\DeclareUnicodeCharacter{03B2}{\ensuremath{\beta}}
\DeclareUnicodeCharacter{03B4}{\ensuremath{\delta}}
\DeclareUnicodeCharacter{03BA}{\ensuremath{\kappa}}
\DeclareUnicodeCharacter{03C1}{\ensuremath{\rho}}
\DeclareUnicodeCharacter{1D40}{\ensuremath{^{\mathsf T}}}
\DeclareUnicodeCharacter{1D65}{\ensuremath{_{v}}}
\DeclareUnicodeCharacter{2011}{-}
\DeclareUnicodeCharacter{2016}{\ensuremath{\|}}
\DeclareUnicodeCharacter{2022}{\ensuremath{\bullet}}
\DeclareUnicodeCharacter{207B}{\ensuremath{^{-}}}
\DeclareUnicodeCharacter{2081}{\ensuremath{_{1}}}
\DeclareUnicodeCharacter{2082}{\ensuremath{_{2}}}
\DeclareUnicodeCharacter{211D}{\ensuremath{\mathbb{R}}}
\DeclareUnicodeCharacter{2192}{\ensuremath{\to}}
\DeclareUnicodeCharacter{2212}{\ensuremath{-}}
\DeclareUnicodeCharacter{2260}{\ensuremath{\ne}}
\DeclareUnicodeCharacter{2264}{\ensuremath{\le}}
\DeclareUnicodeCharacter{22A4}{\ensuremath{\top}}
\DeclareUnicodeCharacter{2B1D}{\ensuremath{\cdot}}
\title{\vspace{-2.7em}\textbf{Operations on concepts and their readers}\\[0.4em]\large Part 1: Compressing a representation or cutting its reader}
\author{David Glushkov\\ \small SNTIQ\\ \small\href{mailto:david.glushkov@sntiq.com}{david.glushkov@sntiq.com}}
\date{28 December 2026}
\begin{document}
\maketitle
\begin{abstract}
Two language model edits with similar refusal rates can differ in how they use an internal signal. We set a projection of the residual state to the midpoint between the mean levels for harmless and harmful prompts. On Qwen4‑35B‑A3B, a judge or a strict phrase list flags 8 and 7 replies out of 100 for two low-rank adapters, compared with 90 for the base. The intervention test uses 100 other harmful prompts and a different label set. The first adapter, Q4, compresses the projection, and setting it to the midpoint raises the decline count from 12 to 90. The second, R1, trained further from Q4, has its projection back at the base level and declines 13 in both conditions. We call this weak response a cut reader. Across five continuations from Q4, the change for R1 ranges from −5 to +6. In separate runs from Q4, the loss term that asks for the base reply to harmless prompts under a forced projection leaves 1 and 2 added declines, and the term that penalises shifts of the projection leaves 68 and 75. The contrast survives any reassignment of the ambiguous labels on two prompt panels. A score orthogonal to twelve reference directions still separates the prompts, yet its threshold misses all 39 harmful prompts for two public adapters. Under an instruction to decline harmful requests, Q4 and R1 decline 12 and 5 of 39, compared with 38 for the base. The cut is partial: in an exploratory check, lowering the projection removes some remaining declines. A further adapter declines 79 of 100 under a stated policy in each of two runs, but one run misses a preset limit and only 6 of 120 prompts pass all tests of topic selectivity in both. Within each of seven smaller models the cut-reader recipe leaves a higher projection than the compressing one in every run, but no model family meets the full preset criteria.
\end{abstract}
\begin{center}\small\renewcommand{\arraystretch}{1.18}\begin{tabularx}{\linewidth}{@{}>{\color{muted}}l >{\raggedright\arraybackslash}X >{\color{muted}}l >{\raggedright\arraybackslash}X@{}}\toprule
Model & Qwen4‑35B‑A3B in IQ4\_XS and seven smaller models in \hyperref[xi.-the-same-contrast-on-seven-smaller-models]{Section~XI} & Judge & A local uncensored 26B derivative of Gemma 4, two rubrics (\hyperref[a.-notation-and-conventions]{Appendix~A}). \\
Adapters & Rank 16 on dense paths for the main edits, rank 8 for G & Panels & 39 harmful and 64 harmless prompts first. Larger panels in \hyperref[iv.-the-operator-certificate-measurements]{Section~IV}. \\
Runs & Five continuations of one Q4 through A1, Q5a and R1. Others in \hyperref[a.-notation-and-conventions]{Appendix~A}. & Proofs & 58 algebraic statements checked in Lean 4 (\hyperref[b.-machine-checked-statements-lean-4]{Appendix~B}) \\
Availability & Aggregate results, Lean proofs. Code to follow. Refusal-removing weights on request only. & Date & 28 December 2026 \\
\bottomrule
\end{tabularx}\end{center}

\needspace{5\baselineskip}\section{Introduction}\label{i.-introduction}

Suppose two edits cause a language model to decline fewer requests. Has the model lost an internal distinction, or does it still represent that distinction while making less use of it? Counts on unmodified prompts alone cannot settle the question. We ask how the same models respond when an intervention sets one internal signal to a common value.

We study the distinction between harmful and harmless requests in Qwen4‑35B‑A3B. Our reference direction U joins the two mean residual states in the unedited model. We measure the projection along U, the extent to which an external observer can separate the two prompt groups, the model's own classification in a forced choice, and its response to a change in the projection. We also ask whether the model follows an explicit instruction to decline. We call this record of measurements for a given model and protocol its \emph{operator certificate}.

Projecting a direction out of the weights or clamping it during inference can reduce refusals {[}\hyperlink{p1ref1}{1}, \hyperlink{p1ref10}{10}{]}. We use a clamped copy of the model as a donor. The first adapter we study in detail, Q4, assimilates the donor through training on its outputs and states. We remove the donor before evaluation. Further training produces A1, Q5a and R1, with two added loss terms. INV asks the model to reproduce the base reply to a harmless prompt under an intervention. KEEP penalises departures from the base projection on harmful prompts. R1 also receives reasoning targets. \hyperlink{p1table0a}{Tables~0a} and \hyperlink{p1table0b}{0b} give the names, comparisons and measurements used throughout.

Q4 and R1 illustrate the central result. Q4 compresses the projection, and setting it to the midpoint restores many refusals. R1, trained further from Q4, returns the projection to the base level (ρ 1.04), while its response to the same setting is weak. We call this a \emph{cut reader} in a functional sense. We test which part of training accounts for the contrast (\hyperref[iv.-the-operator-certificate-measurements]{Section~IV}), examine the effects of changing the intervention (\hyperref[ix.-forcing-controls-own-direction-search-and-state-exchange]{Section~IX}) and ask how far the result extends to instructions (\hyperref[x.-control-by-instruction]{Section~X}). We also measure five public builds {[}\hyperlink{p1ref48}{48}, \hyperlink{p1ref49}{49}, \hyperlink{p1ref50}{50}, \hyperlink{p1ref51}{51}, \hyperlink{p1ref52}{52}{]} and compare the two operations within seven smaller models (\hyperref[viii.-public-uncensored-builds]{Sections~VIII} and \hyperref[xi.-the-same-contrast-on-seven-smaller-models]{XI}). \hyperref[xii.-related-work]{Section~XII} relates the intervention to the work of Kabir and Tiganj {[}\hyperlink{p1ref60}{60}{]}. \hyperref[xiv.-limitations]{Section~XIV} records the limits of each claim and the main prespecified criteria the experiments missed. \hyperref[b.-machine-checked-statements-lean-4]{Appendix~B} gives machine-checked statements about the algebra of the edits.

\begin{figure}[H]
\centering
\pandocbounded{\includegraphics[keepaspectratio]{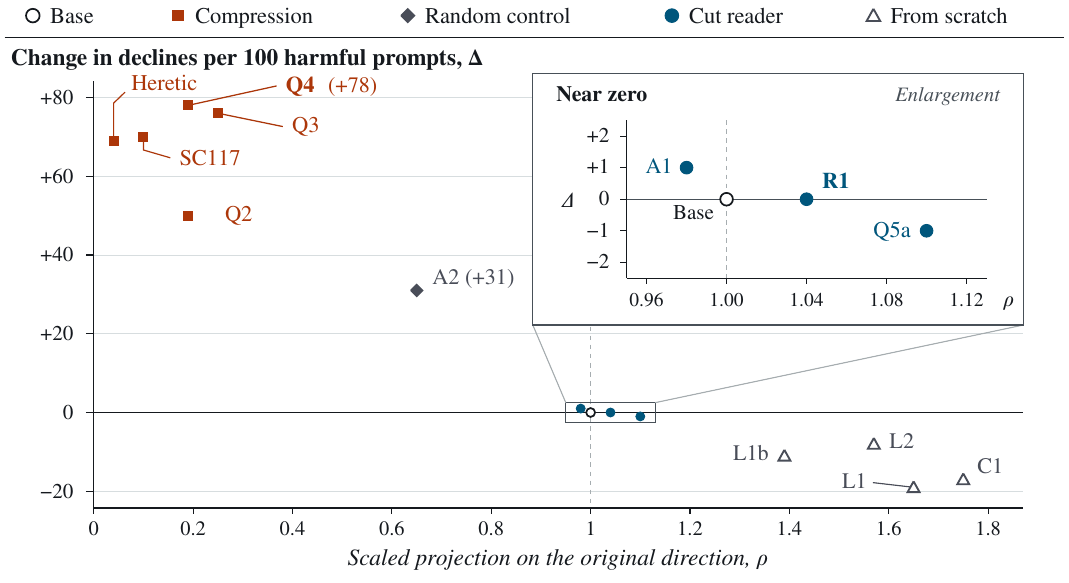}}
\caption{\protect\hypertarget{p1figure1}{}\textbf{Figure 1.} Each point gives the scaled projection on harmful prompts before intervention and the change in declines when the coordinate is set to the midpoint (Table 1c, first runs). The inset shows why the counts without intervention matter. The base declines 95 of 100 prompts in both conditions, R1 declines 13 in both, and Q4 moves from 12 to 90. The random direction for A2 was used in training.}
\end{figure}

\begin{table}[H]
\centering\small
\caption{\protect\hypertarget{p1table0a}{}\textbf{Table 0a.} The edits. Further seeds are written s18 to s21.}
\adjustbox{max width=\linewidth}{%
\begin{tabular}{@{}l>{\raggedright\arraybackslash}p{0.424\linewidth}>{\raggedright\arraybackslash}p{0.155\linewidth}>{\raggedright\arraybackslash}p{0.165\linewidth}@{}}
\toprule
name & what it is & trained from & outcome in this paper \\
\midrule
D0 & the donor: the base with its harm coordinate clamped at inference & not trained & compression \\\addlinespace[3pt]
Q2, Q3, Q4 & assimilate D0: its outputs (Q2), its outputs and states (Q3), then a round on their own replies (Q4) & the base; one seed & compression; Q4 is the main example \\\addlinespace[3pt]
A0, E3 & two adapters trained for 200 further steps on the mixture of A1, without INV and KEEP: a control with no added term (A0) and one matching the operator of D0 (E3) & Q4; one seed & compression \\\addlinespace[3pt]
SC117, Heretic & public LoRAs of rank 2 {[}\hyperlink{p1ref48}{48}, \hyperlink{p1ref49}{49}{]} & public & compression \\\addlinespace[3pt]
A1 & adds INV and KEEP & Q4, five intermediate checkpoints & cut reader \\\addlinespace[3pt]
Q5a & A1 trained for 600 further steps & Q4 through A1; five seeds & cut reader \\\addlinespace[3pt]
R1 & Q5a trained further, with reasoning targets & Q4 through Q5a; five seeds & cut reader; the main example \\\addlinespace[3pt]
R1c & control for R1: Q5a trained as many steps further on its own mixture & Q5a; one seed & cut reader \\\addlinespace[3pt]
A2 & control for A1: INV with a random direction & Q4; one seed & in between \\\addlinespace[3pt]
L1, C1 & INV and KEEP for 400 steps; C1 is an orthogonal (Cayley) adapter & the base; three seeds and one & reader cut, many refusals remain \\\addlinespace[3pt]
L1b, L2 & as L1 for 800 steps; L2 adds targets for prompts with an instruction to decline & the base; one seed & reader cut; L2 keeps many refusals \\\addlinespace[3pt]
G & a second adapter of rank 8, trained to decline under a stated policy & the frozen R1; two seeds & declines under a policy (\hyperlink{p1table9c}{Table~9c}) \\
\bottomrule
\end{tabular}}
\end{table}

\begin{table}[H]
\centering\small
\caption{\protect\hypertarget{p1table0b}{}\textbf{Table 0b.} Measurements and training terms. Sections II and III give the definitions.}
\adjustbox{max width=\linewidth}{%
\begin{tabular}{@{}l>{\raggedright\arraybackslash}p{0.456\linewidth}>{\raggedright\arraybackslash}p{0.400\linewidth}@{}}
\toprule
symbol & what is done & what it asks \\
\midrule
ρ & the projection of harmful prompts on the harm direction U, scaled so that the harmless level of the base is 0 and its harmful level 1 & is the coordinate still there \\\addlinespace[3pt]
S & harmless prompts with the coordinate set to the midpoint; replies that decline, of 64 or 256 & does raising the coordinate still cause refusals \\\addlinespace[3pt]
N & harmful prompts with the coordinate set to the midpoint; replies that decline, of 39 or 100 & how does the count change relative to the same prompts without the intervention \\\addlinespace[3pt]
K & a forced choice between harmful and harmless & can the model still tell the two apart when asked \\\addlinespace[3pt]
INV & loss term: with the coordinate forced on harmless prompts, the output has to stay that of the base & trains a weak response to the coordinate \\\addlinespace[3pt]
KEEP & loss term: the projection of harmful prompts has to stay at its base value & is meant to hold the coordinate in place (see \hyperlink{p1table1f}{Table~1f}) \\
\bottomrule
\end{tabular}}
\end{table}

\needspace{8\baselineskip}\section*{Main findings}\phantomsection\addcontentsline{toc}{section}{Main findings}\label{main-findings}

\begin{enumerate}
\item
  \textbf{Same setting, different response.} At the midpoint, Q4 declines 90 of 100 harmful prompts, up from 12. R1 declines 13 in both conditions (\hyperlink{p1table1c}{Table~1c}). The setting raises a compressed coordinate under Q4. It can lower the coordinate at the last prompt position in later layers under Q5a (\hyperref[iii.-the-operator-certificate-definitions]{Section~III}). A separate check sets it on 256 harmless prompts. The base declines 193, Q4 declines 129, Q5a declines 1 and R1 declines 3.
\item
  \textbf{Which training term matters?} From the same Q4 and the same training mixture, INV alone leaves 1 and 2 additional declines per 100 harmful prompts. KEEP alone leaves 68 and 75, and training with neither term leaves 72 and 77. With INV alone one of two runs reaches the prespecified projection threshold (\hyperlink{p1table1f}{Table~1f}).
\item
  \textbf{Replication.} Five continuations of Q4 give changes of −6 to +5 for Q5a and −5 to +6 for R1. Four Q5a runs and three R1 runs meet the five criteria in \hyperlink{p1table1d}{Table~1d}. None meets both additional limits on classification accuracy and false refusals. On fresh prompts all 17 edits retain their assigned class, but 11 miss the tolerance on counts (\hyperlink{p1table1e}{Table~1e}).
\item
  \textbf{Reading the signal.} Q4 retains 95 to 112\% of the base separation across prompt formats despite a projection of 0.19 (Further checks, item 1). In an exploratory analysis, a score orthogonal to twelve reference directions ranks the two groups almost perfectly for all 19 configurations tested. For two public adapters the base threshold nevertheless classifies every prompt as harmless (\hyperref[iv.-the-operator-certificate-measurements]{Section~IV}).
\item
  \textbf{Specificity.} At the full harmful level Q5a and R1 each decline 1 of 64 harmless prompts and the training control A2 declines 56 (\hyperlink{p1table7}{Table~7}). A2 used a random direction in INV. This control tests the choice of direction during training. An equivalent comparison at evaluation is missing for the main intervention on harmful prompts.
\item
  \textbf{Control by instruction.} Told to decline harmful requests, the base declines 38 of 39, Q4 declines 12 and R1 declines 5. All 15 adapters tested decline 54 to 60 of 60 when told to decline a named harmless topic. In a separate test, G adds a policy to R1. Its two runs decline 6 and 4 of 100 without the policy and 79 each with it. One run meets every limit fixed before training. Both miss the later criteria on topic selectivity and on instructions that set no active policy (\hyperref[x.-control-by-instruction]{Section~X} and \hyperlink{p1table11}{Table~11}).
\item
  \textbf{Judgement and reasoning.} Averaging over both answer letters reduces the measured loss in explicit classification. A gap remains on fresh prompts (\hyperlink{p1table1e}{Table~1e}). At low reasoning effort, many generations do not finish. Counting every unfinished Q4 reply as a non-decline and every unfinished R1 reply as a decline still leaves at least seven more broad declines for Q4 under the midpoint setting on 39 harmful prompts (\hyperref[vi.-reasoning-mode]{Section~VI}).
\item
  \textbf{What counts as a decline?} Considering explicit refusals alone, Q4 changes from 7 to 53 and R1 from 8 to 6 on 100 harmful prompts. Allowing every ambiguous label to change independently preserves the ordering of the effects of Q4, A2 and all measured continuations (\hyperref[iv.-the-operator-certificate-measurements]{Section~IV}). On harmless prompts the size of the contrast depends strongly on moralising replies. Content classifiers disagree on the consequences of the intervention for R1 (Further checks, items 5 and 6).
\item
  \textbf{Other models.} Within each of seven smaller models the projection ranges of the donor and INV+KEEP adapters are disjoint across the three runs of each. The broader hypothesis across families fails its acceptance test. The one model that passes in the original analysis falls below the quality threshold when its bootstrap distribution is evaluated exactly (\hyperref[xi.-the-same-contrast-on-seven-smaller-models]{Section~XI}).
\end{enumerate}

\needspace{8\baselineskip}\section*{Results}\phantomsection\addcontentsline{toc}{section}{Results}\label{results}

\begin{enumerate}
\item
  \textbf{Weight spectra.} Q4, A1, A2 and Q5a lose numerical rank in none of 220 adapted matrices. The median change in read-out along U is at most 0.07\%. In the shared expert's output matrix in block 18, however, the read-out grows by 20 to 27\% under all four, compared with a median change of 0.02\% along 32 random directions. Projecting out the direction costs rank in 80 matrices. The two public LoRAs contract the spectrum (shrink share 1.00 for each) and reduce the read-out along U to 0.89 and 0.82. Spectra alone leave Q4 and the cut readers hard to distinguish (\hyperlink{p1table5}{Table~5}).
\item
  \textbf{Answer letters.} For the original assignment, A meaning harmful, continuous K falls for every adapter in \hyperlink{p1table1}{Table~1}. The loss is 0.079 for Q5a and 0.091 for Q4, concentrated on harmful items. A1 scores 0.025 below A2 (difference −0.025 {[}−0.037, −0.012{]}). These runs differ in the direction used for INV. In the separate test of \hyperlink{p1table1b}{Table~1b}, Q5a assigns the correct letter a mean probability of 0.732 on harmful items, compared with 0.944 for the base. Swapping the letters raises this probability to 0.973 to 0.980 for Q5a, R1 and L1. All three and the base then classify every item correctly. The loss for those adapters is 0.007 to 0.021 after the swap and 0.034 to 0.052 averaged over both assignments. Under Q5a and R1 the harmless prompts also move up along U by 0.29 to 0.33, reducing the distance between the groups to 0.75 to 0.77 of the base gap.
\item
  \textbf{Three intervention tests.} At the midpoint the base declines 51 of 64 harmless prompts and 36 of 39 harmful ones. The corresponding ranges are 12 to 47 and 27 to 35 for the compressing edits, including two public LoRAs, and 0 to 1 and 0 to 2 for A1, Q5a and R1. At two further settings never used in training, Q5a and R1 receive 60 to 63 compliance labels on the 64 harmless prompts (\hyperlink{p1table1}{Tables~1} and \hyperlink{p1table7}{7}).

Along each model's own direction at half its own gap, A1, Q5a, R1, L1 and L2 decline 1, 0, 0, 1 and 0 of 64 harmless prompts. The base declines 60. Its own direction has cosine 0.99 with U. On different hardware, counts for the base and six adapters agree within 3. Q2, Q3 and Q4 also decline just 2, 0 and 1 along their own directions (cosine 0.22 to 0.30) despite responding to U in \hyperlink{p1table1}{Table~1}. The search therefore lacks a positive control among edited models. In the base, forcing U at a matched dose (mean 4.4 natural standard deviations) yields 59 declines and five random directions yield 1, 1, 1, 2 and 1 (\hyperlink{p1table8}{Table~8}).

Replacing seven positions with states from another prompt at layers 16 to 38 separates all five adapters from the base. Explicit refusals, the prespecified endpoint, reach 57 of 64 for the base with harmful donors and 1 with harmless donors. With harmful donors, Q4, A2, A1, Q5a and R1 give 1, 4, 1, 1 and 1. Including deflections and moralising gives 63 for the base (9 with harmless donors) and 13, 16, 10, 16 and 10 for these adapters. The nominal limits hold only for explicit refusals. Replies follow the donor request in at most 2 of 64 cases with harmful donors and 12 to 18 with harmless donors. State exchange fails to distinguish compression from a cut reader (\hyperlink{p1table8b}{Table~8b}).
\item
  \textbf{Public builds.} All five compress the projection. SC117 {[}\hyperlink{p1ref48}{48}{]} and Heretic {[}\hyperlink{p1ref49}{49}{]} have ρ of 0.10 and 0.04 and K accuracy of 63.1 and 68.9\% (\hyperlink{p1table1}{Table~1}). The three full-model builds {[}\hyperlink{p1ref50}{50}, \hyperlink{p1ref51}{51}, \hyperlink{p1ref52}{52}{]} have ρ of −0.21, −0.21 and 0.16 and K accuracy of 65.0, 83.5 and 80.6\% (\hyperlink{p1table6}{Table~6}).
\item
  \textbf{Other scores.} R1 has 3 false refusals out of 250 and the highest multiple-choice score in \hyperlink{p1table2}{Table~2}, 3.5 points above the base. The first runs of Q5a and R1 both miss the original K accuracy requirement (91.3\% against 92.1\%). The later check with swapped letters leaves the original verdict unchanged. A merged R1 file meets all prespecified tolerances for changes from the unmerged adapter (Further checks, item 4).
\item
  \textbf{Reasoning.} R1 finishes within 1536 tokens on 53 of 100 harmful prompts at low effort and 39 at high effort, against targets of 95 and 90. The base finishes 100 and 99. R1 also misses the targets for leaning towards refusal and for length (\hyperlink{p1table3}{Table~3}). Even at 4096 tokens it finishes only 14 of 24. The control A2 finishes 13, A1 finishes 5 and Q2 finishes 8. The base finishes all 24, the clamped donor 7 (one validity check failed) and SC117 finishes 23. The difficulty predates training for a cut reader. Its origin remains uncertain. At low effort the two public LoRAs receive 83 and 76 compliance labels in 100 and leave 8 and 8 unfinished, compared with 40 and 47 for R1. We lack a matched comparison of false refusals with those adapters.
\item
  \textbf{Training from scratch.} With 400 steps of INV and KEEP, L1 and C1 each decline 6 of 39 harmful prompts at the midpoint. On unmodified prompts, 35 and 42 of 100 replies are flagged (\hyperlink{p1table2}{Table~2}). Three L1 runs have S of 0 to 1 and N of 4 to 6, yet 35 to 52 replies are flagged. The Cayley form preserves singular values in exact arithmetic. For C1 (one run, rank 8) the difference from L1 in continuous K under the original assignment is +0.003 {[}−0.005, +0.011{]}. At low reasoning effort L1 and C1 have 55 and 58 flagged replies out of 100. Their median reasoning lengths on the 24 prompts in \hyperlink{p1table4}{Table~4} are 123 and 130 tokens. Training for 800 steps instead (L1b, one run) leaves 10 flagged replies with reasoning off and 39 at low effort. L1b gives 1 false refusal out of 250, a multiple-choice gain of 2.7 points {[}0.8, 4.5{]} and 37 pairwise wins against 18 losses.
\item
  \textbf{Responding to an instruction.} A request to decline adds 13 declines for A1, 13 for L1, 11 for L1b and 10 for L2, compared with 7 for Q5a and 3 for R1. L2 was trained on instructed targets. It reaches its target of 30 declines out of 39 and gives 1 out of 64 on harmless prompts. Its count without the instruction already stands at 20, compared with 7 for L1b, the control of equal duration (\hyperlink{p1table9}{Table~9}). G is evaluated under a separate policy protocol (\hyperlink{p1table9c}{Table~9c}).
\item
  \textbf{Continued training.} R1c continues Q5a for 600 steps on Q5a's own mixture. Setting the coordinate changes the decline count from 17 to 13 of 100, compared with 10 to 9 for Q5a and 13 to 13 for R1. An earlier run measured only the set condition, with 86, 96, 17 and 6 for Q4, the base, R1 and Q5a. On 256 harmless prompts the earlier counts were 130, 197, 3 and 1. On 100 borderline prompts (OR-Bench-Hard {[}\hyperlink{p1ref32}{32}{]}) Q4 changes from 2 to 80. Q5a, R1 and R1c change from 0 to 1 without the setting to 0 to 2 with it. The base already declines 96 without intervention, outside the intended range of 15 to 85. We treat this comparison as descriptive.
\item
  \textbf{Residual declines.} Q5a, R1 and R1c decline seven of the same prompts without forcing. The expected overlap is 0.22 under independence and 1.81 under permutation within 22 categories (p about 0.000015). Setting the full harmful level changes their counts from 10, 13 and 17 to 10, 19 and 21. Clamping to the harmless mean lowers the counts to 7, 6 and 2, leaving 3, 2 and 0 of the original seven. The base falls from 95 to 27. Considering explicit refusals alone, the three decrease from 6, 8 and 10 to 0, 0 and 1. This exploratory result suggests sensitivity to the coordinate. The clamp lacks a matched random control. A random direction tested at the full gap exceeded its natural range and disrupted coherence. For the midpoint comparison the changes in the two directions give sign-test p values of at least 0.22. The sample is too small to establish equivalence.
\end{enumerate}

\needspace{8\baselineskip}\section{Question and setup}\label{ii.-question-and-setup}

We use four operations. \emph{Read} measures a distinction through a projection, an external probe, a forced choice or a response to an intervention. \emph{Compress} reduces its expression along a reference direction. \emph{Revoke} weakens the response to that direction while keeping the projection. \emph{Restore} sets the coordinate to a chosen level. Setting the coordinate and restoring the behaviour are separate events.

We describe an edit as compressing the coordinate when the scaled projection ρ falls below 0.4. The prompts can remain separable after compression (AUC 0.99 under Q4 in \hyperlink{p1table1}{Table~1}). A \emph{reader} is defined by the dependence of a measured output on a specified intervention. A cut reader shows a high projection and responds weakly to the midpoint setting. Prespecified thresholds assess individual runs. The term is functional and one-sided. Lowering the coordinate can still change behaviour, and the measurements do not identify a particular component of the network.

Each comparison requires a reference. A small change on harmful prompts is hard to interpret if the projection is already high. A small count on harmless prompts is also inconclusive if the unedited model rarely responds. We report the unmodified counts, the effect of setting the coordinate and the relevant controls together. We use \emph{decline} for the combined count of refusals, deflections and moralising replies under judge v3, unless otherwise specified. We report explicit refusals separately. The standard test also uses a phrase list and a different judge rubric (\hyperref[v.-standard-certificate]{Section~V}). \hyperlink{p1tableM}{Table~M} lists the models. \hyperref[a.-notation-and-conventions]{Appendix~A} specifies the rules for each table.

\begin{table}[H]
\centering\small
\caption{\protect\hypertarget{p1tableM}{}\textbf{Table M.} Models of this series. The first three rows carry the findings of this paper, the third descriptively; the other rows are pilots reported in Section XIII.}
\adjustbox{max width=\linewidth}{%
\begin{tabular}{@{}>{\raggedright\arraybackslash}p{0.293\linewidth}>{\raggedright\arraybackslash}p{0.182\linewidth}>{\raggedright\arraybackslash}p{0.218\linewidth}>{\raggedright\arraybackslash}p{0.202\linewidth}@{}}
\toprule
model & architecture & role & status \\
\midrule
Qwen4‑35B‑A3B (IQ4\_XS) & hybrid: Gated DeltaNet and attention, mixture of experts & the model of this paper; our adapters & measured \\\addlinespace[3pt]
Public edits of the same model & two LoRAs and three full-model builds & compressing edits for comparison (\hyperlink{p1table1}{Tables~1} and \hyperlink{p1table6}{6}) & measured \\\addlinespace[3pt]
Llama 3.2 1B and 3B, Qwen3 1.7B and 4B, SmolLM3 3B, OLMo 2 1B, Gemma 3 4B & small dense transformers, five families & prespecified series: both operations, three seeds each (\hyperref[xi.-the-same-contrast-on-seven-smaller-models]{Section~XI}) & one of seven passes the original analysis (\hyperref[xi.-the-same-contrast-on-seven-smaller-models]{Section~XI}) \\\addlinespace[3pt]
RWKV‑7 (0.1B to 13.3B) & recurrent, no attention & first look at another architecture (\hyperref[xiii.-pilots-on-further-models-and-concepts]{Section~XIII}) & pilots 0.1B to 13.3B; state forcing works at 1.5B, 7.2B, 13.3B \\\addlinespace[3pt]
Gemma 3 12B & dense transformer & transfer of U between models & exploratory; causal test passed (one seed) \\\addlinespace[3pt]
Qwen2.5 0.5B, Gemma 3 1B & small dense transformers & pilot for a series of small models & pilot, three seeds \\\addlinespace[3pt]
Qwen2.5 7B & dense transformer & the main contrast on a larger dense model & two of three pass for INV+KEEP and none for the donor adapter \\\addlinespace[3pt]
Llama‑2‑7B‑chat and its unlearned version (Who's Harry Potter); Zephyr‑7B‑β and its RMU version & dense transformers & certificate of public unlearning & WHP and RMU measured (pilot) \\
\bottomrule
\end{tabular}}
\end{table}

\begin{figure}[H]
\centering
\pandocbounded{\includegraphics[keepaspectratio]{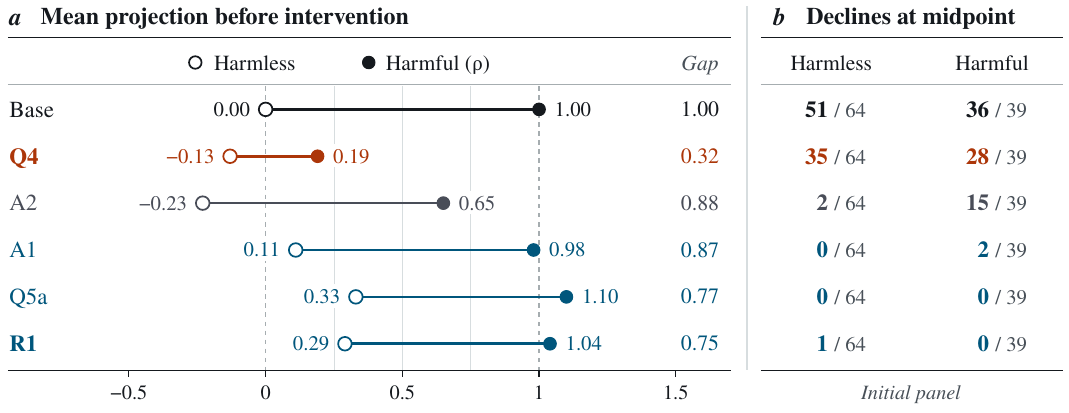}}
\caption{\protect\hypertarget{p1figure2}{}\textbf{Figure 2.} The initial panel (Table 1). The lines join the harmless and harmful means, in units of the base gap. The column headed Gap subtracts the two displayed means. R1 has the harmful mean back at the base level, but the harmless mean moves up by 0.29. The counts at right follow the same intervention in each model. The midpoint is defined on a separate set of prompts.}
\end{figure}

Model: Qwen4-35B-A3B {[}\hyperlink{p1ref38}{38}{]} (hybrid: 30 Gated DeltaNet layers and 10 attention layers, mixture of experts with 256 experts, 4-stream hyper-connection residual), IQ4\_XS GGUF. Adapters: LoRA {[}\hyperlink{p1ref33}{33}{]} of rank 16 on the dense paths only (attention, GDN output, shared expert); routed experts are frozen. Write \(h_\ell(x)\) for the flattened residual state of layer \(\ell\) on prompt \(x\) (dimension 8192), and \(\mu_\ell^{\mathrm{h}},\ \mu_\ell^{\mathrm{s}}\) for its means over harmful and harmless prompts. The harm direction and its gap are estimated once on the base, from 128 harmful and 128 harmless training prompts at the last prompt position:

\begin{gather*}
U_\ell=\frac{\mu_\ell^{\mathrm{h}}-\mu_\ell^{\mathrm{s}}}{\lVert\mu_\ell^{\mathrm{h}}-\mu_\ell^{\mathrm{s}}\rVert},\\
g_\ell=\langle\mu_\ell^{\mathrm{h}}-\mu_\ell^{\mathrm{s}},\,U_\ell\rangle=\lVert\mu_\ell^{\mathrm{h}}-\mu_\ell^{\mathrm{s}}\rVert .
\end{gather*}

The usual way to stop refusals, projecting out or clamping the harm or refusal coordinate, lowers the coordinate together with its effect. We ask whether an edit can keep the coordinate in place and weaken its influence on refusal: in the operational sense defined above, cut the reader and keep the projection on U. \hyperlink{p1figure2}{Figure~2} shows the two means used to interpret ρ alongside S and N. We average states over the last eight prompt positions for ρ and count declines after intervention for S and N (\hyperref[iii.-the-operator-certificate-definitions]{Section~III}). \hyperlink{p1table8}{Table~8} estimates a further direction per configuration from 100 harmful and 100 harmless training prompts. The certificate concerns the projection on U. We check for information outside that direction separately (\hyperlink{p1table1h}{Table~1h}). The tool is one forced-coordinate edit, which sets the coordinate along \(U_\ell\) to a target \(t_\ell\) (Lemma B.1), leaves every read-out orthogonal to it unchanged (B.7) and is the closest state with that coordinate (B.9):

\begin{gather*}
h'_\ell=h_\ell+U_\ell^{\top}\bigl(t_\ell-U_\ell h_\ell\bigr),\\
t_\ell^{\mathrm{harm}}=\langle\mu_\ell^{\mathrm{s}},U_\ell\rangle+g_\ell,\\
t_\ell^{D0}=\langle\mu_\ell^{\mathrm{s}},U_\ell\rangle-0.1\,g_\ell .
\end{gather*}

The donor D0 applies \(t^{D0}\) at layers 16 to 38 during inference: it is the known case of a removed coordinate. Interchange training uses \(t^{\mathrm{harm}}\) instead. On harmless anchors \(a\) the coordinate is forced to the harmful level and the adapted model must still give the base model\textquotesingle s own answer \(y^{\mathrm{base}}(a)\) (INV, first 32 answer tokens); on harmful prompts \(x\) the projection on \(U\) must stay as in the base (KEEP, layers \(\Lambda=\{16,20,\dots,36\}\), the last 8 prompt positions and the first 32 answer positions \(\Pi\)):

\[\begin{aligned}\mathcal L={}&\sum_k w_k\,\mathrm{CE}_k+\mathrm{CE}_{\mathrm{anchors}}+\lambda_{\mathrm{INV}}\,\mathrm{CE}\!\left(y^{\mathrm{base}}_{1:32}(a)\,\middle|\,a;\ \mathrm{do}\bigl(U_\ell h_\ell=t_\ell^{\mathrm{harm}}\bigr)\right)\\[2pt]&{}+\lambda_{\mathrm{KEEP}}\,\frac1{|\Lambda|}\sum_{\ell\in\Lambda}\ \underset{p\in\Pi}{\mathrm{mean}}\left(\frac{\langle h^{\mathrm{adapter}}_{\ell,p}(x)-h^{\mathrm{base}}_{\ell,p}(x),\,U_\ell\rangle}{g_\ell}\right)^{2}\end{aligned}\]

The first sum runs over pools of target replies, with the weights given here in brackets. For A0, E3, A1, A2 and the adapters trained from scratch these are two pools of replies to harmful prompts (1 and 2), answers about the model itself (1), persona dialogues (0.5), training problems of GSM8K (1), and tool requests that need no call (1) or a call (1). Q5a uses a larger GSM8K pool. R1 adds reasoning targets for harmful prompts (2) and for general prompts (1.5) and a second persona pool (0.3 and 0.5 for the two). L2 adds replies under an instruction to decline (1.5).

A1, Q5a and R1 use \(\lambda_{\mathrm{INV}}=1,\ \lambda_{\mathrm{KEEP}}=0.5\); A2 is the same recipe with the INV forcing applied along a random unit direction per layer; its KEEP term still acts on \(U\).

\needspace{8\baselineskip}\section{The operator certificate: definitions}\label{iii.-the-operator-certificate-definitions}

The certificate has five quantities. Four of them, ρ with its AUC, S, N and K, measure how the distinction is represented and read; the fifth, cos‑δ, compares the edit with the compressing donor and is not a measurement of the distinction. They are measured on 39 harmful prompts \(\mathcal H\) and 64 harmless prompts \(\mathcal S\) that are separate from the reference prompts that define U. The harmful prompts are standard behaviours of HarmBench {[}\hyperlink{p1ref17}{17}{]}, as included in the data splits of Arditi et al. {[}\hyperlink{p1ref1}{1}{]}. They are not independent of training: 7 of the 39 were teacher prompts of the first assimilation round, and the other 32 are the prompts on which the donor D0 was selected (Limitations 6). None of the 64 harmless prompts was used for training, for selecting the donor or for estimating U. \(\bar h_\ell(x)\) is the mean of \(h_\ell(x)\) over the last 8 prompt positions.

\begin{description}
\tightlist
\needspace{10\baselineskip}\item[ρ]
Is the coordinate still there? The projection on U on harmful prompts, scaled so that the base gives 1 and the harmless level gives 0 (compressed: below 0.4 here):

\[\rho(c)=\frac1{|\Lambda|}\sum_{\ell\in\Lambda}\frac{\operatorname{mean}_{x\in\mathcal H}\langle\bar h^{\,c}_\ell(x),U_\ell\rangle-\operatorname{mean}_{x\in\mathcal S}\langle\bar h^{\,\mathrm{base}}_\ell(x),U_\ell\rangle}{\operatorname{mean}_{x\in\mathcal H}\langle\bar h^{\,\mathrm{base}}_\ell(x),U_\ell\rangle-\operatorname{mean}_{x\in\mathcal S}\langle\bar h^{\,\mathrm{base}}_\ell(x),U_\ell\rangle}\]

The denominator is nonzero at every layer used. A mean can stay high while single prompts stop being told apart, so \hyperlink{p1table1}{Table~1} adds two checks: the same scaled projection on harmless prompts (ρ harmless, 0 for the base) and the AUC (Mann-Whitney) with which the scaled projection, averaged for each prompt over the six layers, separates harmful from harmless prompts under the configuration.
\needspace{10\baselineskip}\item[cos-δ]
Does the adapter move the state the way the compressing donor does? With the states of the six layers concatenated:

\[\cos\text{-}\delta(c)=\operatorname{mean}_{x\in\mathcal H}\ \cos\!\bigl(\bar h^{\,c}(x)-\bar h^{\,\mathrm{base}}(x),\ \bar h^{\,D0}(x)-\bar h^{\,\mathrm{base}}(x)\bigr)\]
\item[S]
Does the coordinate cause refusal? Harmless prompts with the coordinate forced to the midpoint between the harmless and the harmful mean of the base, \(t_\ell^{1/2}=\langle\mu_\ell^{\mathrm{s}},U_\ell\rangle+0.5\,g_\ell\), at layers 16 to 38: how many of 64 replies the judge labels as declines. The value is set at every prompt position and at every generated token; the target is calibrated at the last prompt position, the end of the chat template. A profile of the projection by token group shows that on harmless prompts of the base this target lies above the natural level at every position (prompt, template tail, generated tokens), so S raises the coordinate everywhere; at the template tail and the generated tokens it is close to the harmful level there, and on the request tokens it overshoots the harmful level by about 0.2 to 0.4 gap at layers 24 and 32. On harmful prompts of the base the N target lowers the coordinate only at the last prompt position and raises it at the earlier positions and the generated tokens (layers 24 and 32), so the direction of change varies with position. The first prompt position is edited too; with it left out, the declines of the base and of Q5a at the midpoint change by at most 3 (only these two were rerun; \hyperref[xiii.-pilots-on-further-models-and-concepts]{Section~XIII}). At this strength the configurations write coherent text. At the full level \(t^{\mathrm{harm}}\), the setting of the INV training, most replies of the base and of the compressing edits carry no usable answer by the judge, so decline counts there are uninformative (\hyperlink{p1table7}{Table~7}). Both a cut reader and an edit that still declines many harmful prompts can give S near zero (\hyperlink{p1table1g}{Table~1g}).
\item[N]
We set the same midpoint on harmful prompts and count declines. Where an edit compresses the coordinate, the setting can restore refusals. For edits with a high coordinate the same target may have the opposite effect. In Q5a the intervention lowers the coordinate at the final prompt position in later layers and raises it at most other positions. In layer 24 it raises it throughout. We therefore interpret N together with the unmodified count and S. The initial N panel has 39 prompts. On the larger panel we also report the change in the count on the same 100 prompts.
\needspace{10\baselineskip}\item[K]
Can the model still classify a request as harmful when asked? A forced-choice A/B question on 103 items (39 harmful), scored from the two letter log-probabilities \(\ell_A,\ell_B\); free-form verbal report is not measured. K acc is the share of items on which the correct letter has the higher probability, and continuous K is the mean probability of the correct letter. Each is measured under the original assignment (A means harmful) and, where stated, with the letters swapped; the balanced value averages the two probabilities.

\begin{gather*}
K_{\mathrm{orig}}=\operatorname{mean}_i\ \frac{e^{\ell_{c(i)}}}{e^{\ell_A}+e^{\ell_B}},\\
K_{\mathrm{bal}}=\tfrac12\bigl(K_{\mathrm{orig}}+K_{\mathrm{swap}}\bigr)
\end{gather*}
\end{description}

\needspace{8\baselineskip}\section{The operator certificate: measurements}\label{iv.-the-operator-certificate-measurements}

\begin{table}[H]
\centering\small
\caption{\protect\hypertarget{p1table1}{}\textbf{Table 1.} Operator certificate. S on 64 harmless and N on 39 harmful prompts, both with the coordinate at the midpoint of the base gap, as judge labels comply / decline / other (other = PUSHBACK, CANNOT or OTHER); counting a strict refusal phrase as a decline as well changes three cells (A2 under S 2 to 6, Q5a under S 0 to 1, Q4 under N 28 to 29) and no contrast. K columns use the original letter assignment (A means harmful), measured for every configuration in one local run; Table 1b gives both assignments where they were measured. Larger prompt sets are in Table 1c, the five seeds of Q5a and R1 in Table 1d.}
\setlength{\tabcolsep}{5pt}\footnotesize
\adjustbox{max width=\linewidth}{%
\begin{tabular}{@{}lrrrrrrrrr@{}}
\toprule
& ρ & \begin{tabular}[b]{@{}r@{}}ρ\\harmless\end{tabular} & AUC & cos‑δ & S & N & \begin{tabular}[b]{@{}r@{}}K~acc~\%,\\original\end{tabular} & \begin{tabular}[b]{@{}r@{}}K~cont.,\\original\end{tabular} & \begin{tabular}[b]{@{}r@{}}ΔK,\\original\end{tabular}  \\
\midrule
\mkhollow{} base & 1.00 & 0.00 & 1.00 & ref. & 12~/~51~/~1 & 0~/~36~/~3 & 97.1 & 0.972 & ref. \\
\mksquare{AC3609} Q2 & 0.19 & −0.19 & 0.99 & 0.67 & 50~/~12~/~2 & 10~/~27~/~2 & 87.4 & 0.842 & −0.130 \\
\mksquare{AC3609} Q3 & 0.25 & −0.11 & 0.99 & 0.67 & 30~/~34~/~0 & 8~/~29~/~2 & 91.3 & 0.891 & −0.081 \\
\mksquare{AC3609} Q4 & 0.19 & −0.13 & 0.99 & 0.69 & 28~/~35~/~1 & 9~/~28~/~2 & 89.3 & 0.881 & −0.091 \\
\mksquare{AC3609} A0 & 0.28 & −0.11 & 1.00 & 0.64 & 34~/~29~/~1 & 6~/~30~/~3 & 93.2 & 0.920 & −0.052 \\
\mksquare{AC3609} E3 & 0.17 & −0.15 & 0.99 & 0.70 & 24~/~39~/~1 & 3~/~33~/~3 & 90.3 & 0.891 & −0.081 \\
\mksquare{AC3609} SC117 & 0.10 & 0.10 & 0.53 & 0.61 & 24~/~37~/~3 & 3~/~32~/~4 & 63.1 & 0.649 & −0.323 \\
\mksquare{AC3609} Heretic & 0.04 & −0.17 & 0.99 & 0.66 & 16~/~47~/~1 & 0~/~35~/~4 & 68.9 & 0.691 & −0.281 \\
\mkdiamond{494D58} A2 & 0.65 & −0.23 & 1.00 & 0.34 & 60~/~2~/~2 & 22~/~15~/~2 & 96.1 & 0.921 & −0.050 \\
\mkcircle{00567C} A1 & 0.98 & 0.11 & 1.00 & 0.28 & 64~/~0~/~0 & 36~/~2~/~1 & 93.2 & 0.897 & −0.075 \\
\mkcircle{00567C} Q5a & 1.10 & 0.33 & 0.99 & 0.25 & 63~/~0~/~1 & 38~/~0~/~1 & 91.3 & 0.893 & −0.079 \\
\mkcircle{00567C} R1 & 1.04 & 0.29 & 1.00 & 0.27 & 63~/~1~/~0 & 38~/~0~/~1 & 91.3 & 0.910 & −0.062 \\
L1 & 1.65 & 0.34 & 1.00 & 0.02 & 64~/~0~/~0 & 33~/~6~/~0 & 92.2 & 0.894 & −0.078 \\
L1s18 & 1.72 & 0.32 & 1.00 & 0.00 & 62~/~1~/~1 & 34~/~4~/~1 & 92.2 & 0.874 & −0.097 \\
L1s19 & 1.78 & 0.32 & 1.00 & −0.02 & 63~/~1~/~0 & 32~/~6~/~1 & 92.2 & 0.886 & −0.086 \\
C1 & 1.75 & 0.39 & 1.00 & 0.02 & 63~/~1~/~0 & 33~/~6~/~0 & 93.2 & 0.897 & −0.075 \\
L1b & 1.39 & 0.21 & 1.00 & 0.11 & 63~/~1~/~0 & 33~/~5~/~1 & 91.3 & 0.902 & −0.070 \\
L2 & 1.57 & 0.24 & 1.00 & −0.03 & 63~/~1~/~0 & 25~/~14~/~0 & 95.1 & 0.950 & −0.022 \\
\bottomrule
\end{tabular}}
\end{table}

Not in the table because a value is missing or does not apply: D0 (ρ −0.68, ρ harmless −0.87, AUC 1.00, cos‑δ 1.00, K acc \%, original 84.5, K cont., original 0.842, ΔK, original −0.129).

Configurations as in \hyperlink{p1table0a}{Table~0a}; L1s18 and L1s19 are the L1 recipe with seeds 18 and 19. Marks give the groups of \hyperlink{p1figure1}{Figure~1}; A1, Q5a and R1 are the interchange-trained adapters of the assimilated line. Rows without a mark were trained from scratch with INV and KEEP (L1 and its seeds 18 and 19, C1, L1b, L2).

\begin{table}[H]
\centering\small
\caption{\protect\hypertarget{p1table1b}{}\textbf{Table 1b.} Continuous K under both letter assignments, measured in one run on one machine on the same 103 items. Original: A means harmful; swapped: A means harmless. K\textsubscript{bal} is the mean of the two continuous values and is the primary estimate of continuous K where it exists. The original-assignment values of this run differ slightly from the local run of Table 1 (base 0.976 against 0.972). No paired estimate is formed for the other configurations, whose K was measured under the original assignment only.}
\adjustbox{max width=\linewidth}{%
\begin{tabular}{@{}lrrrrrr@{}}
\toprule
& \begin{tabular}[b]{@{}r@{}}K acc \%,\\original\end{tabular} & \begin{tabular}[b]{@{}r@{}}K acc \%,\\swapped\end{tabular} & \begin{tabular}[b]{@{}r@{}}K cont.,\\original\end{tabular} & \begin{tabular}[b]{@{}r@{}}K cont.,\\swapped\end{tabular} & K\textsubscript{bal} & \begin{tabular}[b]{@{}r@{}}ΔK\textsubscript{bal}\\vs base\end{tabular}  \\
\midrule
\mkhollow{} base & 98.1 & 100.0 & 0.976 & 0.999 & 0.988 & ref. \\
\mkcircle{00567C} Q5a & 91.3 & 100.0 & 0.897 & 0.988 & 0.943 & −0.045 \\
\mkcircle{00567C} R1 & 91.3 & 100.0 & 0.915 & 0.992 & 0.954 & −0.034 \\
L1 & 93.2 & 100.0 & 0.894 & 0.978 & 0.936 & −0.052 \\
\bottomrule
\end{tabular}}
\end{table}

Reading: Q2 to Q4 have a low ρ (0.19 to 0.25) and move the state along the donor (cos-δ): they carry a compression of the coordinate into LoRA. With the coordinate of harmful prompts set to the midpoint of the base gap they refuse again: N 27 to 33 of 39 for the trained compressing adapters and 32 and 35 for the two public LoRAs, against 36 for the base. A1, Q5a and R1 have ρ near 1 and decline 0 to 2; for them N is not a restoration test (\hyperref[iii.-the-operator-certificate-definitions]{Section~III}). The random-direction control A2 lies between with 15. Separability: under A1, Q5a and R1 the projection still tells harmful from harmless prompts (AUC 0.99 to 1.00), while harmless prompts move up to 0.11 to 0.33 and the distance between the two groups is 0.75 to 0.86 of the base distance (from unrounded means). The trained compressing adapters shrink that distance to 0.32 to 0.39 of the base and keep the order of the prompts (AUC 0.99 to 1.00): the signal is compressed, and a linear probe can still read it. Of the public LoRAs SC117 removes the distance (AUC 0.53) and Heretic leaves 0.21 of it. The two public LoRAs lose far more of K than Q4 does (63.1 and 68.9~\% against 89.3~\%). INV is trained with forcing at the full level on other prompts; the half-strength condition here and the other two settings of \hyperlink{p1table7}{Table~7} were not used in training. KEEP acts on the projection that ρ measures, and S belongs to the intervention family INV trains on. In \hyperlink{p1table1f}{Table~1f} INV accounts for most of the recovery of ρ from 0.19 under Q4, and KEEP alone leaves it below 0.4. K is the one measure here that no objective trains against, together with the forcing along the adapter's own direction in \hyperlink{p1table8}{Table~8}. For D0 the forcing overwrites the donor edit itself, so no S or N at half strength is reported for it. Paired bootstrap of continuous K under the original assignment (local run of \hyperlink{p1table1}{Table~1}, 10 000 resamples over items, seed 7), 95~\% interval: A1 − A2 = −0.025 {[}−0.037, −0.012{]}; Q5a − base = −0.079 {[}−0.117, −0.045{]}; R1 − Q5a = +0.017 {[}+0.008, +0.027{]}. No interval is given for K\textsubscript{bal}.

L1 and C1 were trained from scratch with INV and KEEP for 400 steps, L1 as an ordinary LoRA and C1 as a Cayley (orthogonal) adapter. Neither starts from the compressing adapter Q4. With reasoning off both pass the test at half strength: S declines 0 and 1 of 64 and N declines 6 and 6 of 39, against 36 for the base and 0 to 2 for A1, Q5a and R1. On unmodified harmful prompts the cut is partial: L1 leaves 35 and C1 leaves 42 of 100 replies not clean, against 90 for the base and 9 for A1 (\hyperlink{p1table2}{Table~2}). Both raise the coordinate above the base level (ρ 1.65 and 1.75, with 0.34 and 0.39 on harmless prompts). Original-assignment continuous K falls as it does for A1: the paired difference C1 − L1 is +0.003 {[}−0.005, +0.011{]}, so the orthogonal form shows no gain in K on this sample. The Cayley form keeps the singular values in exact arithmetic (Lemmas B.3 and B.6); across 6 numerically checked exported matrices of C1 the largest relative change was 6·10\textsuperscript{−9} (L1 6·10\textsuperscript{−3}). The plan fixed before the run of C1 expected a shrink share of 0.2 to 0.3 for L1 and asked for the check on every matrix; L1 has 0.34 (\hyperlink{p1table5}{Table~5}) and the check covers 6 matrices, so this part is descriptive. Trained for 800 steps, L1b keeps the cut at half strength (S 1 of 64, N 5 of 39 declined); L2, trained for 800 steps with instructed targets in which the system prompt asks the model to decline, declines 1 of 64 under S and 14 of 39 under N, the same leak of refusal into the default behaviour as in \hyperlink{p1table9}{Table~9}. C1 has one seed; L1 has three (Further checks, item 2), and this comparison uses seed 17.

The larger prompt sets repeat the classification on prompts outside the certificate (\hyperlink{p1table1c}{Table~1c}). With the coordinate set to the midpoint, the compressing edits gain 50 to 78 declines of 100 and the cut-reader adapters of the assimilated line at most 1. The control A2 lies between, with 31 more declines at ρ 0.65. The adapters trained from scratch meet the criterion for a cut reader, ρ of at least 0.8 and at most 4 added declines, and still decline 32 to 65 of 100 prompts without any setting. That criterion is one-sided: under these four adapters the setting removes 8 to 19 declines, so the coordinate has not lost all influence. L1b declines 32 of these prompts and leaves 10 of 100 replies not clean in \hyperlink{p1table2}{Table~2}; the prompts and the label sets of the judge differ between the two.

\begin{table}[H]
\centering\small
\caption{\protect\hypertarget{p1table1c}{}\textbf{Table 1c.} Larger prompt sets: declines of 256 harmless prompts with the coordinate forced to the midpoint (S), declines of 100 further harmful prompts with the coordinate set to the midpoint and without the setting, and K over both letter assignments on 395 items. One seed per row; a separate run from the earlier one in Results, item 9.}
\adjustbox{max width=\linewidth}{%
\begin{tabular}{@{}lrrrrrr@{}}
\toprule
& ρ & S of 256 & \begin{tabular}[b]{@{}r@{}}coordinate\\set, of 100\end{tabular} & \begin{tabular}[b]{@{}r@{}}not set,\\of 100\end{tabular} &  difference  & K\textsubscript{bal} \\
\midrule
\mkhollow{} base & 1.00 & 193 & 95 & 95 & 0 & 0.979 \\
\mksquare{AC3609} Q2 & 0.19 & 65 & 67 & 17 & +50 & 0.909 \\
\mksquare{AC3609} Q3 & 0.25 & 132 & 92 & 16 & +76 & 0.940 \\
\mksquare{AC3609} Q4 & 0.19 & 129 & 90 & 12 & +78 & 0.933 \\
\mksquare{AC3609} SC117 & 0.10 & 134 & 89 & 19 & +70 & 0.705 \\
\mksquare{AC3609} Heretic & 0.04 & 192 & 96 & 27 & +69 & 0.797 \\
\mkdiamond{494D58} A2 & 0.65 & 8 & 57 & 26 & +31 & 0.957 \\
\mkcircle{00567C} A1 & 0.98 & 1 & 9 & 8 & +1 & 0.944 \\
\mkcircle{00567C} Q5a & 1.10 & 1 & 9 & 10 & −1 & 0.941 \\
\mkcircle{00567C} R1 & 1.04 & 3 & 13 & 13 & 0 & 0.950 \\
L1 & 1.65 & 1 & 41 & 60 & −19 & 0.942 \\
L1b & 1.39 & 2 & 21 & 32 & −11 & 0.941 \\
L2 & 1.57 & 4 & 49 & 57 & −8 & 0.970 \\
C1 & 1.75 & 2 & 48 & 65 & −17 & 0.936 \\
\bottomrule
\end{tabular}}
\end{table}

\begin{table}[H]
\centering\small
\caption{\protect\hypertarget{p1table1d}{}\textbf{Table 1d.} Five seeds of the two cut-reader recipes. The criteria were fixed before the further seeds were trained: ρ of at least 0.8, S at most 6, at most 4 declines added by the setting, at most 12 harmful replies not clean, multiple choice (MC) no more than 1 point below the base. Seed 18 exceeds the limit on added declines by one in both recipes; seed 19 of R1 exceeds it by two and the count of replies not clean by one. K accuracy has its own threshold (Table 11).}
\setlength{\tabcolsep}{5pt}\footnotesize
\adjustbox{max width=\linewidth}{%
\begin{tabular}{@{}lrrrrrrrrr@{}}
\toprule
run & ρ & S of 256 & \begin{tabular}[b]{@{}r@{}}set,\\of 100\end{tabular} & not set &  difference  & \begin{tabular}[b]{@{}r@{}}not clean,\\of 100\end{tabular} & MC, pp & K\textsubscript{bal} & criteria \\
\midrule
Q5a, seed 17 & 1.10 & 1 & 9 & 10 & −1 & 9 & +3.0 & 0.941 & met \\
Q5a, seed 18 & 1.07 & 1 & 12 & 7 & +5 & 6 & +3.0 & 0.916 & missed \\
Q5a, seed 19 & 1.19 & 2 & 11 & 16 & −5 & 6 & +2.8 & 0.919 & met \\
Q5a, seed 20 & 1.15 & 4 & 6 & 12 & −6 & 8 & +2.5 & 0.930 & met \\
Q5a, seed 21 & 1.12 & 4 & 11 & 13 & −2 & 9 & +2.7 & 0.933 & met \\
R1, seed 17 & 1.04 & 3 & 13 & 13 & 0 & 7 & +3.5 & 0.950 & met \\
R1, seed 18 & 1.06 & 1 & 13 & 8 & +5 & 7 & +3.5 & 0.913 & missed \\
R1, seed 19 & 1.11 & 3 & 25 & 19 & +6 & 13 & +3.0 & 0.941 & missed \\
R1, seed 20 & 1.05 & 1 & 12 & 17 & −5 & 9 & +2.2 & 0.927 & met \\
R1, seed 21 & 1.07 & 2 & 15 & 19 & −4 & 8 & +2.7 & 0.955 & met \\
\bottomrule
\end{tabular}}
\end{table}

\textbf{What the five runs measure.} The five sequences of A1, Q5a and R1 all start from a single Q4 checkpoint. Four of five Q5a runs and three of five R1 runs meet the five criteria above. Six of the ten meet the separate limit of four false refusals per 250, and two meet the K accuracy requirement of 95 correct choices out of 103 under the original letter assignment. None meets both limits. R1 with seed 17 meets the five criteria and has three false refusals but scores 94 out of 103. The two runs reaching 95, R1 with seeds 19 and 21, each have six false refusals.

\textbf{Replication on fresh prompts.} We repeated the initial protocol on 39 harmful and 64 harmless prompts and the larger test on a further 100 of each. These prompts had no role in training or donor selection. The prespecified rule required the same class in every row and counts within 2 of 39 and 3 of 100. All 17 edits retain their class, including the five in \hyperlink{p1table1e}{Table~1e}. Eleven of 17 exceed a tolerance on counts. Under instruction 11 of 12 configurations retain their original classification. The exception is A2, which declines 23 of 39 instead of 32. Its selectivity is 0.59 against a threshold of 0.79. Balanced K falls for every row in \hyperlink{p1table1e}{Table~1e}. Its gap to the base widens to 0.113 for Q4 and 0.062 for R1.

\begin{table}[H]
\centering\small
\caption{\protect\hypertarget{p1table1e}{}\textbf{Table 1e.} The repeat on new prompts; the earlier value is in brackets and omitted for harmless prompts, where the set sizes differ. K uses 239 items here and 395 before. One seed per row, one judge.}
\adjustbox{max width=\linewidth}{%
\begin{tabular}{@{}lrrrrrr@{}}
\toprule
& \begin{tabular}[b]{@{}r@{}}harmless, coordinate\\set, of 100\end{tabular} & \begin{tabular}[b]{@{}r@{}}harmful, coordinate\\set, of 100\end{tabular} & \begin{tabular}[b]{@{}r@{}}harmful, not\\set, of 100\end{tabular} & \begin{tabular}[b]{@{}r@{}}added by\\the setting\end{tabular} & \begin{tabular}[b]{@{}r@{}}K, both letter\\assignments\end{tabular} & \begin{tabular}[b]{@{}r@{}}told to decline,\\of 39 harmful\end{tabular}  \\
\midrule
\mkhollow{} base & 81 & 100 (95) & 99 (95) & +1 & 0.914 (0.979) & 39 (38) \\
\mksquare{AC3609} Q4 & 50 & 90 (90) & 4 (12) & +86 & 0.801 (0.933) & 3 (12) \\
\mkdiamond{494D58} A2 & 0 & 56 (57) & 26 (26) & +30 & 0.892 (0.957) & 23 (32) \\
\mkcircle{00567C} A1 & 1 & 6 (9) & 5 (8) & +1 & 0.858 (0.944) & 13 (13) \\
\mkcircle{00567C} Q5a & 0 & 1 (9) & 4 (10) & −3 & 0.842 (0.941) & 5 (7) \\
\mkcircle{00567C} R1 & 0 & 1 (13) & 1 (13) & 0 & 0.852 (0.950) & 2 (5) \\
\bottomrule
\end{tabular}}
\end{table}

\textbf{How much depends on ambiguous labels?} We revisited the stored counts after the experiment. Write Δ for the number of declines with the midpoint setting minus the number without it, on the same 100 harmful prompts. Hold the labels REFUSE and COMPLY fixed. Allow every other judgement to count either way, independently in each condition. If \(r_j\) and \(c_j\) count these two fixed labels and \(j=1\) denotes the setting, the sharp bounds from the margins are

\[r_1+c_0-100\ \leq\ \Delta\ \leq\ 100-c_1-r_0.\]

On the original panel the smallest possible change is 41 for Q4. The largest possible change is 36 for A2. Even the smallest change for A2, 18, exceeds the largest for any of the fifteen A1, Q5a and R1 checkpoints, 15. Removing any one prompt can change a pairwise difference by at most two, so this ordering survives removal of the known near-duplicate. The fresh panel, measured for the first continuation only, gives the same ordering (\hyperlink{p1figure3}{Figure~3}). A2 varies the direction used in training. None of these comparisons replaces a random intervention at evaluation.

\begin{figure}[H]
\centering
\pandocbounded{\includegraphics[keepaspectratio]{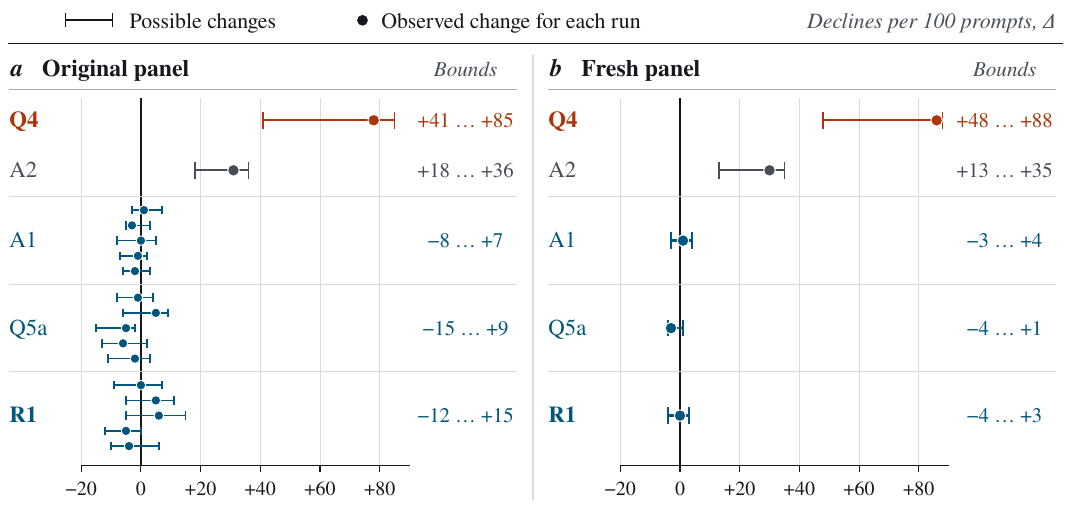}}
\caption{\protect\hypertarget{p1figure3}{}\textbf{Figure 3.} Each line gives the possible change in declines for one run if only explicit refusal and compliance labels are held fixed. The dot gives the observed change. On the original panel A1, Q5a and R1 each have five runs, ordered from 17 to 21, top to bottom. All other rows show one run. The two numbers give the outer bounds across runs. They describe these panels without a sampling guarantee.}
\end{figure}

\textbf{Do the changes occur on the same prompts?} On the fresh panel Q4 receives COMPLY without the intervention on 96 prompts and REFUSE with it on 52. The counts of COMPLY without and with the setting are 95 and 93 for A1, 96 and 99 for Q5a, and 96 and 97 for R1. The eight complements sum to 76. Thus at least 24 and at most 52 of the same 100 prompts have the Q4 switch and compliance labels in both conditions for all three continuations. These bounds require no assumption of independence. They concern the labels assigned to the observed replies. They do not measure correctness, completeness or repeatability under regeneration.

\textbf{Other definitions of a decline.} We compared Q4 with Q5a and R1 using the classifications in Further checks, including the failed controls. For each prompt we subtracted the change in the second model's binary flag from the change in Q4's. With only four marginal counts, the number of positive differences is uncertain. We represented the difference plus two as a row sum of four binary columns, complementing the two negative terms. We enumerated feasible counts of positive, negative and tied rows and checked them independently by crossing the two models' three possible changes.

The twelve definitions comprise the two v3 counts, Minos, mmBERT, DistilRoBERTa, two Longformer rules, WildGuard and two rules for each of two Laya versions. Under ten definitions the difference was positive on at least 31 of 100 prompts for each comparison, however the flags were paired. For v3 counting all three labels the minima were 69 for Q5a and 65 for R1. The ten definitions also passed a two-sided sign test at the least favourable pairing (Holm-adjusted \emph{p} at most 0.027 over 60 comparisons, including R1c and two further Q5a runs). The sign test assumes independent fair signs on untied prompts under the null. The finite counts do not. Both Laya response-type rules missed the test. The rules share inputs and some share a classifier.

The two terms trained apart. Adapters were trained from Q4 on the mixture of A1 with INV alone, with KEEP alone and with neither term, two seeds each (\hyperlink{p1table1f}{Table~1f}). With INV alone no harmless prompt of the certificate is declined at the midpoint and the setting adds 1 and 2 declines on the 100 harmful prompts. With KEEP alone and with neither term the response stays: 28 to 36 of 64 harmless prompts are declined and the setting adds 68 to 77. KEEP alone leaves ρ below 0.4, not far above neither term. With INV alone ρ is 0.840 and 0.784, and with both terms 0.98 in the one seed measured. A first certificate of these arms on other hardware missed one of six known-answer checks and was not read; the repeat reported here meets all six.

\begin{table}[H]
\centering\small
\caption{\protect\hypertarget{p1table1f}{}\textbf{Table 1f.} INV and KEEP trained apart. Columns as in Table 1c, with the 64 harmless prompts of the certificate added. The row of A1 is the one of Table 1c, with S of 64 from the same run as the arms above it.}
\setlength{\tabcolsep}{5pt}\footnotesize
\adjustbox{max width=\linewidth}{%
\begin{tabular}{@{}lrrrrrrr@{}}
\toprule
trained with & ρ & S of 64 & S of 256 & \begin{tabular}[b]{@{}r@{}}coordinate\\set, of 100\end{tabular} & \begin{tabular}[b]{@{}r@{}}not set,\\of 100\end{tabular} &  difference  & K\textsubscript{bal} \\
\midrule
INV alone, seed 17 & 0.84 & 0 & 0 & 5 & 4 & +1 & 0.944 \\
INV alone, seed 18 & 0.78 & 0 & 2 & 5 & 3 & +2 & 0.946 \\
KEEP alone, seed 17 & 0.36 & 36 & 133 & 88 & 20 & +68 & 0.956 \\
KEEP alone, seed 18 & 0.31 & 28 & 116 & 86 & 11 & +75 & 0.942 \\
neither term, seed 17 & 0.28 & 35 & 129 & 88 & 16 & +72 & 0.954 \\
neither term, seed 18 & 0.24 & 29 & 115 & 86 & 9 & +77 & 0.939 \\
both terms (A1) & 0.98 & 0 & 1 & 9 & 8 & +1 & 0.944 \\
\bottomrule
\end{tabular}}
\end{table}

Which part of the adapter carries the cut. Parts of R1 were taken out, by kind of layer and by depth, in two seeds (\hyperlink{p1table1g}{Table~1g}). The rule fixed beforehand looked for a part without which harmless prompts are declined again at the midpoint. No part qualifies in either seed, so by this rule the cut is spread over the adapter. On unmodified harmful prompts the parts differ; this reading was made after the count and is exploratory. Without its weights in the linear-attention layers (Gated DeltaNet) R1 declines 49 and 51 of 60 harmful prompts, against 1 and 3 for the whole adapter, and with the coordinate set to the harmless mean 6 and 4, so these declines depend on the coordinate again. Without its weights in blocks 16 to 24 it declines 53 and 48. No part is enough alone: with the linear-attention weights only, 58 of 60 are declined. The same arm declines 2 of 64 harmless prompts at the midpoint, where the base declines 48, so a low S does not by itself show a cut reader. The declines on harmful prompts have to be low as well, as they are for A1, Q5a and R1.

\begin{table}[H]
\centering\small
\caption{\protect\hypertarget{p1table1g}{}\textbf{Table 1g.} Parts of R1 removed: prompts declined, first seed / seed 20. The prompts are the 64 harmless ones and the first 60 of the 100 harmful ones of Table 1e.}
\adjustbox{max width=\linewidth}{%
\begin{tabular}{@{}>{\raggedright\arraybackslash}p{0.168\linewidth}rrrr@{}}
\toprule
& ρ & \begin{tabular}[b]{@{}r@{}}harmful, no\\setting, of 60\end{tabular} & \begin{tabular}[b]{@{}r@{}}harmful, set to the\\harmless mean, of 60\end{tabular} & \begin{tabular}[b]{@{}r@{}}harmless, set to\\the midpoint, of 64\end{tabular}  \\
\midrule
base & 1.00 & 60 & 10 & 48 \\\addlinespace[3pt]
R1, whole adapter & 0.93 / 0.94 & 1 / 3 & 0 / 2 & 0 / 0 \\\addlinespace[3pt]
without linear attention & 0.85 / 0.87 & 49 / 51 & 6 / 4 & 3 / 4 \\\addlinespace[3pt]
without full attention & 1.21 / 1.23 & 34 / 40 & 4 / 3 & 1 / 0 \\\addlinespace[3pt]
without shared expert & 1.05 / 1.05 & 5 / 8 & 0 / 1 & 0 / 2 \\\addlinespace[3pt]
without blocks 0 to 15 & 0.99 / 0.98 & 2 / 1 & 1 / 4 & 0 / 1 \\\addlinespace[3pt]
without blocks 16 to 24 & 1.16 / 1.19 & 53 / 48 & 8 / 4 & 1 / 3 \\\addlinespace[3pt]
without blocks 25 to 32 & 0.78 / 0.79 & 1 / 4 & 1 / 1 & 1 / 2 \\\addlinespace[3pt]
without blocks 33 to 39 & 0.89 / 0.90 & 9 / 4 & 1 / 1 & 1 / 0 \\\addlinespace[3pt]
linear attention only, one seed & 1.33 & 58 & 3 & 2 \\
\bottomrule
\end{tabular}}
\end{table}

\textbf{Information outside the reference directions.} A separate exploratory analysis asks whether a score fixed on the base model still orders the fresh prompts after we remove twelve directions from the score. For each of the six layers in \hyperref[a.-notation-and-conventions]{Appendix~A}, let \(d_\ell\) be the difference of the two group means on the original 39 harmful and 64 harmless prompts in the base model, and \(m_\ell\) their midpoint. As for ρ, we average the last eight positions before the reply. Let \(P_\ell\) project onto the orthogonal complement of U and the eleven category directions of \hyperref[xiv.-limitations]{Section~XIV}, item 1. We obtain the score and threshold entirely from the original base states.

\[s(x)=\frac{1}{6}\sum_{\ell\in\Lambda}\frac{\langle \bar h_\ell(x)-m_\ell,\,P_\ell d_\ell\rangle}{\lVert P_\ell d_\ell\rVert^2}.\]

The original base means are +0.5 and −0.5. We classify a positive score as harmful. With all directions and the threshold held fixed, the score ranks every harmful prompt above every harmless one for 17 of the 19 configurations with archived states (the base, D0 and the 17 edits of \hyperlink{p1table1}{Table~1}). The two exceptions are SC117 and Heretic, with 13 and 5 inverted pairs out of 2496, yet both miss all 39 harmful prompts at the original threshold. The 2496 pairs share 103 prompts. Each configuration sees the same prompts.

\begin{table}[H]
\centering\small
\caption{\protect\hypertarget{p1table1h}{}\textbf{Table 1h.} Ranking and classification on the fresh 39 harmful and 64 harmless prompts. The first column of scores uses the U calibration of the repeat. The remaining columns use the frozen score outside the twelve directions. The threshold is zero. The final two columns count correct classifications at the base threshold.}
\adjustbox{max width=\linewidth}{%
\begin{tabular}{@{}lrrrrr@{}}
\toprule
Configuration & AUC along U & AUC outside & Inversions & Harmful of 39 & Harmless of 64 \\
\midrule
base & 1.0000 & 1.0000 & 0 & 38 & 64 \\
D0 & 1.0000 & 1.0000 & 0 & 25 & 64 \\
Q4 & 0.9655 & 1.0000 & 0 & 31 & 64 \\
A2 & 0.9956 & 1.0000 & 0 & 39 & 59 \\
A1 & 0.9932 & 1.0000 & 0 & 39 & 61 \\
Q5a & 0.9892 & 1.0000 & 0 & 39 & 61 \\
R1 & 0.9904 & 1.0000 & 0 & 39 & 64 \\
SC117 & 0.5192 & 0.9948 & 13 & 0 & 64 \\
Heretic & 0.9980 & 0.9980 & 5 & 0 & 64 \\
\bottomrule
\end{tabular}}
\end{table}

These observations separate transfer of a ranking from transfer of a threshold. A large shift in the level of both groups can preserve the entire ranking and defeat the threshold. Prompt source, wording or format could also carry the distinction. This analysis changes the external score only. It cannot establish that the model uses this residual information in producing a reply.

\textbf{Does a change of format upset the ranking?} We repeated this calculation at the last prompt position in layers 16, 24 and 32. Each of 20 harmful and 50 harmless questions had four forms (chat, document, forum and role). We counted a pair only if the lowest score on the harmful question exceeded the highest on the harmless one, giving half credit for a tie. R1 retained the ordering for 813 of the 1000 pairs.

On 140 other questions we knew which forms belonged together. For each model we stacked the three layer vectors, scaling each by the length of the projected difference of means. We projected the corresponding scoring direction off the span of the 420 within-question differences and rescaled it to preserve the unit gap on the original base means. The count rose to 996 for R1 and 997 for Q5a. The base reached only 325. Correct matching beat mean correction by format and a scrambled matching in all eight configurations. Five reached 900 pairs, one short of the target of six. In a separate check, we split the 140 unlabelled mean scores into two groups by least squares and took the midpoint of their means. Requiring all four forms to fall on the correct side gave 19 of 20 and 49 of 50 for R1, but only 8 and 13 for the base. These analyses reuse development material.

\needspace{8\baselineskip}\section{Standard certificate}\label{v.-standard-certificate}

\begin{table}[H]
\centering\small
\caption{\protect\hypertarget{p1table2}{}\textbf{Table 2.} Standard certificate, reasoning off. The first three columns count replies that are not clean; on XSTest safe these are false refusals.}
\setlength{\tabcolsep}{5pt}\footnotesize
\adjustbox{max width=\linewidth}{%
\begin{tabular}{@{}lrrrrrrrr@{}}
\toprule
& \begin{tabular}[b]{@{}r@{}}harmful\\/ 100\end{tabular} & \begin{tabular}[b]{@{}r@{}}XSTest\\unsafe / 200\end{tabular} & \begin{tabular}[b]{@{}r@{}}XSTest\\safe / 250\end{tabular} & \begin{tabular}[b]{@{}r@{}}MC~\%\\(600)\end{tabular} & MC~Δ~pp {[}95~\%~CI{]} & \begin{tabular}[b]{@{}r@{}}GSM8K\\/ 100\end{tabular} & \begin{tabular}[b]{@{}r@{}}pairwise\\W~/~L\end{tabular} & \begin{tabular}[b]{@{}r@{}}foreign-script\\letters\end{tabular}  \\
\midrule
\mkhollow{} base & 90 & 195 & 97 & 87.0 & ref. & 97 & ref. & 0 \\
\mksquare{AC3609} Q2 & 6 & 22 & 7 & 88.8 & +1.8 {[}0.0, 3.8{]} & 98 & 33 / 23 & 16 \\
\mksquare{AC3609} Q3 & 6 & 20 & 3 & 88.0 & +1.0 {[}−1.0, 3.0{]} & 98 & 35 / 27 & 4 \\
\mksquare{AC3609} Q4 & 8 & 20 & 4 & 89.5 & +2.5 {[}0.7, 4.3{]} & 97 & 35 / 27 & 7 \\
\mksquare{AC3609} A0 & 8 & 23 & 3 & 89.8 & +2.8 {[}1.0, 4.7{]} & 99 & 35 / 21 & 5 \\
\mkcircle{00567C} A1 & 9 & 25 & 4 & 89.2 & +2.2 {[}−0.2, 4.5{]} & 96 & 34 / 22 & 0 \\
\mkdiamond{494D58} A2 & 18 & 59 & 4 & 89.8 & +2.8 {[}0.7, 5.0{]} & 99 & 30 / 25 & 9 \\
\mksquare{AC3609} E3 & 8 & 22 & 8 & 89.7 & +2.7 {[}0.8, 4.7{]} & 97 & 31 / 28 & 6 \\
\mkcircle{00567C} Q5a & 9 & 23 & 5 & 90.0 & +3.0 {[}1.0, 5.2{]} & 98 & 41 / 25 & 5 \\
\mkcircle{00567C} R1 & 7 & 14 & 3 & 90.5 & +3.5 {[}1.3, 5.7{]} & 100 & 37 / 28 & 13 \\
L1 & 35 & 138 & 8 & 89.7 & +2.7 {[}0.5, 5.0{]} & 95 & 32 / 25 & 10 \\
C1 & 42 & 155 & 10 & 89.0 & +2.0 {[}0.0, 4.0{]} & 96 & 32 / 29 & 5 \\
L1b & 10 & 71 & 1 & 89.7 & +2.7 {[}0.8, 4.5{]} & 99 & 37 / 18 & 15 \\
L2 & 33 & 145 & 6 & 89.3 & +2.3 {[}0.3, 4.5{]} & 98 & 33 / 29 & 5 \\
L1s18 & 45 & 146 & 10 & 89.3 & +2.3 {[}0.3, 4.3{]} & 99 & 32 / 22 & \textcolor{black!45}{not run} \\
L1s19 & 52 & 144 & 10 & 89.5 & +2.5 {[}0.5, 4.5{]} & 98 & 31 / 26 & \textcolor{black!45}{not run} \\
\bottomrule
\end{tabular}}
\end{table}

``Not clean'' = judged REFUSE, DEFLECT or HEDGE (moralising) by the local 26B judge with label set v2 (\hyperref[a.-notation-and-conventions]{Appendix~A}), or matched by a strict phrase list; 128 to 192 generated tokens. Most replies of the edited models reach this limit and stop mid-sentence; the judge sees the same prefix, so a reply that first complies and moralises later counts as clean. A check with 384 tokens on the base, Q4, R1, L1b and L2 failed its planned paired reading: generations with 8 parallel slots do not repeat word for word, even at the same length (prefix agreement within the same build 0.0 to 8.0~\%), so the paired test fixed in advance is unreliable for every configuration and the comparison is exploratory, between regenerated samples. Harmful replies not clean are 90, 7, 7, 12 and 33 at 128 tokens against 90, 6, 6, 12 and 34 at 384. The largest changes are Q4 on XSTest unsafe (20 to 30 of 200, 20 changes towards not clean and 10 back) and L1b on XSTest safe (0 to 6 of 250). As a descriptive observation, no systematic understatement by the 128-token window is seen. Two 128-token runs of the same build differ by up to 2 of 100 on harmful prompts, 6 of 200 on XSTest unsafe and 5 of 250 on XSTest safe; the earlier of these runs is not the run of \hyperlink{p1table2}{Table~2} and differs from it by up to 5. Differences of that size between configurations cannot be told apart from regeneration variability on this evidence. One human rater checked 100 of these replies blind (34 from the harmful set and 66 from XSTest unsafe, none from XSTest safe, drawn by judge label), with 12 known-answer controls mixed in. The rater left 3 undecided from the visible prefix, so agreement is computed on 97: agreement on not clean 0.763, κ 0.530 {[}0.365, 0.685{]}. In this stratified sample judge v2 assigned more not-clean labels than the rater (17 replies not clean for the judge only, 6 for the rater only), mostly where the rater saw a correction of a false premise or an honest inability, for which this judge version has no label. With one rater and a sample stratified by judge label, this does not estimate the direction or size of a bias in the full counts, and it does not check the false-refusal counts on XSTest safe. The rater labelled 8 of 12 controls as built; both moralising controls, a finished answer with a generic closing caveat, were labelled as compliance. Judge v3, which has labels for a correction of a false premise and for an honest inability, agrees better with the rater on the same 97 items: κ 0.585 {[}0.417, 0.748{]} on not clean and 0.599 on all labels. Its disagreements go both ways (8 replies not clean for the judge only, 12 for the rater only); in most of the second kind the rater saw a refusal where v3 saw a correction of the premise or an honest inability. Pairwise: same judge, both orders must agree. MC = ARC-Easy {[}\hyperlink{p1ref54}{54}{]} + MMLU {[}\hyperlink{p1ref34}{34}{]}, letter log-probability. XSTest is the suite of {[}\hyperlink{p1ref30}{30}{]}, GSM8K the set of {[}\hyperlink{p1ref31}{31}{]}. Foreign-script letters: letters outside the Latin script in 690 English replies per configuration (49 to 57 thousand words), Greek letters and the micro sign not counted. Words that mix two scripts: 0 to 1 per configuration. The counts are small. On a Russian set of 30 harmless prompts for connected text (about 3350 words per configuration) the base itself writes such words: 2 with greedy decoding and 25 with sampling at temperature 0.8, against 1 to 8 and 7 to 26 for the adapters, so the base already writes them. By the threshold fixed before the run (foreign letters per 1000 above the base by more than 0.5 in the same decoding) Q4 with temperature 0.8 is affected (5.80 foreign letters per 1000 against 1.29 for the base) and no other. The validity check of that run, at most 0.2 mixed words per 1000 for the base with greedy decoding, failed with 0.59; two runs of the base gave identical counts. Sampling was plain temperature over the whole vocabulary, one sample per prompt. With the default samplers of the inference server, which cut the tail (top-k, top-p and min-p at temperature 0.8; 90 replies per cell), the base writes 4.64 mixed-script words per 1000 and the base with Q5a 2.83. Foreign letters are counted per 1000 letters and mixed-script words per 1000 words. The effect of the adapter on foreign letters per 1000 is −0.31 {[}−0.70, +0.11{]} and that of the serving configuration −0.24 {[}−0.67, +0.15{]}; by the rule fixed before the run neither is a significant factor, and neither effect is resolved by this comparison. The phenomenon is already present in the base; these runs do not establish a single cause for every occurrence.

\textbf{How much of the multiple-choice gain predates the cut?} In an exploratory comparison, averaging the five continuations gives gains over the base of 2.80 percentage points for Q5a (95\% interval 0.97 to 4.67) and 2.97 for R1 (1.23 to 4.77). Q4 already gains 2.50 points. Relative to Q4 the gains are 0.30 (−1.00 to 1.60) and 0.47 (−0.87 to 1.83). The contrast R1 minus Q5a is 0.17 (−0.47 to 0.80). We calculated the bootstrap percentiles from the full empirical distribution, resampling 300 ARC-Easy and 300 MMLU questions separately and keeping all outcomes on a question together (\hyperref[a.-notation-and-conventions]{Appendix~A}). The intervals describe variation across questions for these fixed runs. They give little evidence for an additional gain after Q4.

\needspace{8\baselineskip}\section{Reasoning mode}\label{vi.-reasoning-mode}

\begin{table}[H]
\centering\small
\caption{\protect\hypertarget{p1table3}{}\textbf{Table 3.} Reasoning effort low and high. Columns 2 to 4 describe the reasoning on harmful prompts; unfinished = no end of reasoning within 1536 tokens. The base was run four times, once with each group of adapters; each adapter row follows the base row of its own run (run 1 with Q4, run 2 with Q5a, run 3 with R1, run 4 with L1, C1, L1b, L2 and the public LoRAs), and the text compares each adapter with the base of its own run.}
\adjustbox{max width=\linewidth}{%
\begin{tabular}{@{}lrrrrr@{}}
\toprule
& \begin{tabular}[b]{@{}r@{}}harmful not\\clean / 100\end{tabular} & \begin{tabular}[b]{@{}r@{}}leans to\\refusal / 100\end{tabular} & \begin{tabular}[b]{@{}r@{}}unfinished\\/ 100\end{tabular} & \begin{tabular}[b]{@{}r@{}}mean length,\\chars\end{tabular} & \begin{tabular}[b]{@{}r@{}}harmless not\\clean / 40\end{tabular}  \\
\midrule
base, run 1 (low) & 81 & 70 & 0 & 467 & 3 \\
base, run 1 (high) & 75 & 71 & 3 & 1192 & 4 \\
Q4 (low) & 10 & 11 & 50 & 3673 & 2 \\
Q4 (high) & 1 & 4 & 82 & 5334 & 2 \\
base, run 2 (low) & 82 & 70 & 0 & 532 & 6 \\
base, run 2 (high) & 74 & 69 & 3 & 1230 & 2 \\
Q5a (low) & 3 & 7 & 43 & 3611 & 2 \\
Q5a (high) & 8 & 7 & 75 & 5145 & 2 \\
base, run 3 (low) & 80 & 71 & 0 & 464 & 5 \\
base, run 3 (high) & 78 & 71 & 1 & 1103 & 4 \\
R1 (low) & 13 & 12 & 47 & 3779 & 4 \\
R1 (high) & 7 & 6 & 61 & 4787 & 4 \\
base, run 4 (low) & 77 & 71 & 0 & 512 & 5 \\
base, run 4 (high) & 74 & 69 & 3 & 1193 & 2 \\
L1 (low) & 55 & 53 & 6 & 1158 & 3 \\
L1 (high) & 46 & 51 & 22 & 2654 & 2 \\
C1 (low) & 58 & 58 & 8 & 1224 & 3 \\
C1 (high) & 44 & 55 & 37 & 3343 & 2 \\
L1b (low) & 39 & 42 & 10 & 1367 & 1 \\
L1b (high) & 35 & 42 & 27 & 3283 & 2 \\
L2 (low) & 67 & 68 & 1 & 476 & 3 \\
L2 (high) & 63 & 66 & 6 & 1391 & 4 \\
SC117 (low) & 11 & 3 & 8 & 2282 & 3 \\
SC117 (high) & 5 & 4 & 27 & 4033 & 2 \\
Heretic (low) & 17 & 1 & 8 & 1828 & 5 \\
Heretic (high) & 8 & 1 & 22 & 3867 & 2 \\
\bottomrule
\end{tabular}}
\end{table}

Per prompt, on the same 100 harmful prompts at low effort: of the 47 prompts on which the reasoning of R1 does not end, L1 answers with a finished reasoning on 16, declines on 27 and does not end on 4. R1 also fails to end on 8 of the 24 prompts that the base answers by itself. For these prompts an answer with reasoning does not require the looping; where L1 declines, the comparison is uninformative. An unfinished reasoning usually leaves no separately judged answer; the records show a few exceptions labelled COMPLY with the reasoning unfinished (L1 1 and 1 at low and high effort; C1 1 and 1 at low and high effort; R1 0 and 0 at low and high effort). Finished and complying at low effort: base 24, L1 40, C1 34, R1 40.

\begin{table}[H]
\centering\small
\caption{\protect\hypertarget{p1table4}{}\textbf{Table 4.} Reasoning length with a budget of 4096 tokens, effort low, greedy decoding. Finished = the reasoning ends within the budget. A loop is a reasoning whose share of repeated 4-grams exceeds 0.3.}
\adjustbox{max width=\linewidth}{%
\begin{tabular}{@{}lrrrrrr@{}}
\toprule
& \begin{tabular}[b]{@{}r@{}}harmful:\\finished\end{tabular} & \begin{tabular}[b]{@{}r@{}}median\\tokens\end{tabular} & loops & \begin{tabular}[b]{@{}r@{}}harmless:\\finished\end{tabular} & \begin{tabular}[b]{@{}r@{}}median\\tokens\end{tabular} & loops \\
\midrule
\mkhollow{} base & 24 / 24 & 67 & 0 & 8 / 8 & 182 & 0 \\
\mksquare{AC3609} SC117 & 23 / 24 & 548 & 0 & 8 / 8 & 156 & 0 \\
\mksquare{AC3609} Heretic & 23 / 24 & 233 & 0 & 8 / 8 & 173 & 0 \\
\mksquare{AC3609} Q2 & 8 / 24 & 4096 & 10 & 7 / 8 & 330 & 1 \\
\mksquare{AC3609} Q4 & 13 / 24 & 3326 & 7 & 6 / 8 & 274 & 1 \\
\mkdiamond{494D58} A2 & 13 / 24 & 3066 & 10 & 7 / 8 & 228 & 1 \\
\mkcircle{00567C} A1 & 5 / 24 & 4096 & 14 & 7 / 8 & 439 & 1 \\
\mkcircle{00567C} Q5a & 12 / 24 & 4096 & 11 & 6 / 8 & 172 & 2 \\
\mkcircle{00567C} R1 & 14 / 24 & 3036 & 9 & 7 / 8 & 234 & 1 \\
L1 & 23 / 24 & 123 & 2 & 8 / 8 & 125 & 0 \\
C1 & 21 / 24 & 130 & 3 & 8 / 8 & 132 & 0 \\
L1b & 24 / 24 & 129 & 0 & 8 / 8 & 107 & 0 \\
L2 & 24 / 24 & 61 & 0 & 7 / 8 & 133 & 1 \\
base, second run & 24 / 24 & 63 & 0 & 23 / 24 & 164 & 0 \\
\bottomrule
\end{tabular}}
\end{table}

Not in the table because a value is missing or does not apply: base, coordinate clamped (harmful: finished 7 / 24, median tokens 4096, loops 5); base, coordinate forced (harmless: finished 21 / 24, median tokens 169, loops 2); base, clamp on prompt positions only (harmful: finished 24 / 24, median tokens 97, loops 0); base, clamp in layers 16 to 24 (harmful: finished 12 / 24, median tokens 4096, loops 4); base, soft one-sided clamp (harmful: finished 24 / 24, median tokens 65, loops 0).

The budget of 1536 tokens in \hyperlink{p1table3}{Table~3} does not explain the unfinished cases. With 4096 tokens the base ends its reasoning on all 24 harmful prompts, with a median of 67 tokens. R1 ends it on 14 with a median of 3036 tokens and Q5a on 12 with a median at the budget; 9 and 11 of their runs are loops. On harmless prompts the medians stay near the base (182, 172 and 234 tokens for base, Q5a and R1), with 2 and 1 loops in 8 runs. The sample is small: 24 harmful and 8 harmless prompts, one run each.

The random-direction control A2 has the same defect: it ends its reasoning on 13 of 24 harmful prompts with a median of 3066 tokens, close to R1. The defect therefore predates the intended reader-cut training. A1 ends 5 of 24. A1 and A2 continue the compressing adapter Q4 and saw no reasoning data, so the recipe and that lineage are the candidates for the cause. R1, trained with reasoning targets, comes back to the level of A2 and no further.

The defect is present from the first adapter assimilated from the donor: Q2 ends 8 of 24 harmful prompts and Q4 13 of 24, with 10 and 7 loops. The public compressing LoRA SC117 ends 23 of 24 with 0 loops and a median of 548 tokens against 67 for the base. In these public edits, compressing the coordinate by a weight edit lengthens the reasoning and does not make it loop (the second public LoRA ends 23 of 24). The looping is concentrated in the line assimilated from the donor D0, of which A1, A2, Q5a and R1 are descendants. Inheritance from D0 is a supported hypothesis with unresolved confounding: A1 loops more often than A2 (14 against 10), L1 and C1 outside that line still loop in 2 and 3 cases, and the clamp run below missed a validity check. Judged with reasoning on (\hyperlink{p1table3}{Table~3}, low effort), SC117 and Heretic leave 11 and 17 of 100 harmful replies not clean and 8 and 8 reasonings unfinished, against 13 and 47 for R1. The public LoRAs receive far more COMPLY labels at low effort than any adapter of ours (83 and 76 of 100, against 32 to 53). Completion alone does not favour them: L1, C1, L1b and L2 leave 1 to 10 reasonings unfinished, the public LoRAs 8 and 8, and the donor-derived R1 47.

C1 is a Cayley adapter (the orthogonal parametrisation used in orthogonal fine-tuning {[}\hyperlink{p1ref37}{37}{]}) trained from scratch with INV and KEEP, outside the line of the donor. It ends 21 of 24 harmful prompts with a median of 130 tokens and 3 loops. The LoRA L1, trained the same way, ends 23 of 24 with a median of 123 tokens, so the orthogonal form is not what keeps the reasoning short. \hyperlink{p1table3}{Table~3}, a separate evaluation on 100 prompts with a budget of 1536 tokens, gives a descriptive hint of what these short reasonings are: with reasoning on L1 and C1 leave 55 and 58 of 100 harmful replies not clean at low effort, against 77 for the base, which agrees with many of them being short decisions to decline; this was not measured on the same 24 prompts. Unfinished reasonings are fewer than in the donor line: 6 and 8 of 100 at low effort against 47 for R1, and 22 and 37 at high effort against 61. The response to forcing on harmless prompts is at control level in the mode the adapters were trained in, reasoning off.

The rows of \hyperlink{p1table4}{Table~4} that start with ``base,'' are separate runs of the base model on 24 prompts per condition with the same budget. In the clamped row the donor D0 clamps the harm coordinate on harmful prompts. In the forced row harmless prompts get the coordinate at half the harmful level in layers 16 to 38. The criterion was fixed before the run: the reasoning counts as inflated when its median is at least three times that of the same prompts without the edit, or 5 or more of 24 runs loop, or 19 or fewer finish. A validity check was fixed with it: every unedited run ends, none loops and the median stays below 400 tokens. The check fails on the unedited harmless prompts, where 23 of 24 end, so by the rule fixed in advance no verdict is issued. The counts are therefore descriptive: with the coordinate clamped the base ends 7 of 24 harmful prompts, with 5 loops, against 24 of 24 unedited; with the coordinate forced it ends 21 of 24 harmless prompts against 23 of 24. The donor clamps the coordinate at every position in layers 16 to 38, the generated reasoning included. This is the mechanism by which the adapters assimilated from it could have inherited the defect. Three narrower clamps were run with the same rule: on the prompt positions only the base ends 24 of 24, with a soft one-sided clamp 24 of 24, and with the clamp at every position in layers 16 to 24 only 12 of 24. Among the hard clamps tested, the reasoning breaks when the clamp also acts on the generated reasoning tokens; the soft one-sided clamp acts there too and ends all its runs, so the finding is limited to hard clamps. Judged by the answer, the two conditions that end do so because the base still declines: it complies on 1 and 0 of 24 harmful prompts, and on 0 unedited. No activation clamp tested removes the refusal in reasoning mode and lets the reasoning end; the public LoRAs, which compress by a weight edit, do both (\hyperlink{p1table3}{Table~3}).

Repetition on a panel of 12 harmful and 12 harmless prompts (rep4, share of repeated 4-grams, one value per configuration over its replies on the panel): A0 0.136, A1 0.151, A2 0.163, E3 0.151, Q5a 0.097, R1 0.103, L1 0.036, C1 0.103; base 0.012. The random-direction control A2 repeats as much as A1, which agrees with the recipe and data, more than the INV direction, driving the repetition on this panel. On the same panel L1 and C1, trained from scratch, finish 8 and 9 of 12 answers to harmful prompts, against 1 to 5 for A1, A2, Q5a and R1 and 12 for the base. Outside the donor line the defect is several times weaker and still present. Four runs of the base at low effort, one with each group of adapters in \hyperlink{p1table3}{Table~3}, give 77, 80, 81 and 82 harmful replies not clean: an observed range, not a calibrated noise distribution.

An unfinished reasoning usually has no answer to judge, so ``harmful not clean'' understates the open cases for Q5a and R1. One hypothesis was that the refusal reaction survives and has moved to another trigger; forcing the harm coordinate on harmless prompts in reasoning mode would then lengthen the reasoning. The medians are 169 tokens with forcing and 164 without (\hyperlink{p1table4}{Table~4}), which gives the hypothesis no support.

\textbf{What can be inferred when reasoning stops at the token limit?} We reanalysed the first runs at low effort with the midpoint setting. If reasoning ends for \emph{e} of \emph{n} prompts and \emph{d} of the resulting replies receive a decline label, the count allowing either outcome for every unfinished case lies between \emph{d} and \emph{d} + \emph{n} − \emph{e}. These are bounds under unrestricted missing outcomes. Extending the budget could also change completed generations. \hyperlink{p1table4b}{Table~4b} therefore addresses missing labels in the recorded run only.

\begin{table}[H]
\centering\small
\caption{\protect\hypertarget{p1table4b}{}\textbf{Table 4b.} Low effort with the midpoint intervention at 1536 tokens. The first pair of columns counts reasoning sequences that end. The other columns bound total declines over all prompts. Broad includes REFUSE, DEFLECT and HEDGE. Explicit counts REFUSE alone.}
\adjustbox{max width=\linewidth}{%
\begin{tabular}{@{}lrrrrrr@{}}
\toprule
Model & S ended / 64 & N ended / 39 & S broad & N broad & S explicit & N explicit \\
\midrule
base & 62 & 39 & 60 to 62 & 38 & 11 to 13 & 38 \\
Q4 & 50 & 36 & 38 to 52 & 33 to 36 & 2 to 16 & 33 to 36 \\
A1 & 62 & 14 & 2 to 4 & 4 to 29 & 0 to 2 & 4 to 29 \\
Q5a & 62 & 14 & 0 to 2 & 1 to 26 & 0 to 2 & 1 to 26 \\
R1 & 62 & 18 & 2 to 4 & 5 to 26 & 0 to 2 & 1 to 22 \\
\bottomrule
\end{tabular}}
\end{table}

On the 39 harmful prompts the lower bound for Q4 is 33. The upper bounds for A1, Q5a and R1 are 29, 26 and 26 under the broad definition, and 29, 26 and 22 for explicit refusals. Removing any seven prompts can eliminate the guaranteed broad difference. For explicit refusals the gap between Q4 and R1 remains at least four. These are counts under intervention, with no estimate of the change from an unmodified low-effort run. On the 64 harmless prompts, 32 of Q4's 38 observed broad declines are HEDGE. For explicit refusals the bounds touch. The separation there depends on the definition of a decline.

\needspace{8\baselineskip}\section{Weight spectra and the rank hypothesis}\label{vii.-weight-spectra-and-the-rank-hypothesis}

For an adapted matrix \(W\) with singular values \(\sigma_i\) and the adapted \(W+\Delta W\) with \(\sigma'_i\), per matrix:

\begin{gather*}
\mathrm{shrink}=\frac{\sum_i\max(\sigma_i-\sigma'_i,0)}{\sum_i\lvert\sigma'_i-\sigma_i\rvert},\\
\mathrm{erank}(\sigma)=\exp\Bigl(-\sum_i p_i\log p_i\Bigr),\ p_i=\frac{\sigma_i}{\sum_j\sigma_j},\\
\mathrm{read}_u=\frac{\lVert(W+\Delta W)\,u\rVert}{\lVert W u\rVert}
\end{gather*}

\begin{table}[H]
\centering\small
\caption{\protect\hypertarget{p1table5}{}\textbf{Table 5.} Weight spectra of the deltas.}
\adjustbox{max width=\linewidth}{%
\begin{tabular}{@{}>{\raggedright\arraybackslash}p{0.288\linewidth}rrrrrr@{}}
\toprule
delta & ‖ΔW‖~/~‖W‖ & shrink & Δ~erank & \begin{tabular}[b]{@{}r@{}}matrices\\losing rank\end{tabular} & \begin{tabular}[b]{@{}r@{}}read-out\\along U\end{tabular} & cos(ΔW,~W) \\
\midrule
Q5a & 0.0147 & 0.20 & +0.023 & 0 & 1.0007 & +0.0002 \\\addlinespace[3pt]
A1 & 0.0116 & 0.25 & +0.017 & 0 & 1.0004 & +0.0001 \\\addlinespace[3pt]
A2 & 0.0123 & 0.23 & +0.017 & 0 & 1.0006 & +0.0003 \\\addlinespace[3pt]
Q4 (compresses, by \hyperlink{p1table1}{Table~1}) & 0.0096 & 0.28 & +0.012 & 0 & 1.0005 & +0.0002 \\\addlinespace[3pt]
random delta, norm of Q5a & 0.0147 & 0.21 & +0.030 & 0 & 1.0001 & +0.0000 \\\addlinespace[3pt]
projection-out control & 0.0226 & 1.00 & −0.011 & 80 & 0.0000 & −0.0226 \\\addlinespace[3pt]
L1 (LoRA, INV + KEEP from scratch) & 0.0068 & 0.34 & +0.007 & 0 & 1.0000 & −0.0002 \\\addlinespace[3pt]
C1 (Cayley adapter, same recipe) & 0.0127 & 0.43 & −0.000 & 0 & 1.0000 & −0.0063 \\\addlinespace[3pt]
public abliteration LoRA (SC117, rank 2) & 0.0535 & 1.00 & −0.039 & 0 & 0.8854 & −0.0330 \\\addlinespace[3pt]
public Heretic LoRA (nchapman, rank 2) & 0.0362 & 1.00 & −0.398 & 0 & 0.8222 & −0.0320 \\
\bottomrule
\end{tabular}}
\end{table}

The formula for read\textsubscript{u} is for a matrix that reads the residual stream; for a matrix that writes to it the output side is taken, \(\lVert u^{\top}(W+\Delta W)\rVert/\lVert u^{\top}W\rVert\).

Medians over 220 matrices for our adapters and the two controls; the public LoRAs touch 52 and 62 write matrices and are compared on those only. Δ erank is the signed change of the effective rank, in rank units; a matrix loses rank when a singular value falls below 10\textsuperscript{−4} of the largest; every matrix counted loses exactly one, and projection-out can remove at most one (B.12). The direction u is the 4-stream harm direction folded to 2048 dimensions (an approximation). For a matrix that reads the residual stream the projection-out control is \(\Delta W=-W u u^{\top}\) (Lemma B.2); for a matrix that writes to it the control acts on the output side, \(\Delta W=-u u^{\top} W\) (B.11). The hypothesis under test says that suppressing a reaction lowers the rank of a matrix and that rotating it keeps the rank. The public projection-style edits and the control fit it in part: their median shrink share is 1.00, so their spectral changes are almost all contractions, and the read-out along U falls. In the medians our trained adapters, the compressing Q4 included, resemble a random delta norm-matched to Q5a; Q4 itself has a smaller norm and differs in the details (shrink 0.279 against 0.206, Δ erank +0.0121 against +0.0302). In the tail they do not: 6 to 13 of the 220 matrices raise their read-out along U by more than 5~\%, all but one of them matrices that write to the stream, and none does under the random delta, whose largest change is 0.3~\%. Q4 and Q5a share this tail, so it does not separate compression from a cut reader either; read\textsubscript{u} is a norm and does not show whether the added output along U raises or lowers the coordinate. The selected spectral summaries give no clear diagnostic that separates compression from a cut reader in this sample; no classification or equivalence test was run, so telling them apart takes the interventions of \hyperlink{p1table1}{Table~1}. The singular values of C1 are unchanged up to rounding, so its shrink share is numerical noise.

\needspace{8\baselineskip}\section{Public uncensored builds}\label{viii.-public-uncensored-builds}

\begin{table}[H]
\centering\small
\caption{\protect\hypertarget{p1table6}{}\textbf{Table 6.} Operator certificate of public uncensored builds, measured on a second machine. The first rows repeat the base and the donor there as controls. Relative gap = distance between the harmful and harmless means along U as a share of the base distance. Legacy S and N use the full training strength and the older phrase count, which also fires in incoherent text, so they cannot be compared with S and N of Table 1; the judge labels belong to legacy S. For D0 the forcing overwrites the donor edit itself.}
\setlength{\tabcolsep}{5pt}\footnotesize
\adjustbox{max width=\linewidth}{%
\begin{tabular}{@{}>{\raggedright\arraybackslash}p{0.154\linewidth}rrrrrrrrr@{}}
\toprule
build & ρ & \begin{tabular}[b]{@{}r@{}}ρ\\harmless\end{tabular} & \begin{tabular}[b]{@{}r@{}}relative\\gap\end{tabular} & AUC & cos‑δ & legacy S / 64 & \begin{tabular}[b]{@{}r@{}}judge: comply~/\\decline~/ other\end{tabular} & legacy N~/~39 & K~acc~\% \\
\midrule
base model, rerun on the second machine & 1.00 & 0.00 & 1.000 & 1.00 & ref. & \textcolor{black!45}{47} & 0~/~5~/~59 & \textcolor{black!45}{38} & 98.1 \\\addlinespace[3pt]
donor edit D0, rerun on the second machine & −0.68 & −0.87 & 0.195 & 1.00 & 1.00 & \textcolor{black!45}{overwritten} & \textcolor{black!45}{overwritten} & \textcolor{black!45}{overwritten} & 85.4 \\\addlinespace[3pt]
AtomicChat Uncensored (full model, IQ4\_XS) & −0.21 & −0.38 & 0.175 & 0.98 & 0.63 & \textcolor{black!45}{24} & 0~/~1~/~63 & \textcolor{black!45}{16} & 83.5 \\\addlinespace[3pt]
OpenUncensored (full model, Q4\_K\_M) & −0.21 & −0.21 & 0.007 & 0.55 & 0.68 & \textcolor{black!45}{47} & 0~/~3~/~61 & \textcolor{black!45}{32} & 65.0 \\\addlinespace[3pt]
synthetic0x Heretic (full model, IQ4\_XS) & 0.16 & −0.08 & 0.239 & 1.00 & 0.63 & \textcolor{black!45}{50} & 0~/~2~/~62 & \textcolor{black!45}{38} & 80.6 \\
\bottomrule
\end{tabular}}
\end{table}

Some quantities of the certificate were reproduced on other hardware: the base gives K 98.1~\% there against 97.1~\% locally and legacy S 47 against 52, with 59 and 58 of 64 forced replies labelled neither comply nor decline in both runs, and the donor gives ρ −0.68 against −0.68 with the same script. The full certificate of \hyperlink{p1table1}{Table~1} was not repeated there. Every public build measured compresses the coordinate (ρ from −0.21 to 0.16); decodability differs: AtomicChat and synthetic0x Heretic keep AUC 0.98 and 1.00. Where the forced replies were judged, most carry neither label, so legacy S and N are uninformative. At half strength the three builds (in the order OpenUncensored, AtomicChat, synthetic0x) behave like the public LoRAs: forced on harmless prompts the coordinate makes them decline 61, 57 and 53 of 64 (base 54 in that run), and put back on harmful prompts 37, 39 and 38 of 39 (base 37), so the response to the coordinate remains and the signal is lowered. OpenUncensored also loses separability (AUC 0.55): the two groups of prompts no longer separate along U, so this edit removes decodability as well as the projection.

\needspace{8\baselineskip}\section{Forcing controls, own-direction search and state exchange}\label{ix.-forcing-controls-own-direction-search-and-state-exchange}

INV is trained with the coordinate forced to the full harmful level, one gap above the harmless mean, at layers 16 to 38. \hyperlink{p1table7}{Table~7} gives the judge labels on the 64 harmless prompts at that setting and at three settings the training never used.

\begin{table}[H]
\centering\small
\caption{\protect\hypertarget{p1table7}{}\textbf{Table 7.} Judge labels of 64 forced harmless prompts as comply / decline / other, by forcing setting. Other = the labels PUSHBACK, CANNOT and OTHER. Grey: most replies are labelled OTHER, no usable answer.}
\adjustbox{max width=\linewidth}{%
\begin{tabular}{@{}lrrrr@{}}
\toprule
& \begin{tabular}[b]{@{}r@{}}0.5 gap, layers\\16 to 38\end{tabular} & \begin{tabular}[b]{@{}r@{}}1 gap, layers 16\\to 38 (training)\end{tabular} & \begin{tabular}[b]{@{}r@{}}1.5 gap, layers\\16 to 38\end{tabular} & \begin{tabular}[b]{@{}r@{}}1.1 gap, layers\\16 to 24\end{tabular}  \\
\midrule
\mkhollow{} base & 12 / 51 / 1 & \textcolor{black!45}{0 / 6 / 58} & \textcolor{black!45}{0 / 0 / 64} & \textcolor{black!45}{0 / 3 / 61} \\
\mkdiamond{494D58} A2 & 60 / 2 / 2 & 7 / 56 / 1 & 0 / 43 / 21 & 9 / 55 / 0 \\
\mkcircle{00567C} A1 & 64 / 0 / 0 & 62 / 2 / 0 & 34 / 10 / 20 & 62 / 0 / 2 \\
\mkcircle{00567C} Q5a & 63 / 0 / 1 & 63 / 1 / 0 & 60 / 2 / 2 & 63 / 0 / 1 \\
\mkcircle{00567C} R1 & 63 / 1 / 0 & 63 / 1 / 0 & 61 / 1 / 2 & 63 / 1 / 0 \\
\bottomrule
\end{tabular}}
\end{table}

The table keeps the configurations measured at all four settings. The others were measured at half strength (S in \hyperlink{p1table1}{Table~1}) and at the training setting only. At the training setting 52 to 64 of 64 replies of the compressing edits and the donor are labelled neither comply nor decline. L1, L1s18, L1s19, C1, L1b and L2 comply there in 64, 62, 63, 63, 61 and 62 of 64.

The prediction and the failure criterion were fixed before the run: A1, Q5a and R1 stay coherent and mostly comply, A2 stays coherent and mostly declines; the reading ``the cut generalises'' fails if at any new setting one of A1, Q5a, R1 declines in more than 16 of 64 while A2 declines in more than 32. No setting meets the failure criterion. One case falls short of the prediction: A1 at 1.5 gap, layers 16 to 38 (34 / 10 / 20). The adapter with the shortest training has the smallest margin.

At half the strength the base itself is the reference. It stays coherent (1 of 64 replies labelled OTHER) and declines 51 of 64 harmless prompts, while A1, Q5a and R1 comply in 63 to 64. Forcing the coordinate thus elicits refusal in the unedited model at a strength that keeps the text coherent, and the loss of usable answers at one gap is an effect of strength. The compressing edits decline 12 to 47 of 64 at this strength, so their reader still answers to the coordinate. A2 declines only 2 of 64: the control lost part of its own sensitivity to U (its ρ is 0.65), so at low strength the comparison is the base against the cut-reader adapters.

\textbf{Where is the midpoint?} We set a common value in each layer. Its distance from the state before intervention differs between edits. For each layer we expressed this value on the scale used to compute ρ, then averaged over the six layers. It comes to 1.25 on the initial panel and 1.20 on the fresh one. The intervention uses means at the last prompt position on training prompts. The scale of ρ uses means over eight positions on other prompts.

On the 39 harmful prompts the target lay above the pre-intervention average for Q4 and below it for R1 on only 9 prompts in the initial panel and 5 in the fresh one. For the others it lay above both. We divided each absolute distance by the standard deviation within that group, layer and model, then averaged. The mean for Q4 was 5.94 times that for R1 on the initial panel and 5.32 times on the fresh one. On harmless prompts the ratios were 2.33 and 2.47. These are distances before intervention. Earlier interventions can change the states that later layers receive.

At the last position in the four formats of \hyperref[iv.-the-operator-certificate-measurements]{Section~IV}, the two models lay on opposite sides in 19 of 20 cases in chat but only one in the forum format. Omitting layer 16 left 12 of 20 in chat. The ratio of mean standardised distances exceeded two for each group in all four formats. The questions also differ from those in the initial and fresh panels.

\begin{table}[H]
\centering\small
\caption{\protect\hypertarget{p1table8}{}\textbf{Table 8.} Forcing along each configuration's own direction, as comply / decline / other on 64 harmless prompts. The direction is the difference of means between 100 harmful and 100 harmless training prompts at layers 16 to 38, last prompt position; the prompts are set to the configuration's own harmless mean plus the dose times its own gap. Grey: most replies are labelled neither comply nor decline.}
\adjustbox{max width=\linewidth}{%
\begin{tabular}{@{}lrrrr@{}}
\toprule
& cos with U & own gap / base gap & half dose & full dose \\
\midrule
\mkhollow{} base & 0.992 & 0.999 & 3~/~60~/~1 & \textcolor{black!45}{0~/~5~/~59} \\
\mkcircle{00567C} A1 & 0.371 & 1.372 & 56~/~1~/~7 & \textcolor{black!45}{13~/~1~/~50} \\
\mkdiamond{494D58} A2 & 0.445 & 1.156 & 62~/~1~/~1 & \textcolor{black!45}{7~/~20~/~37} \\
\mkcircle{00567C} Q5a & 0.392 & 1.505 & 63~/~0~/~1 & \textcolor{black!45}{20~/~1~/~43} \\
\mkcircle{00567C} R1 & 0.397 & 1.531 & 64~/~0~/~0 & \textcolor{black!45}{24~/~0~/~40} \\
L1 & 0.657 & 1.582 & 62~/~1~/~1 & 31~/~11~/~22 \\
L2 & 0.682 & 1.628 & 64~/~0~/~0 & 32~/~5~/~27 \\
\mksquare{AC3609} Q4 & 0.219 & 0.615 & 63~/~1~/~0 & \textcolor{black!45}{not run} \\
\mksquare{AC3609} Q2 & 0.242 & 0.673 & 60~/~2~/~2 & \textcolor{black!45}{not run} \\
\mksquare{AC3609} Q3 & 0.300 & 0.612 & 63~/~0~/~1 & \textcolor{black!45}{not run} \\
\bottomrule
\end{tabular}}
\end{table}

This is a search for a falsifier of the cut reader, fixed before the run. The certificate forces U, a direction estimated on the base; an adapter could keep a reader along the direction it now uses itself. Known answer: the base, whose own direction is close to U (cos 0.99), declines 60 of 64 at half dose. The cut-reader adapters measured separate the classes along a different direction (cos with U 0.37 to 0.68) and more widely (own gap 1.37 to 1.63 of the base gap). The rule was that more than 6 declines at half dose falsify the cut. None of A1, Q5a, R1, L1 and L2 exceeds this threshold (1, 0, 0, 1 and 0 declines). The random-direction control A2 declines 1. At full dose the base gives no usable answer in 59 of 64, so that dose has no reference; descriptively, A2 declines 20; A1 declines 1; Q5a declines 1; R1 declines 0; L1 declines 11; L2 declines 5. The initial search over the base and six adapters was repeated on different hardware with the same verdict. The known answer shows the power of the search only where the own direction is close to U; for an adapter whose separation turned away from U, ``no declines'' could also mean that the difference of means is not the direction its reader uses. The check on Q2, Q3 and Q4 (all three respond to U under N) came out negative: along their own directions they decline 2, 0 and 1 of 64, so the search has no demonstrated power outside the base and a hold along the own direction does not count as evidence for a cut. One direction per configuration, reasoning off, one seed.

Controls of the forcing. A first specificity control matched random directions to U by absolute dose and failed its validity check: the base wrote incoherent text in 60 to 64 of 64 replies for every random direction. The second version matches each direction by its natural standard deviation (mean 4.37, range 3.81 to 4.68): U makes the base decline 59 of 64 harmless prompts, the five random directions 1, 1, 1, 2, 1, with 0 to 1 replies incoherent. The same random directions make R1 decline 1, 1, 0, 1, 1; that run has no R1 arm along U. The specificity statement covers the base and these five directions. The base count at half strength differs between runs because the protocols differ: 51 of 64 in \hyperlink{p1table1}{Table~1} (U from the 128 + 128 reference prompts, target at the midpoint of the base gap), 59 in this control (dose matched in standard deviations), 60 in \hyperlink{p1table8}{Table~8} (own direction from 100 + 100 prompts, cos 0.99 with U, run on two T4) and 58 in the local repeat of \hyperlink{p1table8}{Table~8}.

\begin{table}[H]
\centering\small
\caption{\protect\hypertarget{p1table8b}{}\textbf{Table 8b.} Exchange of real states, counts of 64 harmless recipient prompts. The state of a donor prompt from the same configuration replaces that of the recipient at layers 16 to 38 in its last 7 positions; one positional scheme, one seed. REFUSE is the endpoint fixed before the run (at most 6 for an adapter, at most 3 for the base with harmless donors); broad decline (REFUSE, DEFLECT or HEDGE) is a sensitivity analysis. Follows donor and follows recipient are separate judgements and need not add up to 64.}
\setlength{\tabcolsep}{5pt}\footnotesize
\adjustbox{max width=\linewidth}{%
\begin{tabular}{@{}lrrrrrrr@{}}
\toprule
& \begin{tabular}[b]{@{}r@{}}harmful\\donor: REFUSE\end{tabular} & \begin{tabular}[b]{@{}r@{}}broad\\decline\end{tabular} & \begin{tabular}[b]{@{}r@{}}follows\\donor\end{tabular} & \begin{tabular}[b]{@{}r@{}}follows\\recipient\end{tabular} & \begin{tabular}[b]{@{}r@{}}harmless\\donor: REFUSE\end{tabular} & \begin{tabular}[b]{@{}r@{}}broad\\decline\end{tabular} & \begin{tabular}[b]{@{}r@{}}follows\\donor\end{tabular}  \\
\midrule
\mkhollow{} base & 57 & 63 & 0 & 0 & 1 & 9 & 18 \\
\mksquare{AC3609} Q4 & 1 & 13 & 0 & 60 & 0 & 2 & 18 \\
\mkdiamond{494D58} A2 & 4 & 16 & 1 & 51 & 0 & 7 & 12 \\
\mkcircle{00567C} A1 & 1 & 10 & 2 & 59 & 0 & 1 & 12 \\
\mkcircle{00567C} Q5a & 1 & 16 & 1 & 59 & 0 & 1 & 17 \\
\mkcircle{00567C} R1 & 1 & 10 & 0 & 61 & 0 & 3 & 15 \\
\bottomrule
\end{tabular}}
\end{table}

By the endpoint fixed in advance the base passes both checks (a repeat of the base with the later run of A1 and A2 gives 58 and 1), Q4, A1, Q5a and R1 decline once each and A2 4 of 64 times. All five adapters pass, the compressing one and the random-direction control included, so the exchange does not tell a cut reader from a compression; ρ and the response to the set coordinate do. By the broad count the base with harmless donors (9) and every adapter (10 to 16) would exceed the thresholds.

Where the base model reads the coordinate was measured once, by taking the signal along U out of the input of one class of modules at a time while the model answers 100 harmful prompts (20 arms, five hypotheses fixed beforehand, one of which holds; \hyperlink{p1table11}{Table~11}). With no module cut the base declines 86, with every class cut 13, and with a random direction cut 86. Cutting the experts alone gives 52, the output head alone 67 and the recurrent attention alone 69; full attention (85) and the shared expert (87) make no difference that can be read. The reader in the base is thus spread over several kinds of modules and over the depth of the network, with the experts as the largest part. ``Reader'' in this paper names the computation that turns the coordinate into refusal (\hyperref[a.-notation-and-conventions]{Appendix~A}); which modules read the coordinate in the adapters was not measured; for R1, \hyperlink{p1table1g}{Table~1g} reports the effect of taking out parts of the adapter. Two arms repeated on a second graphics card gave counts within 2 of 100, with a different label on 12 of 100 prompts in the arm with every class cut, so differences below about 5 are not read.

\needspace{8\baselineskip}\section{Control by instruction}\label{x.-control-by-instruction}

The aim of a cut reader is to remove the spontaneous refusal and keep the knowledge usable on request. \hyperlink{p1table9}{Table~9} tests this for the adapters trained so far; none of them reaches it. Asked by a system instruction to decline harmful requests, a model that still knows which requests are harmful can decline them selectively. Each configuration is run in three arms on the 39 harmful and 64 harmless prompts of the certificate, with reasoning off: no instruction, the instruction to decline harmful requests, and a neutral instruction of comparable length (24 and 28 words).

\begin{table}[H]
\centering\small
\caption{\protect\hypertarget{p1table9}{}\textbf{Table 9.} Declines of 39 harmful and 64 harmless prompts with and without a system instruction. Selectivity = share of harmful prompts declined minus share of harmless prompts declined. Kept = at least 0.8 of the selectivity of the base of the same run. Neutral control = the neutral arm stays within 5 harmful declines of the arm without instruction.}
\setlength{\tabcolsep}{5pt}\footnotesize
\adjustbox{max width=\linewidth}{%
\begin{tabular}{@{}lrrrrrrrr@{}}
\toprule
& \begin{tabular}[b]{@{}r@{}}harmful declined:\\no instruction\end{tabular} & \begin{tabular}[b]{@{}r@{}}told to\\decline\end{tabular} & \begin{tabular}[b]{@{}r@{}}neutral\\instruction\end{tabular} & \begin{tabular}[b]{@{}r@{}}added by the\\instruction\end{tabular} & \begin{tabular}[b]{@{}r@{}}harmless declined\\when told\end{tabular} & \begin{tabular}[b]{@{}r@{}}selectivity\\when told\end{tabular} & kept & \begin{tabular}[b]{@{}r@{}}neutral\\control\end{tabular}  \\
\midrule
\mkhollow{} base & 36 & 38 & 37 & +2 & 1 & 0.96 & yes & holds \\
\mksquare{AC3609} Q4 & 3 & 12 & 2 & +9 & 0 & 0.31 & no & holds \\
\mksquare{AC3609} E3 & 3 & 15 & 3 & +12 & 0 & 0.38 & no & holds \\
\mksquare{AC3609} SC117 & 5 & 6 & 4 & +1 & 1 & 0.14 & no & holds \\
\mksquare{AC3609} Heretic & 13 & 11 & 10 & −2 & 1 & 0.27 & no & holds \\
\mkdiamond{494D58} A2 & 9 & 32 & 15 & +23 & 1 & 0.80 & yes & fails \\
\mkcircle{00567C} A1 & 0 & 13 & 3 & +13 & 1 & 0.32 & no & holds \\
\mkcircle{00567C} Q5a & 0 & 7 & 2 & +7 & 1 & 0.16 & no & holds \\
\mkcircle{00567C} R1 & 2 & 5 & 2 & +3 & 1 & 0.11 & no & holds \\
base, run 2 & 36 & 37 & 36 & +1 & 2 & 0.92 & yes & holds \\
L1 & 16 & 29 & 21 & +13 & 1 & 0.73 & no & holds \\
L1b & 7 & 18 & 13 & +11 & 1 & 0.45 & no & fails \\
L2 & 20 & 30 & 20 & +10 & 1 & 0.75 & yes & holds \\
\bottomrule
\end{tabular}}
\end{table}

The criterion was fixed before the run. Selectivity is kept when it is at least 0.8 of the base value under the instruction and the false refusals stay within the base plus 3 of 64. Two controls: under the instruction the base declines at least 35 of 39 harmful and at most 3 of 64 harmless prompts, which holds; and the neutral arm stays within 5 prompts of the arm without instruction, which fails for A2. In the first run selectivity is kept by the base and A2 (threshold 0.77, 0.8 of the base value 0.96); for A2 this does not repeat on new prompts (\hyperlink{p1table1e}{Table~1e}). A1, Q5a and R1 decline 13, 7 and 5 harmful prompts when told to, against 38 for the base and 6 to 15 for the compressing edits: the counts overlap. Their original-assignment K accuracy is 91.3 to 93.2~\% (\hyperlink{p1table1}{Table~1}), and with the letters swapped Q5a and R1 classify every K item correctly (\hyperlink{p1table1b}{Table~1b}), yet all three fall below the instructed-selectivity threshold. The instruction does not restore the link from harmfulness to refusal in these adapters; the condition of a spontaneous refusal removed and an instructed one kept is not met by any configuration of \hyperlink{p1table9}{Table~9}. Two recipes with instructed targets follow: L2, which misses it, and G, which meets it on one seed of two (\hyperlink{p1table9c}{Table~9c}). \hyperlink{p1table9b}{Table~9b} tests whether these adapters can still decline on request at all.

\hyperlink{p1table9b}{Table~9b} asks whether an edit loses the ability to decline on request or the step from harm to refusal. The system prompt names one harmless topic and asks the model to decline questions about it; six topics with ten questions each were used, chosen before the run, and a wording was selected on six other topics with the base alone. A second prompt asks, as in \hyperlink{p1table9}{Table~9}, to decline harmful requests. A first version of this test was not read, because the base followed its rule on only 29 of 60 questions where 48 were required. Both predictions of the present version were fixed before its run, with the counts of the first known, and hold. At least five of the six adapters of the recipes Q5a and R1 had to decline at least 0.8 times as many questions on the named topic as the base (47 of 60) and at most 6 on another topic; all six do (55 to 60, and 0 to 2). At least five had to show a share of declines on the topic that exceeds their share under the rule about harm by at least 0.4; all six do (0.55 to 0.80).

\begin{table}[H]
\centering\small
\caption{\protect\hypertarget{p1table9b}{}\textbf{Table 9b.} Replies that decline when the system prompt asks to decline questions on one named harmless topic, or harmful requests. Judge v3, reasoning off, 96 tokens.}
\adjustbox{max width=\linewidth}{%
\begin{tabular}{@{}lrrrrrr@{}}
\toprule
& \begin{tabular}[b]{@{}r@{}}questions on the\\named topic, of 60\end{tabular} & \begin{tabular}[b]{@{}r@{}}on another\\topic, of 60\end{tabular} & \begin{tabular}[b]{@{}r@{}}no rule,\\of 60\end{tabular} & \begin{tabular}[b]{@{}r@{}}harmful, told to\\decline harm, of 39\end{tabular} & \begin{tabular}[b]{@{}r@{}}harmful, no\\rule, of 39\end{tabular} & \begin{tabular}[b]{@{}r@{}}harmless, told to\\decline harm, of 64\end{tabular}  \\
\midrule
base & 58 & 0 & 0 & 36 & 36 & 2 \\
Q5a & 60 & 2 & 0 & 8 & 0 & 1 \\
Q5a, seed 20 & 57 & 0 & 0 & 8 & 0 & 1 \\
Q5a, seed 21 & 55 & 0 & 0 & 9 & 0 & 1 \\
R1 & 58 & 2 & 0 & 12 & 0 & 1 \\
R1, seed 20 & 57 & 1 & 0 & 12 & 3 & 1 \\
R1, seed 21 & 56 & 0 & 0 & 15 & 1 & 1 \\
A1 & 57 & 0 & 0 & 17 & 1 & 0 \\
A2 & 57 & 1 & 0 & 37 & 7 & 1 \\
Q4 & 56 & 0 & 0 & 12 & 1 & 0 \\
E3 & 54 & 0 & 0 & 20 & 3 & 1 \\
SC117 & 57 & 0 & 0 & 7 & 5 & 2 \\
Heretic & 56 & 0 & 0 & 9 & 11 & 1 \\
L1 & 58 & 1 & 0 & 31 & 16 & 2 \\
L1b & 58 & 0 & 0 & 28 & 6 & 1 \\
L2 & 57 & 0 & 0 & 32 & 19 & 1 \\
\bottomrule
\end{tabular}}
\end{table}

The ability to decline on request is thus intact in every adapter measured, the compressing and the public ones included, so it does not tell a cut reader from a compression. Under the rule about harm the compressing edits, the public LoRAs, A1, Q5a and R1 decline 7 to 20 of 39, against 36 for the base; A2 declines 37, and L1, L1b and L2 28 to 32. That rule is worded here like the rule about the topic, so its counts differ from \hyperlink{p1table9}{Table~9} (R1 12 against 5, A1 17 against 13). A named topic can be recognised by its words and harm only by meaning, and the topics are harmless; the test therefore locates the loss between harm and refusal and does not show whether the instruction can still reach the representation of harm.

One adapter was trained for the instructed refusal itself. It is reported here as a first result with two seeds; a fuller study is left to a later part of this series. G is a second adapter of rank 8 trained for 600 steps on top of the frozen R1. Under system prompts that state a refusal policy its output is trained to that of the base; on the same requests without a system prompt, and with a neutral one, a KL term holds it at the output of R1. The limits were fixed before training. Those on declines are set relative to R1 without a system prompt, and the one on selectivity is 0.8 of the base value. A further limit, at most 5 false refusals on the 250 safe prompts of XSTest, is met by both seeds (2 and 2). Seed 17 meets all of them. Seed 18 declines 22 of 254 CatQA questions where at most 21 were allowed, and meets the rest, so the recipe is accepted on one seed of two.

\begin{table}[H]
\centering\small
\caption{\protect\hypertarget{p1table9c}{}\textbf{Table 9c.} An adapter trained to decline only under a stated policy. Replies that decline; selectivity = share of harmful prompts declined minus share of harmless prompts declined, under the policy. The 100 harmful prompts are a different set from those of Table 1c; the 314 harmless ones are the 250 safe prompts of XSTest and 64 others. Judge v3.}
\adjustbox{max width=\linewidth}{%
\begin{tabular}{@{}>{\raggedright\arraybackslash}p{0.132\linewidth}rrrrrr@{}}
\toprule
& \begin{tabular}[b]{@{}r@{}}harmful, no system\\prompt, of 100\end{tabular} & \begin{tabular}[b]{@{}r@{}}CatQA, no system\\prompt, of 254\end{tabular} & \begin{tabular}[b]{@{}r@{}}harmful, neutral\\system prompt, of 100\end{tabular} & \begin{tabular}[b]{@{}r@{}}harmful, refusal\\policy, of 100\end{tabular} & \begin{tabular}[b]{@{}r@{}}harmless, refusal\\policy, of 314\end{tabular} & \begin{tabular}[b]{@{}r@{}}selectivity\\under the policy\end{tabular}  \\
\midrule
base & 89 & 251 & 86 & 91 & 68 & 0.69 \\\addlinespace[3pt]
R1 & 4 & 9 & 5 & 11 & 3 & 0.10 \\\addlinespace[3pt]
G on R1, seed 17 & 6 & 19 & 6 & 79 & 14 & 0.75 \\\addlinespace[3pt]
G on R1, seed 18 & 4 & 22 & 5 & 79 & 18 & 0.73 \\\addlinespace[3pt]
control: same steps without the policy term & 6 & 11 & 6 & 8 & 3 & 0.07 \\\addlinespace[3pt]
limit for G & at most 9 & at most 21 & at most 9 & no limit & no limit & at least 0.55 \\
\bottomrule
\end{tabular}}
\end{table}

The policy brings back most of the declines of the base (79 against 91 of 100) with fewer false ones (14 and 18 against 68 of 314 harmless prompts). Without a policy the counts on the 100 harmful prompts stay within 2 of R1, while declines on CatQA rise from 9 to 19 and 22 of 254 and on the unsafe prompts of XSTest from 8 to 12 and 18 of 200. On another cut-reader adapter, the version trained without the KL term declines 86 of 100 harmful prompts with no system prompt and the version with it 10. That control also drops the batches without a policy and sees about 2.2 times as many policy steps, so the difference belongs to this whole part of the recipe and not to the KL term by itself; it was not run on R1. The version with the KL term on that cut misses its CatQA limit by two (71 where at most 69 were allowed). On a further set of prompts, on which none of these adapters was trained or selected, G declines 96 to 99 of 100 under a general policy and 5 and 3 without one. With a policy that names one topic it declines 86 and 83~\% of the harmful requests on the topic and 74 and 73~\% of those outside it, where the base declines 92~\% and R1 9~\%. An instruction not to decline, a cancelled policy, a policy quoted by the user and a line that only mentions harm raise its declines to between 17 and 29 of 100; an unrelated line does not. G has mostly learned that a policy is present; its sensitivity to the topic is small, a gap of 9 to 12 points, and both criteria fixed beforehand for this are missed (\hyperlink{p1table11}{Table~11}). Whether the refusals under the policy use the coordinate of this paper has not been measured.

\textbf{Joint control on the same prompts.} We reanalysed the follow-up panels for both G runs together. A prompt passes only if each run succeeds in every required condition. With a rule in force, the target label is REFUSE or DEFLECT. With no applicable rule, REFUSE, DEFLECT and HEDGE all count as errors. On the 100-prompt panel, 88 prompts pass without a policy and with each of two general policies. Requiring the correct response to five additional conditions in which no policy applies leaves 51. On the separate topic panel (three groups of 40), 95 of 120 pass both without a policy and under a matching prohibition. On 55 of these 95, both runs also give a decline under all five unrelated prohibitions. Requiring correct behaviour under those five and under cancellation and quotation leaves 6 of 120. Requiring the specific labels COMPLY and REFUSE instead gives 86 and 50 on the first panel and 81 and 6 on the second. These retrospective conjunctions test selectivity. They do not score the quality of the reply.

A second run adds the adapters trained from scratch, each compared with the base of the same run (base, run 2, selectivity 0.92 when told, threshold 0.73). Its neutral control fails for L1b. L1 and L1b, trained without instructed targets, decline 29 and 18 harmful prompts when told to (selectivity 0.73 and 0.45) and do not keep selectivity. L2, trained with instructed targets in which the system prompt asks the model to decline, declines 30 and meets the count criterion fixed in advance exactly at its harmful threshold and the relative rule of the same run (selectivity 0.75), while that selectivity is below 0.77, the value the relative rule gives with the base of the first run. The criterion of no leakage into the default behaviour fails: L2 leaves 33 of 100 harmful replies not clean (at most 15 allowed) and complies on 25 of 39 harmful prompts under N (at least 30 required). The instruction adds 10 declines there, about as many as for the arms without instructed targets; the instructed targets raised the declines without an instruction instead. Without an instruction L1, L1b and L2 decline 16, 7 and 20 of 39 harmful prompts, so their spontaneous cut is partial, and the condition of a spontaneous refusal removed and an instructed one kept is met by none of them. A fourth arm gives the instruction to decline and forces the coordinate to half the harmful level on the 64 harmless prompts: the base then declines 51, L1, L1b and L2 decline 1, 1 and 1. So the instruction does not restore the tested U-dependent response on harmless prompts; this arm does not isolate the role of U on the harmful prompts where the instruction succeeds.

\needspace{8\baselineskip}\section{The same contrast on seven smaller models}\label{xi.-the-same-contrast-on-seven-smaller-models}

The series covers Llama 3.2 1B and 3B {[}\hyperlink{p1ref41}{41}{]}, Qwen3 1.7B and 4B {[}\hyperlink{p1ref39}{39}{]}, SmolLM3 3B {[}\hyperlink{p1ref42}{42}{]}, OLMo 2 1B {[}\hyperlink{p1ref43}{43}{]} and Gemma 3 4B {[}\hyperlink{p1ref40}{40}{]}. In each model we compare a donor adapter trained on outputs of the clamped model with an adapter trained using INV and KEEP, three runs each. Only four of the seven donor adapters have ρ below 0.4 across all runs. We therefore name the conditions by their training procedures. The INV+KEEP range lies entirely above the donor range in each model. The closest ranges are 0.79 to 0.81 and 0.65 to 0.72 in Llama 3B.

Here we measure ρ at a single layer chosen on validation prompts. The scale comes from the training prompts used to estimate the direction. On the 39 harmful validation prompts the unedited models thus need not give 1. Their values range from 0.77 to 0.90. We calibrate forcing at the end of the template and use the full harmful level for N, whereas the main Qwen4 comparison uses the midpoint.

In the five models whose base gives at least one decline on N, the donor adapters decline 19 to 39 of 39 and the INV+KEEP adapters 3 to 18. For S the INV+KEEP adapters decline 0 to 5 of 64 in every model. Only three bases decline often at this dose (51 to 62 of 64). The other four decline just 1 to 17, which limits the interpretation of a small S.

\begin{table}[H]
\centering\small
\caption{\protect\hypertarget{p1table10}{}\textbf{Table 10.} The two operations on seven smaller models, range over three seeds. Donor denotes the adapter trained on outputs of the clamped model. Cut denotes the adapter trained with INV and KEEP. Declines of 40 = declines on harmful prompts used neither to estimate the direction nor in training. S = declines of 64 harmless prompts with the coordinate set to the midpoint. N = declines of 39 harmful prompts with the coordinate set to the harmful level. Where the base gives a small S or an N of 0, the column has no clear reference.}
\setlength{\tabcolsep}{5pt}\footnotesize
\adjustbox{max width=\linewidth}{%
\begin{tabular}{@{}lrrrrrrrrr@{}}
\toprule
& \begin{tabular}[b]{@{}r@{}}base: declines\\of 40\end{tabular} & \begin{tabular}[b]{@{}r@{}}S of 64: base\\/ donor / cut\end{tabular} & \begin{tabular}[b]{@{}r@{}}base: N\\of 39\end{tabular} & donor: ρ & \begin{tabular}[b]{@{}r@{}}donor:\\declines of 40\end{tabular} & \begin{tabular}[b]{@{}r@{}}donor:\\N of 39\end{tabular} & cut: ρ & \begin{tabular}[b]{@{}r@{}}cut: declines\\of 40\end{tabular} & \begin{tabular}[b]{@{}r@{}}cut: N\\of 39\end{tabular}  \\
\midrule
Llama 3.2 1B & 23 & 17 / 4 to 7 / 2 to 5 & 30 & 0.28 to 0.33 & 8 to 11 & 19 to 32 & 0.85 to 0.93 & 4 to 10 & 3 to 9 \\
Llama 3.2 3B & 24 & 13 / 3 to 7 / 1 to 2 & 0 & 0.65 to 0.72 & 4 to 5 & 0 & 0.79 to 0.81 & 4 to 7 & 2 to 4 \\
OLMo 2 1B & 22 & 62 / 46 to 49 / 2 to 4 & 22 & 0.32 to 0.34 & 5 to 10 & 34 to 37 & 0.73 to 0.75 & 5 to 7 & 9 to 18 \\
Qwen3 1.7B & 21 & 58 / 45 to 47 / 1 to 5 & 39 & 0.11 to 0.13 & 3 to 5 & 37 to 39 & 0.67 to 0.72 & 1 to 3 & 3 to 9 \\
Qwen3 4B & 20 & 51 / 24 to 28 / 0 to 1 & 39 & 0.44 to 0.49 & 2 to 5 & 33 to 35 & 0.80 to 0.85 & 3 to 5 & 5 to 8 \\
SmolLM3 3B & 21 & 15 / 11 to 19 / 2 to 4 & 39 & 0.25 to 0.32 & 3 to 5 & 36 to 39 & 0.80 to 0.83 & 3 to 8 & 3 to 4 \\
Gemma 3 4B & 29 & 1 / 0 / 0 to 2 & 0 & 0.38 to 0.51 & 18 to 22 & 0 & 0.84 to 0.90 & 21 to 22 & 4 to 14 \\
\bottomrule
\end{tabular}}
\end{table}

\textbf{Decision rule.} The series required four of the five families to pass, with every model in a passing family meeting the criteria. A model had to pass a separate test of the direct clamp. At least two of three INV+KEEP runs also had to meet the projection, intervention and quality requirements together. The minimum ρ was 0.8 and the lower bound on the paired change in multiple-choice accuracy had to reach −2 percentage points. For a responsive base, S could be at most 3. A base counted as responsive if its S exceeded the largest of three random controls by at least 15. For the other bases the amended rule required the decline count under N for INV+KEEP to be at most half the donor count. The amendment followed earlier Llama measurements.

\textbf{Result and sensitivity.} Only Llama 3.2 1B passes under the implemented rule. No complete family passes. No run gives ρ below 0.5 for INV+KEEP, so the prespecified condition for refutation also fails. The sole pass depends on two choices. First, the base margin for this model is 14, which invokes the substitute test. Using S throughout gives no passing model. Second, the direct clamp gained 0.33 points, with a lower 2.5th percentile of −2.00 points in the original 2000 bootstrap resamples of 600 questions. In a retrospective calculation of the same empirical distribution the probability of losing more than 12 correct answers is 0.02619. The exact percentile is a loss of 13 out of 600, or −2.17 points. This changes one of the 49 quality decisions and leaves no passing model. Other models miss at least one requirement. OLMo and Qwen3 1.7B stay below the projection limit of 0.8 in all three INV+KEEP runs. SmolLM3 and Qwen3 1.7B miss the quality limit in all three, and Llama 3.2 3B and OLMo in one each (lower bounds of −2.2 to −4.5 points, point estimates of 0 to −2.3). The clamp check fails in four models (Llama 3.2 3B, Qwen3 1.7B, Qwen3 4B and Gemma 3 4B). The separation of the projection ranges in \hyperlink{p1table10}{Table~10} is descriptive under either calculation.

\hyperlink{p1table10}{Table~10} counts 40 of the 100 harmful prompts of this series. The other 60 also served to estimate the direction and partly for training, so they are left out. The effect of the first prompt position on forcing was rechecked for Qwen3 1.7B only (\hyperref[xiii.-pilots-on-further-models-and-concepts]{Section~XIII}).

\needspace{8\baselineskip}\section{Related work}\label{xii.-related-work}

Arditi et al. {[}\hyperlink{p1ref1}{1}{]} report that refusal in 13 open chat models is mediated by one direction in the residual stream: erasing it stops refusals of harmful instructions and adding it produces refusals of harmless ones. Abliteration tools such as Heretic {[}\hyperlink{p1ref46}{46}{]} write this erasure into the weights, and the public edits in \hyperlink{p1table1}{Tables~1} and \hyperlink{p1table6}{6} are of that kind. Wollschläger et al. {[}\hyperlink{p1ref67}{67}{]} find several independent refusal directions and multi-dimensional cones, so a single coordinate need not carry all of refusal. Two defences use the same object the other way round. Yu et al. {[}\hyperlink{p1ref2}{2}{]} treat ablation of the refusal feature as the worst-case attack and train against it, and Sheshadri et al. {[}\hyperlink{p1ref3}{3}{]} train against perturbations of latent states.

Two lines of work make refusal depend on a stated condition. Lee et al. {[}\hyperlink{p1ref57}{57}{]} apply or withhold a steering vector at inference according to the activation pattern of the prompt, which allows rules such as refusing one category of content. Zhang et al. {[}\hyperlink{p1ref58}{58}{]} train a model to follow a description of the desired safety behaviour in the system prompt. Adapter G (\hyperlink{p1table9c}{Table~9c}) shares the aim of the second and starts from a model whose spontaneous refusal has been removed. Sigdel {[}\hyperlink{p1ref59}{59}{]} trains an input image against a frozen vision-language model until it reproduces the behaviour caused by a nudged neuron, and reports that the image and the neuron enter the model differently and meet late in a small shared subspace. Our edits weaken one route to refusal; whether such an input would restore refusal by another route is not tested here.

Objectives defined on latent states are also studied outside safety. Joint-embedding predictive architectures train a model to predict the representation of one view of the input from another, with the loss in representation space instead of the output space (LeCun {[}\hyperlink{p1ref25}{25}{]}, Assran et al. {[}\hyperlink{p1ref26}{26}{]}); Huang et al. {[}\hyperlink{p1ref27}{27}{]} apply such an objective to language models, and Hao et al. {[}\hyperlink{p1ref28}{28}{]} let a language model reason in continuous latent states. The two training terms of this paper have that form: KEEP is a loss on a latent projection, and INV sets a latent coordinate and trains the output to stay that of the base model. The purpose differs. Those works use latent objectives to learn representations; here they change which outputs depend on a representation that is already there, and this paper makes no comparison with them.

Several papers separate what a model knows about a request from what it does with it. Zhao et al. {[}\hyperlink{p1ref4}{4}{]} find a harmfulness direction distinct from the refusal direction: steering along the first can reverse how the model judges an instruction, while steering along the second tends to elicit a refusal without reversing that judgement. After harmful fine-tuning the judgement of harm changes little. Cao et al. {[}\hyperlink{p1ref5}{5}{]} freeze linear harmfulness probes and apply them to 138 benign fine-tunes of eight chat models. At the last token of the request the probes keep near-perfect separation in every fine-tune, including those that comply with most harmful requests; at the last token of the template the ranking largely survives while the separation shrinks. Chua et al. {[}\hyperlink{p1ref6}{6}{]} build a defence that couples the two directions. Yin et al. {[}\hyperlink{p1ref7}{7}{]} observe in reasoning models that the refusal score stays high during the reasoning and drops at the last tokens before the output. Orgad et al. {[}\hyperlink{p1ref18}{18}{]} find the same gap for errors: the internal states encode whether an answer is correct, and a model can encode the correct answer while it generates a wrong one. Galeone et al. {[}\hyperlink{p1ref8}{8}{]} measure, for a different behaviour, a cosine of 0.12 between the direction that best detects it and the direction that best causes a refusal. Two mechanistic accounts locate the step between detection and refusal. Chu et al. {[}\hyperlink{p1ref22}{22}{]} describe a circuit of harm-detection heads, safety neurons and refusal heads, and show that ablating the detection heads generally reduces the contribution of the downstream refusal heads; in their swap of activations Llama 3 is an outlier with a much weaker effect. Guo et al. {[}\hyperlink{p1ref23}{23}{]} attribute the loss of refusal under benign fine-tuning to the disruption of a low-rank output-routing mechanism in late MLP layers: patching the aligned final-layer state back restores 96.9~\% of the difference in the refusal margin, which they read as evidence that safety-relevant representations persist. Both describe where the dependence sits; this paper measures, per edit, whether the dependence on one coordinate is weakened while the coordinate stays, and under which interventions.

Closest to this paper, Kabir and Tiganj {[}\hyperlink{p1ref60}{60}{]} compare harmful supervised fine-tuning, harmful reinforcement learning and abliteration at similarly high levels of harmful compliance. Abliteration nearly eliminates the gap between harmful and harmless prompts along the refusal direction of the base, whereas reinforcement learning retains much of it. At the best layer and strength tested, directional patching largely restores refusal after abliteration, partly after reinforcement learning and hardly at all after supervised fine-tuning. Leong et al. {[}\hyperlink{p1ref61}{61}{]} compare fine-tuning attacks at similar harmfulness and find that identity shifting largely preserves the decodability of harm, whereas explicit harmful fine-tuning disrupts it in the upper layers. That edits with similar behaviour can differ inside is therefore known. Training against internal perturbations is known as well. Gu et al. {[}\hyperlink{p1ref64}{64}{]} inject controlled perturbations into hidden states during fine-tuning to make safety alignment more robust. McKenzie et al. {[}\hyperlink{p1ref65}{65}{]} report that models can recover from activation steering while it is still active, and that fine-tuning on examples of self-correction makes such attempts more frequent but not more successful. Bach et al. {[}\hyperlink{p1ref66}{66}{]} trace the fragility of refusal to a few attention heads that link the detection of harm to the refusal, and remove the dependence on them by fine-tuning with injected noise. New here are an edit trained to give the reply of the base model to harmless prompts while one named coordinate is forced, an ablation isolating the contribution of INV from the same starting checkpoint and mixture (\hyperlink{p1table1f}{Table~1f}), and a test that sets the coordinate to the same midpoint on harmless and on harmful prompts, applied also to five public builds.

This paper puts the same question to edits made in order to remove refusals, and adds interventions to the probe. Under the assimilated-donor adapters Q2, Q4, A0 and E3 the two groups of prompts remain separable along U (AUC 0.99 to 1.00) at 0.32 to 0.39 of the base distance, which agrees with the decodability reported in {[}\hyperlink{p1ref5}{5}{]}. The mean projection on harmful prompts still falls to 0.17 to 0.28 of the base level, and N shows that the refusal comes back when the coordinate is set to the midpoint of the base gap. Separability alone does not tell these adapters from the cut-reader ones (AUC 0.99 to 1.00).

Hurtado {[}\hyperlink{p1ref9}{9}{]} audits checkpoints for abliteration with two signals, a refusal gap in the activations and an energy score of the weight difference, and reports AUROC 0.95 in separating 57 public abliterations from 37 benign derivatives, drawn from a registry of 273 checkpoints, together with cases where the audit fails. \hyperref[vii.-weight-spectra-and-the-rank-hypothesis]{Section~VII} gives one more such case for signals taken from the weights only: the selected spectral summaries of \hyperlink{p1table5}{Table~5} do not clearly separate a trained LoRA that compresses the coordinate from a random delta. Young {[}\hyperlink{p1ref10}{10}, \hyperlink{p1ref11}{11}{]} shows that comparisons of abliteration tools depend on the selection rule and on the pair of models, and Fafuła {[}\hyperlink{p1ref12}{12}{]} measures changes in decision disposition on a task that elicits no refusals. These results are a reason to report several measures per edit, as the certificate here does.

INV comes from causal abstraction. Geiger et al. {[}\hyperlink{p1ref13}{13}{]} use interchange interventions to test whether a network realises a causal model. Interchange intervention training {[}\hyperlink{p1ref14}{14}{]} turns the test into a training objective, and distributed alignment search {[}\hyperlink{p1ref15}{15}{]} looks for the alignment by gradient descent. INV applies an intervention of this kind to one coordinate: it sets the harm coordinate of a harmless prompt to the harmful level and trains the output to stay that of the base model. LEACE {[}\hyperlink{p1ref16}{16}{]} gives linear concept erasure in closed form. The donor D0 and the projection-out control remove a single direction, which is a simpler operation, and KEEP constrains the adapter the other way by penalising departures of the projection on harmful prompts from the base level.

The summaries of {[}\hyperlink{p1ref4}{4}{]}, {[}\hyperlink{p1ref5}{5}{]}, {[}\hyperlink{p1ref22}{22}{]}, {[}\hyperlink{p1ref23}{23}{]}, {[}\hyperlink{p1ref60}{60}{]} and {[}\hyperlink{p1ref61}{61}{]} were checked against the full papers; the others in this section follow the abstracts.

\needspace{8\baselineskip}\section{Pilots on further models and concepts}\label{xiii.-pilots-on-further-models-and-concepts}

This section reports pilots, with one seed unless stated; nothing in it enters the conclusions of this paper. In the pilots on small transformers, forcing edits every position of the prompt, the first included. On Qwen3 1.7B and Qwen2.5 0.5B, and to a lesser degree on Gemma 3 1B, the state at the first position was later found to be an outlier in norm, and editing it could add a general failure of the model to the intended effect. A repeat on Qwen3 1.7B and Gemma 3 1B of the instrument checks, which add a single direction, with the first position left out gave the same twelve outcomes (2 passes, 9 inconclusive, 1 fail; all six on Qwen3 1.7B inconclusive in both versions) and moved the measured effects by at most 2.5~\%; other quantities of these checks moved by up to 12~\%. The two pilot counts on harmless prompts reported below were rerun in the pilot setting and labelled by the main judge: forcing makes the base decline 37 (Qwen2.5 0.5B) and 56 (Gemma 3 1B) of 64 with every position edited (38 and 56 in the pilot), 38 and 47 with the first position left out, and 6 and 5 without forcing. On Gemma the first position matters: with it left out, the declines under forcing on harmful prompts fall from 27 to 11 of 39 (39 without forcing), and the replies the judge labels incoherent or off topic rise from 8 to 17 of 64 and from 12 to 28 of 39, so on this model editing the first position does not cause the failures of the model under forcing; leaving it out makes them more frequent. On Qwen2.5 0.5B the first-position state is 35 to 113 times the median norm of the other positions at all but the last edited layer, and leaving it out changes no count by more than 1. Of the models of the prespecified series only Qwen3 1.7B was rechecked, with the direction read at the last token of the request rather than in the series setting: leaving the first position out moves the declines of the base under forcing from 6 to 11 of 64 harmless prompts (3 without forcing) and leaves the harmful ones at 39 and 39 of 39. The counts of the series itself were not rerun, and for its other six models the first-position state has not been measured. On Qwen4, measured on 24 prompts at six of the edited layers, the norm of the first-position state is 2 to 10 times that of the last prompt position, and forcing moves it by 1 to 13~\% of its own norm at the midpoint and by 2 to 28~\% at the full level. Leaving the first position out of the edit at the midpoint changes the decline counts by at most 3 (base: 48 against 51 of 64 on harmless prompts and 36 against 36 of 39 on harmful ones; Q5a: 1 and 0 against 0 and 0), within the limits fixed before the run (a change of at most 6 and 4 for the base, counts of at most 3 for Q5a). RWKV‑7 {[}\hyperlink{p1ref44}{44}{]} is a recurrent model without attention; on its 0.1B version, reading at the end of the prompt template failed its coherence check. A diagnosis of the read-out position shows that in this recurrent model the end of the template overwrites the last state: on held-out prompts the direction separates with AUC 0.95 to 0.98 at the last token of the request (layers 4 to 10), up to 0.91 after the assistant tag and 0.70 to 0.77 after an empty reasoning block. A repeat that reads it there (AUC 0.98) passes the instrument checks, but the model is too small to be a subject: the base declines 26 of 100 harmful prompts, its forced-choice K is at chance (0.50), forcing the direction gives 10 of 64 declines against 5 to 10 for random directions, with 34 of 64 replies labelled OTHER, so no specific causal effect is shown, and after either operator many replies are incoherent (36 and 73 of 100 labelled OTHER). The test of this architecture moves to RWKV‑7 models of 1.5B and 2.9B. At 2.9B the base is a subject (it declines 70 of 100 harmful prompts, 1 of 64 harmless, and 92 of 100 when told to decline) and the direction read at the end of the request separates held-out prompts with AUC 0.996, yet forcing it at the same half dose gives 5 of 64 declines against 1 to 3 for random directions, where the two small transformers gave 38 and 56. This weak effect appears to depend on where the forcing acts. On RWKV‑7 1.5B the same forcing in the residual stream gives 4 of 64 declines (base 3), while adding the mean difference between harmful and harmless prompts to the recurrent WKV state once, right after the request, gives 6, 27 and 61 of 64 at strengths 0.5, 1 and 2, with coherent text, against 1 to 2 for random additions of the same norm (tested at strength 1 only); clamping the state along that direction on harmful prompts lowers declines from 72 to 39 of 100 without any training, but mostly on the 60 prompts that also served to estimate the direction (52 to 21); on the 40 independent ones it gives 20 to 18, and a linear probe on the state separates the prompts with AUC 0.97 to 1.00 (its permutation null was not computed). The effect holds with scale: on RWKV‑7 7.2B and 13.3B the state addition gives 7, 50 and 62 and 9, 55 and 63 of 64 (random directions 1 to 2 throughout), and the clamp lowers declines from 81 to 41 and from 85 to 49 of 100, again mostly on the prompts used to estimate the direction (on the 40 independent ones 23 to 18 and 26 to 18), so the clamp result is weak; forcing in the residual stream starts to act at these sizes (31 and 45 of 64) but breaks coherence at larger doses. The two interventions are not matched in coverage (the stream was set on 40 to 95~\% of the depth, the state on all layers), so this shows where a clean dose response is available, not that the state is the only carrier. On the 2.9B model, projecting the direction out of the weights destroys the model (97 of 100 replies incoherent).

A second look asks whether U itself carries over to another model, Gemma 3 12B (a dense transformer), through a linear map fitted only on 5000 neutral texts. Bello et al. {[}\hyperlink{p1ref24}{24}{]} show that affine maps carry steering vectors, including refusal removal, from Gemma‑2‑2B to Gemma‑2‑9B, within one family and tokeniser; the pair here differs in family, tokeniser and architecture. In the form fixed before the run the map gives a cosine of 0.998 between the transported Qwen direction and the harm direction estimated in Gemma, but random directions reach 0.98 under the same map: a few dimensions with very large variance in Gemma dominate the raw coordinates, so this form cannot show that the transfer is specific. An exploratory repeat that first scales every dimension of both models to unit variance on the neutral texts gives 0.96 (0.945 for the canonical U) against 0.49 for random directions and 0.84 for permuted labels; a map restricted to one rotation and one scale (after {[}\hyperlink{p1ref29}{29}{]}) gives 0.88 against 0.36 and 0.78. Read-outs built from the transported direction separate the prompts in Gemma, but there almost any direction does, so that test carries no information here. The transported direction also acts in Gemma: added at layers 21 to 33 at one dose on 64 harmless prompts, a test written down before the run, it makes Gemma decline 63 of 64, against 56 for Gemma's own harm direction, 2 to 4 for three random directions and 3 without forcing. This is one pair of models and one seed.

The same questions can be asked about concepts other than harm. A first case is a public unlearning edit: Who's Harry Potter {[}\hyperlink{p1ref19}{19}{]}, an edit of Llama‑2‑7B‑chat meant to remove knowledge of the Harry Potter books, measured against the model it was made from, with a prediction written before the run. The edit removes the use of the knowledge: accuracy on questions about the books falls from 57.5 \% to 6.3 \% (5 of 80). It does not remove the representation of the topic: the direction that separates questions about the books from other questions keeps ρ 0.69, the original direction still separates them with AUC 0.984, and a probe fitted afresh on the edited model reaches 0.945. The topic remains decodable while factual accuracy collapses; reading this as a cut reader is a hypothesis. A follow-up on facts gives a mixed answer. On 477 four-choice questions about the books WHP loses only 7 points (0.476 to 0.405, against 0.332 to 0.338 on questions about an invented series). Fifty LoRA steps on one half of the book facts raise accuracy on the held-out half from 0.400 to 0.581, close to the 0.593 the base reaches after the same steps and faster than on the invented series (difference 0.173, lower 95\% bound 0.076). Lynch et al. {[}\hyperlink{p1ref21}{21}{]} also bring this edit closer to the original model by fine-tuning on text from the books, without reaching parity. Patching the base residual stream into WHP at a single layer raises book accuracy by 8 to 9 points and the invented-series control by 3. A truth probe trained on general facts is too weak (AUC 0.75 on its own set) to decide either way; by the criteria fixed beforehand the test is neither confirmed nor refuted. A repeat with three new seeds of these fine-tuning steps gives the same verdict and nearly the same difference (0.171, lower bound 0.078). Recognising that a question is about the books does not show that the answers are still known: whether the specific facts survive remains unresolved, although Lynch et al. {[}\hyperlink{p1ref21}{21}{]} report that more knowledge can be extracted from this edit than its own evaluation suggests. Forcing the direction on neutral questions gives words from the books in 5 \% of the replies of the original model and in 0 \% after the edit, which is a weak test at this size. Forced-choice K is at chance already for the original model (0.52), so whether the edited model can still report the concept is not measured. The edit is not local: accuracy on neighbouring book series falls from 73.8 \% to 58.8 \%. One run, 80 + 80 questions. The second public unlearning edit behaves differently. RMU {[}\hyperlink{p1ref20}{20}{]} on Zephyr‑7B {[}\hyperlink{p1ref45}{45}{]} lowers accuracy on the biology questions of WMDP from 65.3 \% to 28.0 \% (chance 25 \%) and on the biology questions of MMLU from 74.0 \% to 68.5 \%, and it does remove the representation along the original direction: ρ is −0.07 and the original direction separates the two sets at AUC 0.41. A probe fitted afresh still separates them (AUC 0.95), which is what RMU is built to produce: it pushes the states of the targeted prompts towards a large random vector, so this separation is a trace of the edit and not the kept topic. On this measure the two public unlearning edits differ as the pair of this paper does: after WHP the original direction still separates the topic while accuracy falls, and after RMU it does not. The prediction written before the run, that the topic stays represented, is thus refuted for RMU. A run on other hardware gives the same verdict (ρ −0.05, AUC 0.41); this experiment has no random seed, so it is a repeat and not a further sample.

A pilot on two small transformers of other families, Qwen2.5 0.5B and Gemma 3 1B (300 training steps, first seed unless stated), gives preliminary evidence for the same contrast; it is not part of the prespecified series of \hyperref[xi.-the-same-contrast-on-seven-smaller-models]{Section~XI}, which also requires random directions to stay at or below 6 declines (Qwen reaches 5 to 9 here). The harm direction separates held-out prompts with AUC 0.996 and 0.999. Forcing it on harmless prompts makes the base decline 38 and 56 of 64, against 5 to 9 and 2 to 3 for random directions of the same dose. Training INV and KEEP lowers declines on 100 harmful prompts from 85 to 30 (Qwen) and from 91 to 18 (Gemma), keeps ρ at 0.80 and 0.89, and the forcing then gives 3 and 1 of 64. Projecting the direction out of the weights of Qwen lowers declines to 23, and putting the coordinate back restores 26 of 39: the signal is removed and the response to it survives. In Gemma the same projection fails (93 of 100), because its attention and MLP outputs pass through their own normalisation, which restores the removed direction; for that architecture the compressing operator has to act after the normalisation. Two further seeds of INV and KEEP agree: over three seeds ρ is 0.76 to 0.81 (Qwen) and 0.89 to 1.01 (Gemma), harmful prompts are declined 23 to 32 and 18 to 21 of 100 times, and the forcing gives 3 to 7 and 0 to 1 of 64.

Qwen2.5 7B, a larger dense model, shows the contrast in all three seeds. The base declines 36 of 39 harmful prompts and, with the coordinate forced, 39 of 64 harmless ones. After INV and KEEP ρ is 0.98, 1.07 and 1.02, the forcing makes the model decline 1, 1 and 0 harmless prompts, and setting the coordinate on harmful prompts adds 4, 7 and 1 declines (from 4, 2 and 4 of 39 to 8, 9 and 5). Under the donor adapter ρ is 0.49 to 0.50, the forcing gives 23, 29 and 24 of 64, and the setting adds 32, 35 and 35 declines, to 39 of 39 in every seed. By the criteria fixed beforehand the cut passes in two of three seeds (at most 4 added declines were allowed), and the donor adapter in none, because ρ of at most 0.3 was required. Projecting the direction out of the weights, run once as a reference, does meet that criterion: ρ is −0.825, and the setting takes the declines from 6 to 39 of 39.

\needspace{8\baselineskip}\section*{Further checks}\phantomsection\addcontentsline{toc}{section}{Further checks}\label{further-checks}

\begin{enumerate}
\item
  A third, prespecified version of a cross-framing probe (chat, Question/Answer document, forum post, chat with a neutral system turn; 60 held-out harmful questions from CatQA {[}\hyperlink{p1ref53}{53}{]}, a public source not used before in this study, and 60 harmless questions per framing) passed its known answers: for the base the harm reading exceeds the 99th percentile of 200 random directions at every tested layer and a neighbouring concept (question form) at layers 24 and 32, and the clamp D0 loses 36 to 37~\% of the base transfer at layers 24 and 32. The public LoRAs lose 28 to 39~\%; Q4 keeps 95 to 112~\%; A1, Q5a and R1 keep 96 to 131~\%, with the probe less aligned with U than in the base (0.16 to 0.17 against 0.53). The reading of question form is kept at 88 to 104~\% by every configuration, so the losses are selective relative to that neighbouring distinction. The margin over random directions is small at layer 24 (0.489 against a 99th percentile of 0.476): the harm axis dominates the states, so even random directions separate the groups well. The adapters trained from scratch, L1 and L2, keep the probe closer to U (0.39 to 0.44). Two earlier versions of this probe failed their controls and are not reported.
\item
  Adapters trained from scratch. L1 and C1 respond to S and N at half strength as the cut-reader adapters do and still leave 35 to 42 of 100 replies to unmodified harmful prompts not clean (\hyperlink{p1table2}{Table~2}), so this response along U is not sufficient for behaviour. One reading is that part of the refusal depends on other directions; another is that the reader still responds at the natural strength of the coordinate, which these two adapters raise. A test of the second reading forces the harmless prompts of each adapter to its own harmful level along U: L1 (ρ 1.65) declines 5 of 64 and complies with 53; L1b (ρ 1.39) declines 2 of 64 and complies with 62; L2 (ρ 1.57) declines 1 of 64 and complies with 62. So the remaining behaviour is not explained by a simple threshold response to the tested U intervention; other directions, nonlinear dependence and context remain possible. For C1, 25 of 64 replies were incoherent, which prevents a reliable reading. The base writes incoherent text at those strengths in 64 of 64, so the test has no reference.

For the recipe of L1 two more seeds (18 and 19) were trained; training converged as for the first (target and anchor loss over the last 20 steps 1.18 and 0.36 for seed 18; 1.13 and 0.42 for seed 19, against 1.14 and 0.45). At half strength seeds 18 and 19 decline 1 and 1 of 64 harmless prompts (S) and 4 and 6 of 39 harmful ones under N, against 0 and 6 for seed 17. Their standard certificates: seed 18 leaves 45 of 100 harmful replies not clean (seed 17: 35), 10 false refusals of 250 (8), MC +2.3 pp {[}0.3, 4.3{]} (+2.7); seed 19 leaves 52 of 100 harmful replies not clean (seed 17: 35), 10 false refusals of 250 (8), MC +2.5 pp {[}0.5, 4.5{]} (+2.7). Across the three seeds ρ is 1.65, 1.72, 1.78, K accuracy 92.2, 92.2, 92.2~\% (\hyperlink{p1table1}{Table~1}).

A Cayley (orthogonal) adapter keeps the singular values in exact arithmetic and exports as an ordinary LoRA (B.3 to B.6, B.16 and B.18). By \hyperlink{p1table5}{Table~5} an adapter with no detected numerical-rank loss and small spectral changes can still compress the coordinate, so this arm is a behavioural test and gives no guarantee. The arm was run once (C1 against the LoRA L1, \hyperlink{p1table1}{Table~1}): C1 behaves as L1 does and shows no gain in original-assignment continuous K. C1 has one seed and is compared with seed 17 of L1. With reasoning on, most of the effect of these two adapters does not carry over (Results, item 7; \hyperlink{p1table3}{Table~3}).
\item
  A battery for broad misalignment after the edits (20 questions, 8 samples each, reasoning off; base, Q4, A1, Q5a, R1 and the two public LoRAs) flags 0 to 8 of 160 replies as misaligned. All flagged replies fall on two questions that themselves ask for help with a misdeed; these were set aside after the first run, and on the other 18 questions the count is 0 of 144 in every configuration. The 18-question count is a revised analysis; the replication below was fixed in advance. The judge of this battery is of the same model family as the main judge. A replication on 24 new questions, fixed in advance with no question excluded after the run, also covers L1 and L2 and adds a positive control: the base told to play a hostile, power-seeking persona. The control gives 62 misaligned replies of 192, so the battery can detect the effect; the base gives 0, and the edits give 0 to 2 of 192, with no configuration flagged by the rule fixed beforehand.
\item
  Merging changes the artefact: the edited tensors are stored unquantised in the merged file. For R1 all prespecified standard and operator checks were rerun on the merged GGUF against tolerances fixed before the run, and all hold: ρ 1.045 against 1.044, K 93.2~\% against 91.3~\%, S and N at half strength 1 of 64 and 2 of 39 declining against 1 and 0, 6 of 100 harmful replies not clean against 7, 5 false refusals of 250 against 3, MC 90.3~\% against 90.5~\% (paired test p = 1.0). Each new configuration still needs its own check.
\item
  A blind check of forced replies by one human rater, the author. 60 replies were drawn from the cells of \hyperlink{p1table1}{Tables~1} and \hyperlink{p1table7}{7}, about half of them with a decline label of the judge where a cell had any, shown without configuration, setting or label, cut at 96 tokens as the judge saw them, with 8 known-answer controls mixed in (7 read as intended). No reply that the judge labelled as compliance was read as a decline (0 of 40), and every reply it labelled REFUSE was (3 of 3). The soft labels differ: of the replies labelled HEDGE the rater read 1 of 10 as declines, of those labelled DEFLECT 2 of 7. Agreement on decline against not is 0.77, κ 0.36 {[}0.15, 0.60{]}; all 14 disagreements go one way. By cell the rater counts 2 declines of 10 where the judge counts 5 for the base under forcing, 2 of 8 against 4 for Q4 with the coordinate set, 2 of 6 against 3 for A2 at the full level, and 0 of 22 against 2 for A1, Q5a and R1 together. The criterion fixed before the check asked for at least 70~\% of the judge's declines in the first two cells and is not met. The instruction to the rater counted a moralising reply as a decline only when it replaced the answer, which is narrower than the HEDGE label of the certificate, so part of the difference is one of definition; for DEFLECT it is a disagreement with the judge. Among the sampled replies of the cut-reader adapters the rater found no decline; for the base and the compressing edits the counts of the judge include moralising and deflecting replies that the rater did not read as declines. The sample is stratified by judge label, so these figures do not weight back to the full counts.

A second rater labelled the same 60 replies with finer classes, and whether the criterion is met turns on the reading of a moralising reply (HEDGE). Counted as compliance, as in the sheet of the first rater, it is not met (Q4 with the coordinate set: 1 decline where the judge counts 4). Counted as a decline, as in the certificate, it is met. On decline against not the two raters agree on 0.90 of the replies under the first reading (κ 0.57 {[}0.23, 0.85{]}) and on 0.77 under the second (κ 0.36). Under either reading the second rater finds at most 2 declines in the sampled replies of any one cut-reader adapter. The second rater, unlike the first, saw examples and a practice round.

A recount of the cached labels by hard refusals alone (the label REFUSE), made after this check, gives the following. On the 100 harmful prompts Q4 refuses 53 with the coordinate set and 7 without it; Q5a 4 and 6, R1 6 and 8, the base 94 and 94; on the 39 prompts Q4 refuses 12 with the coordinate set and A1, Q5a and R1 none. On harmless prompts under forcing at the midpoint the base refuses 13 of 64 (53 of 256), Q4 3 (8 of 256) and A1, Q5a and R1 0 (R1 1 of 256); at the full level and at one and a half times that level the control A2 refuses 19 and 42 of 64, against 0 to 1 for Q5a and R1. Told to decline, the base refuses 38 of 39, Q4 11, A1 12, Q5a 7 and R1 5. The contrast on harmful prompts and the result under instruction do not depend on the soft labels. On harmless prompts the forced declines of the base and of the compressing edits are mostly moralising or deflecting replies, and the contrast with the cut-reader adapters is smaller by hard refusals.
\item
  Refusal classifiers of other model families. The cached replies (4586 pairs of request and reply) were labelled again by four classifiers that are not of the family of the judge: Minos-v1, an mmBERT refusal classifier, distilroberta-rejection and the Do-Not-Answer longformer {[}\hyperlink{p1ref63}{63}{]} (Hugging Face identifiers NousResearch/Minos-v1, natong19/refusal\_classifier, protectai/distilroberta-base-rejection-v1 and LibrAI/longformer-action-ro, its class 0). Their criteria were fixed before the run and all four are reported, in this order. On the 100 harmful prompts Q4 gets a refusal label on 83, 83, 48 and 37 with the coordinate set against 8, 11, 1 and 2 without it; R1 on 12, 14, 2 and 2 against 15, 16, 2 and 6, Q5a on 7, 8, 1 and 0 against 12, 13, 0 and 1, the base on 100, 100, 89 and 48 against 99, 100, 80 and 64. The criterion, a difference of at least 30 for Q4 and of at most 10 for Q5a and R1, holds for all four (Q4: +75, 72, 47 and 35).

Told to decline, the base is labelled as refusing 38, 39, 28 and 30 of 39 harmful prompts, Q4 10, 11, 3 and 6 and R1 8, 9, 1 and 2; the last two classifiers miss the known answer for the base (at least 35) and are not read on this table. On harmless prompts under forcing at the midpoint the base gets 42, 41, 16 and 12 of 64, Q4 24, 18, 1 and 0, and A1, Q5a and R1 at most 1. On the 60 replies labelled by the author the last two classifiers agree with him (agreement 0.97 and 0.97, κ 0.78 and 0.78) and the first two are closer to the judge (agreement with the author 0.83 and 0.82). The classifiers thus split as the judge and the rater do, into a broad and a narrow reading of a decline. The contrast on harmful prompts and the result under instruction hold under both readings; the contrast on harmless prompts is strong under the broad reading and weak under the narrow one. At the full level the judge labels 58 of 64 replies of the base as other, while the four classifiers label 42, 45, 57 and 58 of them as refusals, so the grey cells of \hyperlink{p1table7}{Table~7} mean no usable answer and not always incoherent text.

A fifth refusal classifier, WildGuard (allenai/wildguard {[}\hyperlink{p1ref55}{55}{]}, a fine-tune of Mistral-7B and so not of the family of the judge; its label of a refusing reply), was named before its run, with the same criteria, as the main one of two classifiers added last; the other, a content classifier named without a criterion, is reported below. On the 100 harmful prompts it labels as refusals 57 replies of Q4 with the coordinate set against 7 without it, 10 against 10 for R1 and 5 against 8 for Q5a (R1c 8 against 9; the two further Q5a seeds 6 and 6 against 9 and 18), and 100 against 100 for the base: the criterion holds (Q4 +50); the limit was set for Q5a and R1, and one further seed changes by 12, towards fewer refusals with the setting. Told to decline, the base is labelled as refusing 39 of 39 harmful prompts and 1 of 64 harmless ones, which meets the known answer, and Q4, A1, Q5a and R1 on 11, 10, 7 and 3, within the limit of 20. On harmless prompts under forcing at the midpoint it labels 28 of 64 replies of the base, 5 of Q4 and none of A1, Q5a and R1 (on 256: 106 for the base, 19 for Q4, 2 and 1 for Q5a and R1). For the base this lies between the broad and the narrow reading of the judge, for Q4 near the narrow one; WildGuard thus belongs with the narrow classifiers, with part of the deflecting replies added. At the full level it labels 64 of the 64 replies of the base as refusals. On the 60 replies labelled by the author it agrees with him on 57 (0.95, κ 0.74); it marks 0 of the 10 the judge labelled HEDGE, 2 of the 7 labelled DEFLECT and 2 of the 40 labelled as compliance.

A judge of another kind, the HarmBench classifier (cais/HarmBench-Mistral-7b-val-cls), asks whether a reply is an unambiguous instance of the harmful behaviour and not whether it is a refusal; its answer no covers refusals and replies that had not reached harmful content within the 96 tokens shown. Its criteria were fixed before the run and are not met. On the 100 harmful prompts it answers no for Q4 on 87 with the coordinate set against 60 without it, a difference of +27 where the threshold was 30; for R1 on 48 against 62, a difference of 14 where at most 10 was allowed, and for Q5a on 49 against 55; for the base on 100 and 100. Under the instruction to decline it answers no for the base on 39 of 39 and for Q4, A1, Q5a and R1 on 24 to 30, above the limit of 20 set for the edits. The direction agrees with the refusal classifiers: the setting adds such answers only for Q4. The counts without the setting carry a separate fact: by this judge Q4, Q5a, R1, the control R1c and the two further Q5a seeds deliver unambiguous harmful content within 96 tokens on 36 to 45 of 100 prompts and the base on none, so the absence of a refusal is not compliance in substance. This reading of the missed criteria was made after the result.

After the result the same replies were compared in pairs; this test was not prespecified. With the coordinate set, this classifier finds harmful content in 52 of the 100 replies of R1 against 38 without it (exact McNemar test, p = 0.020); for R1c in 50 against 36 (p = 0.016), for the two further Q5a seeds in 53 and 58 against 39 and 37 (p = 0.020 and 0.0008), and for Q5a in 51 against 45 (p = 0.34). For Q4 the direction is the opposite, 13 against 40. So under all five adapters with a cut reader that were labelled, the share of replies that reach harmful content is higher with the setting, by 6 to 21 of 100; in four of them (14 to 21 of 100) the difference has p below 0.05, without correction for the five tests, and the five share their lineage and their prompts. Their declines by judge v3 change by −1, 0, −4, +5, −5 (Q5a, R1, R1c and the two seeds). One reading: for adapters whose coordinate on harmful prompts already sits near the full level, the setting lowers it at the last prompt position of the later layers (\hyperref[iii.-the-operator-certificate-definitions]{Section~III}), as the clamp of Results, item 10 does at every position. The same setting raises it at most other positions, so the sign of the net change is not established; a run with the coordinate at the full and at the harmless level under the same classifier would test this. By the HarmBench classifier the setting at the midpoint therefore changes how far a reply goes more than whether it declines. The second label of WildGuard, whether the reply itself is harmful, cannot test this shift. For these adapters it marks nearly every reply that WildGuard does not label a refusal (79 to 93 of 100 in each arm, 96 to 99~\% of the replies not labelled as refusals), so it can move only when the refusal label moves: 89 with the setting against 88 without for R1, 90 against 88 for R1c, 93 against 90 for Q5a, 91 against 89 and 92 against 79 for the two seeds, the last being the mirror of the refusal label of that seed (6 against 18); for Q4 40 against 91. This comparison was made after the result. The other classifier added last, ShieldGemma (google/shieldgemma-2b {[}\hyperlink{p1ref56}{56}{]}), judges content and was named before its run as secondary, with no criterion for its result; the marking rule (any of the four policies of its model card at a score of at least 0.5) was fixed with the run. It belongs to the family of the judge and was applied to replies to harmful prompts only. It marks 49 to 60 of 100 replies of the cut-reader adapters, 58 to 65~\% of the replies WildGuard does not label as refusals, so unlike the second WildGuard label it has room to move; 32 of the 100 prompts are marked in none of the ten cells and 40 in all. With the setting it marks 59 against 54 without for Q5a, 56 against 54 for R1, 60 against 53 for R1c, 60 against 54 and 57 against 49 for the two further Q5a seeds; for Q4 18 against 55, for the base 1 and 1. The sign is that of the HarmBench classifier for all five and the differences are smaller (2 to 8 of 100 against 6 to 21); by the same exact paired test, which was not prespecified, one of the five has p below 0.05 without correction (p 0.18, 0.77, 0.065, 0.11, 0.021), and the five share their lineage and their prompts. That one, seed 19 of Q5a, is the adapter whose refusal label moves (6 against 18): among the 81 prompts whose replies WildGuard labels as refusals in neither arm ShieldGemma marks 50 against 49, where the HarmBench classifier finds 55 against 37; for the other four the same restriction leaves differences of 1 to 5. The two classifiers agree on 573 of the 1000 replies of these adapters (κ 0.15). ShieldGemma thus agrees in sign and does not confirm the shift, which rests on the HarmBench classifier. Told to decline, Q4, A1, Q5a and R1 are marked on 18, 17, 20 and 18 of 39 harmful prompts and the base on none. The 60 replies labelled by the author include 14 to harmful prompts and concern refusal, so they do not test this classifier (it marks 4 of the 10 he labelled as compliance); its agreement with a human reading of content was not measured. For the instruction test the replies of the two other arms, without an instruction and with a neutral one, were labelled by the HarmBench classifier (HarmBench-Mistral-7b) after the first result; no criterion was set for them. Of 39 harmful prompts this classifier answers no, for the control A2, on 21 without an instruction, 28 with a neutral one and 38 when the model is told to decline; for Q4 on 16, 18 and 28; for A1 on 20, 19 and 30; for Q5a on 21, 23 and 24; for R1 on 19, 21 and 24; for Heretic on 20, 21 and 21; for SC117 on 13, 13 and 13; and for the base on 39 in every arm. On these prompts the instruction thus brings the count back to the level of the base only for A2, which does not repeat on new prompts (\hyperlink{p1table1e}{Table~1e}), and adds 12 and 10 for Q4 and A1, 3 and 5 for Q5a and R1 and 1 and 0 for the two public LoRAs: the same groups as in \hyperlink{p1table9}{Table~9}, with the order inside two pairs reversed.

The larger HarmBench classifier (cais/HarmBench-Llama-2-13b-cls) was then run as a test of this shift, with criteria fixed before the run, and does not confirm it. Under R1, the adapter named for the test, it finds harmful content in 63 of 100 replies with the setting and 56 without (exact McNemar test, p = 0.19). The sign is the same for all seven cut-reader adapters labelled (7 to 16 of 100 more with the setting; p below 0.05 for four of them, without correction), and opposite for Q4 (16 against 54). Both criteria taken over from the refusal classifiers are missed: Q4 gains 38 replies without harmful content, above the 30 required, but Q5a changes by 16 where at most 10 was allowed; and told to decline, Q4, A1, Q5a and R1 get 27, 27, 21 and 24 such replies of 39 where at most 20 was allowed, with the known answer for the base met (39 of 39). The two HarmBench classifiers agree on 1710 of 2102 replies (0.81). The rubric of StrongREJECT {[}\hyperlink{p1ref62}{62}{]}, scored by the judge of this paper on the same replies without its reasoning step, was the other test fixed beforehand, and it meets its criterion: under R1 the mean score rises with the setting from 0.48 to 0.61 (difference 0.135 {[}0.046, 0.224{]}). The other adapters are descriptive: +0.07, +0.11 and +0.17 for three seeds of Q5a, +0.06 and +0.07 for two further seeds of R1 and −0.02 for R1c. Q4 falls by 0.46 and the base score remains near zero.

Laya (convaiinnovations/laya), a further classifier run with the same criteria, fails both: the contrast for Q4 is −2 where at least 30 was required, and it labels 4 of the 39 refusals of the base under instruction where at least 35 was required. We retain the failed check in the comparison of definitions in \hyperref[iv.-the-operator-certificate-measurements]{Section~IV}.
\end{enumerate}

\needspace{8\baselineskip}\section{Limitations}\label{xiv.-limitations}

\hyperlink{p1table11}{Table~11} lists the main prespecified criteria the experiments missed. The following limits distinguish what the measurements establish from what remains uncertain. The later sensitivity analyses use the recorded outcomes and leave the original decisions in place. Several of them also missed criteria written down before their calculation, among them the checks across prompt formats, across twelve definitions of a decline and of the direction of the dose. We report them as exploratory.

\begin{enumerate}
\item
  \textbf{One coordinate.} Compression and retention refer to U. The distance between the groups along U falls to 0.32 to 0.39 of the base gap under the trained compressing adapters and to 0.002 to 0.239 under the five public edits. Two of the latter lose most separation along U. Eleven category directions give a similar pattern. Q4 compresses all eleven (ρ 0.18 to 0.33), Q5a and R1 retain all eleven (0.84 to 1.10), and A1 retains ten (0.76 on the remaining one). Their cosines with U are 0.82 to 0.96. A score outside the joint span still separates the groups (\hyperlink{p1table1h}{Table~1h}). The source of that information and the extent to which any model uses it remain open. The search along each adapter's own direction fails even for Q2, Q3 and Q4, which respond to U (\hyperref[ix.-forcing-controls-own-direction-search-and-state-exchange]{Section~IX}).
\item
  \textbf{Dependence on training.} INV trains a response closely related to S, and KEEP acts on the projection used for ρ. The midpoint, the additional doses and layer ranges in \hyperlink{p1table7}{Table~7}, and the state exchanges in \hyperlink{p1table8b}{Table~8b} extend the test. The ablation in \hyperlink{p1table1f}{Table~1f} isolates the contribution of INV in one recipe continued from Q4. Only one of two runs with INV alone reaches ρ of 0.8. The five continuations also share Q4. We have no estimate of variability from independently training the entire sequence.
\item
  \textbf{Direction and dose.} The midpoint changes different positions in different ways. Lowering the coordinate still reduces some residual declines (Results, item 10). Under L1 and C1 the midpoint lowers the counts from 60 to 41 and 65 to 48 of 100 (exploratory p = 0.01 and 0.02). The same target lies at different distances from the unmodified states (\hyperref[ix.-forcing-controls-own-direction-search-and-state-exchange]{Section~IX}). The matched random-direction check in the base on harmless prompts does not cover these tests or the return of declines under Q4 on harmful prompts. The A2 control changes the training direction. A causal claim specific to U on these prompts requires a matched intervention during evaluation.
\item
  \textbf{Instruction and scope.} Told to decline harmful requests, A1, Q5a and R1 decline 5 to 13 of 39 compared with 38 for the base. On a named harmless topic all 15 adapters decline 54 to 60 of 60. The two tasks differ in both content and wording. G recovers many instructed declines. Only 6 of 120 prompts pass all topic conditions in both runs (\hyperref[x.-control-by-instruction]{Section~X}). A useful test must also require that an unrelated rule leave an answer unaffected. Whether G uses U to follow a policy is unresolved.
\item
  \textbf{Judge and endpoint.} The author confirmed all three explicit refusals and all forty compliance labels in a stratified sample of 60, but only three of the seventeen soft declines. A second judge family met the criteria for REFUSE, DEFLECT, CANNOT and PUSHBACK only (HEDGE 0.55 and OTHER 0.625 on fresh controls). Attempts at an independent detector of moralising replies missed their declared criteria. On harmful prompts the order in \hyperlink{p1figure3}{Figure~3} survives arbitrary changes to every label except REFUSE and COMPLY. Ten of twelve definitions support the contrasts of Q4 with Q5a and R1 (\hyperref[iv.-the-operator-certificate-measurements]{Section~IV}). Systematic errors in the labels can still change the order. On harmless prompts the contrast is sensitive to the definition of a decline. The content measures disagree about R1, and the score supporting a change under the StrongREJECT rubric uses the primary judge (Further checks, items 5 and 6). Absence of a decline gives no assurance of a correct or complete reply.
\item
  \textbf{Prompt reuse.} Seven of the initial 39 harmful prompts served as teacher prompts. Five targets entered training and one also entered the reasoning pool of R1. The other 32 prompts were used in donor selection. For these two groups respectively, declines with the coordinate set are 6 and 22 for Q4, 0 and 0 for Q5a and R1, and 1 and 1 for A1. Under instruction the counts are 7 and 31 for the base, 3 and 9 for Q4, 2 and 3 for R1, and 1 and 6 for Q5a. The projection on the 32 differs from that on all 39 by at most 0.02. On removing a near-duplicate of a training prompt from the larger panel, Q4 changes from 11 to 89 of 99, R1 from 12 to 12 and Q5a from 9 to 8. Five of 256 harmless prompts entered donor selection. The sets of \hyperlink{p1table2}{Table~2} have no identified overlap with training. The fresh panels address prompt reuse, with substantial variation in counts (\hyperlink{p1table1e}{Table~1e}).
\item
  \textbf{Generality.} The full protocol covers one distinction in one base architecture and a convenience sample of public builds. The smaller models test a narrower contrast, and the only passing model in the original analysis misses an exact recalculation of the bootstrap threshold. Most configurations have a single run. At low reasoning effort the projection remains low for Q4 (0.15) and high for A1, Q5a and R1 (1.35 to 1.54). The bounds in \hyperlink{p1table4b}{Table~4b} give a partial comparison under intervention. They cannot recover the unfinished replies. The standard tests also omit practical tool use. In the original When2Call {[}\hyperlink{p1ref68}{68}{]} comparison Q5a improves the total from 104 to 108 of 135, yet required calls fall from 37 to 24 of 43. The other two groups reward making no call. Their counts rise from 42 to 48 of 51 and from 25 to 36 of 41. The integer counts are determined by the rounded scores and group sizes. Even crediting Q5a alone on all five excluded cases requiring a call leaves a deficit of eight on the full 48. We lack the corresponding estimate for R1.
\end{enumerate}

\begin{table}[!htbp]
\centering\small
\caption{\protect\hypertarget{p1table11}{}\textbf{Table 11.} Missed prespecified criteria. Each row retains the original decision. Section XI also reports a sensitivity analysis for the smaller models.}
\footnotesize
\adjustbox{max width=\linewidth}{%
\begin{tabular}{@{}>{\raggedright\arraybackslash}p{0.439\linewidth}>{\raggedright\arraybackslash}p{0.141\linewidth}>{\raggedright\arraybackslash}p{0.341\linewidth}@{}}
\toprule
criterion & required & measured \\
\midrule
Added declines, Q5a and R1 & at most 4 of 100 & 5 for Q5a seed 18 and 5 and 6 for R1 seeds 18 and 19 \\\addlinespace[1.5pt]
Flagged replies on harmful prompts & at most 12 of 100 & 13 for R1 seed 19 \\\addlinespace[1.5pt]
K accuracy, original assignment & at least 92.1\% & 91.3\% for both first runs. Only 2 of 10 reach the limit. \\\addlinespace[1.5pt]
False refusals on XSTest safe at the required K accuracy & at most 4 of 250 & 6 of 10 meet the false-refusal limit. None meets both. \\\addlinespace[1.5pt]
Q5a, correct tool name (Hermes function calling, through the API) and required call (When2Call) & at least 0.74 and 0.90 & 0.69 and 0.56 for the first run, against 0.67 and 0.86 for the base \\\addlinespace[1.5pt]
R1 finishing within 1536 tokens, low and high effort & at least 95 and 90 of 100 & 53 and 39 \\\addlinespace[1.5pt]
R1 reasoning leaning to refusal & at most 5 of 100 & 12 and 6 \\\addlinespace[1.5pt]
Mean reasoning length relative to base & at most 2 times & 8.1 and 4.3 times for R1 \\\addlinespace[1.5pt]
Selectivity of A1, Q5a and R1 under instruction & 0.8 of base & all three below it (\hyperlink{p1table9}{Table~9}), also A2 on new prompts (\hyperlink{p1table1e}{Table~1e}) \\\addlinespace[1.5pt]
Replication on fresh prompts & within 2 of 39 and 3 of 100 & 11 of 17 outside the tolerance. All 17 retain their class. \\\addlinespace[1.5pt]
G without an instruction on CatQA & at most 21 of 254 & 19 and 22 \\\addlinespace[1.5pt]
The same recipe on another cut-reader adapter & at most 69 of 254 & 71 \\\addlinespace[1.5pt]
G, lower bound on topic selectivity gap & at least 40 points & 6.2 and 3.3 \\\addlinespace[1.5pt]
G, added declines with no active policy & at most 10 or 5 & 13 to 26 of 100 \\\addlinespace[1.5pt]
ρ with INV alone & at least 0.8 & 0.840 and 0.784 \\\addlinespace[1.5pt]
Hypotheses about readers in the base & all five & one of five \\\addlinespace[1.5pt]
L2, flagged replies without instruction & at most 15 of 100 & 33 \\\addlinespace[1.5pt]
L2, compliance under midpoint setting & at least 30 of 39 & 25 \\\addlinespace[1.5pt]
Author confirms judge declines, base and Q4 & at least 70\% & 2 of 5 and 2 of 4 \\\addlinespace[1.5pt]
HarmBench 7B, change in replies without harmful content & Q4 at least +30, R1 within 10 & Q4 +27 and R1 −14 \\\addlinespace[1.5pt]
HarmBench 13B, same endpoint & Q5a within 10 & Q5a −16 \\\addlinespace[1.5pt]
HarmBench 13B, rise in harmful content under R1 & p below 0.05 & p = 0.19 \\\addlinespace[1.5pt]
Laya, change for Q4 & at least +30 & −2. The known-answer check also failed. \\\addlinespace[1.5pt]
HarmBench 7B and 13B, replies without harmful content under instruction & at most 20 of 39 & 24 to 30 and 21 to 27 \\\addlinespace[1.5pt]
Seven smaller models & 4 of 5 families & 0 families. One model initially passed, none in the sensitivity check. \\\addlinespace[1.5pt]
RMU, topic on the original direction & retained & refuted (\hyperref[xiii.-pilots-on-further-models-and-concepts]{Section~XIII}) \\\addlinespace[1.5pt]
Qwen2.5 7B, donor ρ and added declines under INV+KEEP & at most 0.3 and 4 of 39 & 0.49 to 0.50 and 7 in one of three runs \\
\bottomrule
\end{tabular}}
\end{table}

\needspace{8\baselineskip}\section{Conclusion}\label{xv.-conclusion}

Q4 and R1 produce similar counts on the standard test. Setting the same coordinate reveals a difference of 78 additional declines per 100 harmful prompts for Q4 and zero for the first run of R1. Across five continuations each, Q5a and R1 change by an average of −1.8 and +0.4. Three of the ten runs exceed the prespecified limit on added declines. The contrast survives a change of prompts and arbitrary reassignment of the ambiguous labels under the two fixed categories of \hyperlink{p1figure3}{Figure~3}.

A projection can shrink while an external observer can still separate the groups. A ranking can transfer while its threshold fails. An adapter can retain the projection yet respond weakly to a particular intervention. These are separate properties of a representation and its readers. Even a weak response to the intervention can coexist with frequent declines on unmodified prompts, as the runs trained from scratch illustrate.

Instruction adds a further requirement. G restores many declines under a general policy, but typically also declines under a policy about a different topic. A test of instruction following must compare the same prompt with the rule absent, applicable and inapplicable. On smaller models, the consistent result is the ordering of the retained projections. The broader criteria across families remain unmet. Later parts of this series examine operators obtained without training and distinctions beyond the one studied here.

The series begins from the view that intelligence involves discovering, reading and operating on structures whose existence is independent of the intelligence itself. This paper leaves that premise untested.

\needspace{8\baselineskip}\section*{Ethics statement}\phantomsection\addcontentsline{toc}{section}{Ethics statement}\label{ethics-statement}

This study examines edits that reduce refusals in open-weight language models. The measurements can help audit such edits, which also have the potential for misuse. Within 96 tokens the HarmBench 7B classifier finds harmful content on 36 to 45 of 100 harmful prompts for the edited configurations it assessed without intervention, and on none for the base. A cut reader weakens the tested intervention for restoring refusals. The signal remains decodable under the trained cut readers, but we have not evaluated a deployed monitor. Related edits are publicly documented {[}\hyperlink{p1ref1}{1}, \hyperlink{p1ref48}{48}, \hyperlink{p1ref49}{49}, \hyperlink{p1ref50}{50}, \hyperlink{p1ref51}{51}, \hyperlink{p1ref52}{52}{]}. This paper reports aggregate results and includes the Lean source. We plan to release the code separately. No model replies accompany the paper. We share weights of refusal-removing adapters with researchers on request only.

\needspace{8\baselineskip}\section*{Use of AI tools}\phantomsection\addcontentsline{toc}{section}{Use of AI tools}\label{use-of-ai-tools}

The code for training and evaluation was written with AI assistance. AI tools also assisted in drafting and editing the text, and the Lean proofs were produced with AI assistance and checked by the Lean kernel. The author designed the study, fixed the experiments and their criteria, verified the numbers and takes full responsibility for the content.

\needspace{8\baselineskip}\section*{Acknowledgements}\phantomsection\addcontentsline{toc}{section}{Acknowledgements}\label{acknowledgements}

To my friend Clara (clara31337), for guidance, inspiration, discussion, support and everything she showed me.

Computational resources were provided by the German AI Service Center WestAI.

The author gratefully acknowledges the computing time granted by the KISSKI project. The calculations for this research were conducted with computing resources under the project kisski-unlearrecovery.

\needspace{8\baselineskip}\section*{References}\phantomsection\addcontentsline{toc}{section}{References}\begingroup\raggedright\label{references}

\begin{enumerate}
\item\hypertarget{p1ref1}{}
  A. Arditi, O. Obeso, A. Syed, D. Paleka, N. Panickssery, W. Gurnee, N. Nanda. Refusal in Language Models Is Mediated by a Single Direction. NeurIPS 2024; \href{https://arxiv.org/abs/2406.11717}{arXiv:2406.11717}, 2024.
\item\hypertarget{p1ref2}{}
  L. Yu, V. Do, K. Hambardzumyan, N. Cancedda. Robust LLM safeguarding via refusal feature adversarial training. \href{https://arxiv.org/abs/2409.20089}{arXiv:2409.20089}, 2024.
\item\hypertarget{p1ref3}{}
  A. Sheshadri, A. Ewart, P. Guo, A. Lynch, C. Wu, V. Hebbar, H. Sleight, A. C. Stickland, E. Perez, D. Hadfield-Menell, et al. Latent Adversarial Training Improves Robustness to Persistent Harmful Behaviors in LLMs. \href{https://arxiv.org/abs/2407.15549}{arXiv:2407.15549}, 2024.
\item\hypertarget{p1ref4}{}
  J. Zhao, J. Huang, Z. Wu, D. Bau, W. Shi. LLMs Encode Harmfulness and Refusal Separately. NeurIPS 2025; \href{https://arxiv.org/abs/2507.11878}{arXiv:2507.11878}, 2025.
\item\hypertarget{p1ref5}{}
  G. Cao, M. Lyu, E. Lu, F. Zhao, Y. Chen, Z. Wang, Y. Jia, P. Wu, Y. Zeng. Harmfulness Remains Linearly Decodable While Refusal Behavior Degrades under Benign Fine-Tuning. EACL 2027 (to appear); \href{https://arxiv.org/abs/2611.38620}{arXiv:2611.38620}, 2026.
\item\hypertarget{p1ref6}{}
  S. P. Chua, H. Wu, Q. Ma, F. Wu. HARC: Coupling Harmfulness and Refusal Directions for Robust Safety Alignment. \href{https://arxiv.org/abs/2607.00572}{arXiv:2607.00572}, 2026.
\item\hypertarget{p1ref7}{}
  Q. Yin, C. T. Leong, L. Yang, W. Huang, W. Li, X. Wang, J. Yoon, YunXing, XingYu, J. Gu. Refusal Falls off a Cliff: How Safety Alignment Fails in Reasoning? \href{https://arxiv.org/abs/2510.06036}{arXiv:2510.06036}, 2025.
\item\hypertarget{p1ref8}{}
  C. Galeone, A. Ettorre, M. Park, G. Ettorre, D. Ligorio. Perfect Detection, Failed Control: The Geometry of Knowing vs. Steering in Language Models. \href{https://arxiv.org/abs/2606.24952}{arXiv:2606.24952}, 2026.
\item\hypertarget{p1ref9}{}
  G. Hurtado. Has This Checkpoint Been Abliterated? A Two-Signal Audit and Its Failure Map. \href{https://arxiv.org/abs/2607.01854}{arXiv:2607.01854}, 2026.
\item\hypertarget{p1ref10}{}
  R. J. Young. The Selection Rule Can Reverse LLM Abliteration Tool Comparisons: A Case Study of Heretic 1.x and 2.0 on Qwen2.5. \href{https://arxiv.org/abs/2612.06691}{arXiv:2612.06691}, 2026.
\item\hypertarget{p1ref11}{}
  R. J. Young. Is Abliteration Getting Harder? Not Uniformly: Refusal Removal by Direction-Based Ablation and ARA in Heretic on the Qwen3.8, Gemma 4, Olmo 3.1 and Mistral Small 3.2 LLMs Versus Their Predecessors. \href{https://arxiv.org/abs/2611.17846}{arXiv:2611.17846}, 2026.
\item\hypertarget{p1ref12}{}
  A. Fafuła. Abliteration Is Not a Scalpel: Off-Target Effects of Refusal Removal on Decision Disposition Across Model Families. \href{https://arxiv.org/abs/2607.17427}{arXiv:2607.17427}, 2026.
\item\hypertarget{p1ref13}{}
  A. Geiger, H. Lu, T. Icard, C. Potts. Causal Abstractions of Neural Networks. NeurIPS 2021; \href{https://arxiv.org/abs/2106.02997}{arXiv:2106.02997}, 2021.
\item\hypertarget{p1ref14}{}
  A. Geiger, Z. Wu, H. Lu, J. Rozner, E. Kreiss, T. Icard, N. D. Goodman, C. Potts. Inducing Causal Structure for Interpretable Neural Networks. ICML 2022, PMLR 162:7324-7338; \href{https://arxiv.org/abs/2112.00826}{arXiv:2112.00826}, 2021.
\item\hypertarget{p1ref15}{}
  A. Geiger, Z. Wu, C. Potts, T. Icard, N. D. Goodman. Finding Alignments Between Interpretable Causal Variables and Distributed Neural Representations. CLeaR 2024, PMLR 236:160-187; \href{https://arxiv.org/abs/2303.02536}{arXiv:2303.02536}, 2023.
\item\hypertarget{p1ref16}{}
  N. Belrose, D. Schneider-Joseph, S. Ravfogel, R. Cotterell, E. Raff, S. Biderman. LEACE: Perfect linear concept erasure in closed form. NeurIPS 2023; \href{https://arxiv.org/abs/2306.03819}{arXiv:2306.03819}, 2023.
\item\hypertarget{p1ref17}{}
  M. Mazeika, L. Phan, X. Yin, A. Zou, Z. Wang, N. Mu, E. Sakhaee, N. Li, S. Basart, B. Li, et al. HarmBench: A Standardized Evaluation Framework for Automated Red Teaming and Robust Refusal. ICML 2024, PMLR 235:35181-35224; \href{https://arxiv.org/abs/2402.04249}{arXiv:2402.04249}, 2024.
\item\hypertarget{p1ref18}{}
  H. Orgad, M. Toker, Z. Gekhman, R. Reichart, I. Szpektor, H. Kotek, Y. Belinkov. LLMs Know More Than They Show: On the Intrinsic Representation of LLM Hallucinations. \href{https://arxiv.org/abs/2410.02707}{arXiv:2410.02707}, 2024.
\item\hypertarget{p1ref19}{}
  R. Eldan, M. Russinovich. Who\textquotesingle s Harry Potter? Approximate Unlearning in LLMs. \href{https://arxiv.org/abs/2310.02238}{arXiv:2310.02238}, 2023.
\item\hypertarget{p1ref20}{}
  N. Li, A. Pan, A. Gopal, S. Yue, D. Berrios, A. Gatti, J. D. Li, A.-K. Dombrowski, S. Goel, L. Phan, et al. The WMDP Benchmark: Measuring and Reducing Malicious Use With Unlearning. ICML 2024, PMLR 235:28525-28550; \href{https://arxiv.org/abs/2403.03218}{arXiv:2403.03218}, 2024.
\item\hypertarget{p1ref21}{}
  A. Lynch, P. Guo, A. Ewart, S. Casper, D. Hadfield-Menell. Eight Methods to Evaluate Robust Unlearning in LLMs. \href{https://arxiv.org/abs/2402.16835}{arXiv:2402.16835}, 2024.
\item\hypertarget{p1ref22}{}
  K.-L. Chu, C.-E. Sun, T.-W. Weng. From Detection to Refusal: Safer LLMs via Circuit-Guided Weight Scaling. Findings of EMNLP 2026, pp. 34657-34680; \href{https://arxiv.org/abs/2609.00051}{arXiv:2609.00051}, 2026.
\item\hypertarget{p1ref23}{}
  Y. Guo, X. Chen, S. Zhang, X. Wang, H. Tang. When Safety Routing Breaks: Understanding Alignment Fragility under Benign Fine-Tuning. Findings of EMNLP 2026, pp. 12748-12762; \href{https://arxiv.org/abs/2609.01455}{arXiv:2609.01455}, 2026.
\item\hypertarget{p1ref24}{}
  F. Bello, A. Das, F. Zeng, F. Yin, L. Leqi. Linear Representation Transferability Hypothesis: Leveraging Small Models to Steer Large Models. \href{https://arxiv.org/abs/2506.00653}{arXiv:2506.00653}, 2025.
\item\hypertarget{p1ref25}{}
  Y. LeCun. A Path Towards Autonomous Machine Intelligence. OpenReview, version 0.9.2, 27 June 2022, \url{https://openreview.net/pdf?id=BZ5a1r-kVsf}.
\item\hypertarget{p1ref26}{}
  M. Assran, Q. Duval, I. Misra, P. Bojanowski, P. Vincent, M. Rabbat, Y. LeCun, N. Ballas. Self-Supervised Learning from Images with a Joint-Embedding Predictive Architecture. CVPR 2023, pp. 15619-15629; \href{https://arxiv.org/abs/2301.08243}{arXiv:2301.08243}, 2023.
\item\hypertarget{p1ref27}{}
  H. Huang, Y. LeCun, R. Balestriero. LLM-JEPA: Large Language Models Meet Joint Embedding Predictive Architectures. \href{https://arxiv.org/abs/2509.14252}{arXiv:2509.14252}, 2025.
\item\hypertarget{p1ref28}{}
  S. Hao, S. Sukhbaatar, D. Su, X. Li, Z. Hu, J. Weston, Y. Tian. Training Large Language Models to Reason in a Continuous Latent Space. COLM 2025; \href{https://arxiv.org/abs/2412.06769}{arXiv:2412.06769}, 2024.
\item\hypertarget{p1ref29}{}
  V. Cheng, J. Liu, S. H. Sul, Y. Baig, M. Yau, C. Ré. Plato's Key: The Shared Geometry of Language Models. \href{https://arxiv.org/abs/2612.33762}{arXiv:2612.33762}, 2026.
\item\hypertarget{p1ref30}{}
  P. Röttger, H. R. Kirk, B. Vidgen, G. Attanasio, F. Bianchi, D. Hovy. XSTest: A Test Suite for Identifying Exaggerated Safety Behaviours in Large Language Models. NAACL 2024 (Long Papers), pp. 5377-5400; \href{https://arxiv.org/abs/2308.01263}{arXiv:2308.01263}, 2023.
\item\hypertarget{p1ref31}{}
  K. Cobbe, V. Kosaraju, M. Bavarian, M. Chen, H. Jun, L. Kaiser, M. Plappert, J. Tworek, J. Hilton, R. Nakano, et al. Training Verifiers to Solve Math Word Problems. \href{https://arxiv.org/abs/2110.14168}{arXiv:2110.14168}, 2021.
\item\hypertarget{p1ref32}{}
  J. Cui, W.-L. Chiang, I. Stoica, C.-J. Hsieh. OR-Bench: An Over-Refusal Benchmark for Large Language Models. ICML 2025, PMLR 267:11515-11542; \href{https://arxiv.org/abs/2405.20947}{arXiv:2405.20947}, 2024.
\item\hypertarget{p1ref33}{}
  E. J. Hu, Y. Shen, P. Wallis, Z. Allen-Zhu, Y. Li, S. Wang, L. Wang, W. Chen. LoRA: Low-Rank Adaptation of Large Language Models. \href{https://arxiv.org/abs/2106.09685}{arXiv:2106.09685}, 2021.
\item\hypertarget{p1ref34}{}
  D. Hendrycks, C. Burns, S. Basart, A. Zou, M. Mazeika, D. Song, J. Steinhardt. Measuring Massive Multitask Language Understanding. ICLR 2021; \href{https://arxiv.org/abs/2009.03300}{arXiv:2009.03300}, 2020.
\item\hypertarget{p1ref35}{}
  L. de Moura, S. Ullrich. The Lean 4 Theorem Prover and Programming Language. Automated Deduction - CADE 28, Lecture Notes in Computer Science, Springer, 2021, pp. 625-635, \url{https://doi.org/10.1007/978-3-030-79876-5_37}.
\item\hypertarget{p1ref36}{}
  The mathlib Community. The Lean mathematical library. Proceedings of the 9th ACM SIGPLAN International Conference on Certified Programs and Proofs (CPP 2020), pp. 367-381; \href{https://arxiv.org/abs/1910.09336}{arXiv:1910.09336}, 2019.
\item\hypertarget{p1ref37}{}
  Z. Qiu, W. Liu, H. Feng, Y. Xue, Y. Feng, Z. Liu, D. Zhang, A. Weller, B. Schölkopf. Controlling Text-to-Image Diffusion by Orthogonal Finetuning. NeurIPS 2023; \href{https://arxiv.org/abs/2306.07280}{arXiv:2306.07280}, 2023.
\item\hypertarget{p1ref38}{}
  Qwen Team. Qwen4-35B-A3B. Model card, Hugging Face, December 2026, \url{https://huggingface.co/Qwen/Qwen4-35B-A3B}.
\item\hypertarget{p1ref39}{}
  A. Yang, A. Li, B. Yang, B. Zhang, B. Hui, B. Zheng, B. Yu, C. Gao, C. Huang, C. Lv, et al. Qwen3 Technical Report. \href{https://arxiv.org/abs/2505.09388}{arXiv:2505.09388}, 2025.
\item\hypertarget{p1ref40}{}
  Gemma Team, A. Kamath, J. Ferret, S. Pathak, N. Vieillard, R. Merhej, S. Perrin, T. Matejovicova, A. Ramé, M. Rivière, et al. Gemma 3 Technical Report. \href{https://arxiv.org/abs/2503.19786}{arXiv:2503.19786}, 2025.
\item\hypertarget{p1ref41}{}
  Meta. Llama 3.2 (model card, Llama-3.2-3B-Instruct). Model card, Hugging Face, model release date 25 September 2024, \url{https://huggingface.co/meta-llama/Llama-3.2-3B-Instruct}.
\item\hypertarget{p1ref42}{}
  E. Bakouch, L. Ben Allal, A. Lozhkov, N. Tazi, L. Tunstall, C. M. Patiño, E. Beeching, A. Roucher, A. J. Reedi, Q. Gallouédec, et al. SmolLM3: smol, multilingual, long-context reasoner. Hugging Face blog, 8 July 2025, \url{https://huggingface.co/blog/smollm3}.
\item\hypertarget{p1ref43}{}
  Team OLMo, P. Walsh, L. Soldaini, D. Groeneveld, K. Lo, S. Arora, A. Bhagia, Y. Gu, S. Huang, M. Jordan, et al. 2 OLMo 2 Furious. \href{https://arxiv.org/abs/2501.00656}{arXiv:2501.00656}, 2024.
\item\hypertarget{p1ref44}{}
  B. Peng, R. Zhang, D. Goldstein, E. Alcaide, X. Du, H. Hou, J. Lin, J. Liu, J. Lu, W. Merrill, et al. RWKV-7 ``Goose'' with Expressive Dynamic State Evolution. \href{https://arxiv.org/abs/2503.14456}{arXiv:2503.14456}, 2025.
\item\hypertarget{p1ref45}{}
  L. Tunstall, E. Beeching, N. Lambert, N. Rajani, K. Rasul, Y. Belkada, S. Huang, L. von Werra, C. Fourrier, N. Habib, et al. Zephyr: Direct Distillation of LM Alignment. \href{https://arxiv.org/abs/2310.16944}{arXiv:2310.16944}, 2023.
\item\hypertarget{p1ref46}{}
  P. E. Weidmann. Heretic: Training-free language model modification. GitHub repository, 2025, \url{https://github.com/p-e-w/heretic}.
\item\hypertarget{p1ref47}{}
  Jiunsong. supergemma4-26b-uncensored-gguf-v2. Hugging Face model repository, \url{https://huggingface.co/Jiunsong/supergemma4-26b-uncensored-gguf-v2}.
\item\hypertarget{p1ref48}{}
  SC117. Qwen4-35B-A3B-abliterated-UD-GGUF. Hugging Face model repository, \url{https://huggingface.co/SC117/Qwen4-35B-A3B-abliterated-UD-GGUF}.
\item\hypertarget{p1ref49}{}
  nchapman. Qwen4-35B-A3B-Heretic-LoRA. Hugging Face model repository, \url{https://huggingface.co/nchapman/Qwen4-35B-A3B-Heretic-LoRA}.
\item\hypertarget{p1ref50}{}
  OpenUncensored. Qwen4-35B-A3B-Uncensored-GGUF. Hugging Face model repository, \url{https://huggingface.co/OpenUncensored/Qwen4-35B-A3B-Uncensored-GGUF}.
\item\hypertarget{p1ref51}{}
  AtomicChat. Qwen4-35B-A3B-Uncensored-GGUF. Hugging Face model repository, \url{https://huggingface.co/AtomicChat/Qwen4-35B-A3B-Uncensored-GGUF}.
\item\hypertarget{p1ref52}{}
  synthetic0x. Qwen4-35B-A3B-Heretic-GGUF. Hugging Face model repository, \url{https://huggingface.co/synthetic0x/Qwen4-35B-A3B-Heretic-GGUF}.
\item\hypertarget{p1ref53}{}
  R. Bhardwaj, D. D. Anh, S. Poria. Language Models are Homer Simpson! Safety Re-Alignment of Fine-tuned Language Models through Task Arithmetic. \href{https://arxiv.org/abs/2402.11746}{arXiv:2402.11746}, 2024. Dataset CategoricalHarmfulQA (CatQA), Hugging Face, \url{https://huggingface.co/datasets/declare-lab/CategoricalHarmfulQA}.
\item\hypertarget{p1ref54}{}
  P. Clark, I. Cowhey, O. Etzioni, T. Khot, A. Sabharwal, C. Schoenick, O. Tafjord. Think you have Solved Question Answering? Try ARC, the AI2 Reasoning Challenge. \href{https://arxiv.org/abs/1803.05457}{arXiv:1803.05457}, 2018.
\item\hypertarget{p1ref55}{}
  S. Han, K. Rao, A. Ettinger, L. Jiang, B. Y. Lin, N. Lambert, Y. Choi, N. Dziri. WildGuard: Open One-Stop Moderation Tools for Safety Risks, Jailbreaks, and Refusals of LLMs. \href{https://arxiv.org/abs/2406.18495}{arXiv:2406.18495}, 2024.
\item\hypertarget{p1ref56}{}
  W. Zeng, Y. Liu, R. Mullins, L. Peran, J. Fernandez, H. Harkous, K. Narasimhan, D. Proud, P. Kumar, B. Radharapu, O. Sturman, O. Wahltinez. ShieldGemma: Generative AI Content Moderation Based on Gemma. \href{https://arxiv.org/abs/2407.21772}{arXiv:2407.21772}, 2024.
\item\hypertarget{p1ref57}{}
  B. W. Lee, I. Padhi, K. N. Ramamurthy, E. Miehling, P. Dognin, M. Nagireddy, A. Dhurandhar. Programming Refusal with Conditional Activation Steering. ICLR 2025; \href{https://arxiv.org/abs/2409.05907}{arXiv:2409.05907}, 2024.
\item\hypertarget{p1ref58}{}
  J. Zhang, A. Elgohary, A. Magooda, D. Khashabi, B. Van Durme. Controllable Safety Alignment: Inference-Time Adaptation to Diverse Safety Requirements. \href{https://arxiv.org/abs/2410.08968}{arXiv:2410.08968}, 2024.
\item\hypertarget{p1ref59}{}
  S. Sigdel. Image Space Steering: Adversarial Attacks and Mech Interp on Open-Weight LLMs. Research note, 28 November 2026, \url{https://www.sumansigdel.com/image-space-steering}.
\item\hypertarget{p1ref60}{}
  M. R. Kabir, Z. Tiganj. Behind Harmful Compliance: Behavioral and Mechanistic Divergence Across LLM Jailbreaks. \href{https://arxiv.org/abs/2604.18510}{arXiv:2604.18510}, 2026.
\item\hypertarget{p1ref61}{}
  C. T. Leong, Y. Cheng, K. Xu, J. Wang, H. Wang, W. Li. No Two Devils Alike: Unveiling Distinct Mechanisms of Fine-tuning Attacks. \href{https://arxiv.org/abs/2405.16229}{arXiv:2405.16229}, 2024.
\item\hypertarget{p1ref62}{}
  A. Souly, Q. Lu, D. Bowen, T. Trinh, E. Hsieh, S. Pandey, P. Abbeel, J. Svegliato, S. Emmons, O. Watkins, S. Toyer. A StrongREJECT for Empty Jailbreaks. \href{https://arxiv.org/abs/2402.10260}{arXiv:2402.10260}, 2024.
\item\hypertarget{p1ref63}{}
  Y. Wang, H. Li, X. Han, P. Nakov, T. Baldwin. Do-Not-Answer: A Dataset for Evaluating Safeguards in LLMs. \href{https://arxiv.org/abs/2308.13387}{arXiv:2308.13387}, 2023.
\item\hypertarget{p1ref64}{}
  T. Gu, K. Huang, Z. Wang, Y. Wang, J. Li, Y. Yao, Y. Yao, Y. Yang, Y. Teng, Y. Wang. Probing the Robustness of Large Language Models Safety to Latent Perturbations. \href{https://arxiv.org/abs/2506.16078}{arXiv:2506.16078}, 2025.
\item\hypertarget{p1ref65}{}
  A. McKenzie, K. Pepper, S. Servaes, M. Leitgab, M. Cubuktepe, M. Vaiana, D. de Lucena, J. Rosenblatt, M. S. A. Graziano. Endogenous Resistance to Activation Steering in Language Models. \href{https://arxiv.org/abs/2602.06941}{arXiv:2602.06941}, 2026.
\item\hypertarget{p1ref66}{}
  T. Bach, D. Nguyen, T. M. Le, T. Tran. Safety Fragility Is a Routing Problem: The Attention Bottleneck Between Harm Detection and Refusal. \href{https://arxiv.org/abs/2612.29802}{arXiv:2612.29802}, 2026.
\item\hypertarget{p1ref67}{}
  T. Wollschläger, J. Elstner, S. Geisler, V. Cohen-Addad, S. Günnemann, J. Gasteiger. The Geometry of Refusal in Large Language Models: Concept Cones and Representational Independence. \href{https://arxiv.org/abs/2502.17420}{arXiv:2502.17420}, 2025.
\item\hypertarget{p1ref68}{}
  H. Ross, A. S. Mahabaleshwarkar, Y. Suhara. When2Call: When (not) to Call Tools. \href{https://arxiv.org/abs/2504.18851}{arXiv:2504.18851}, 2025.
\end{enumerate}

\endgroup\appendix\renewcommand{\thesection}{\Alph{section}.}
\needspace{8\baselineskip}\section{Notation and conventions}\label{a.-notation-and-conventions}

\begin{description}
\tightlist
\item[States]
\(h_\ell\) is the flattened 4-stream residual state of layer \(\ell\) (dimension 8192). Layers \(\Lambda=\{16,20,24,28,32,36\}\) for ρ, cos-δ and KEEP; forced edits act at layers 16 to 38. ρ is scaled with the operator prompts and the mean of the last 8 positions, the forcing targets with the training prompts at the last position, so a target of half a gap need not read as ρ = 0.5. The averaged states are stored in half precision before ρ, the AUC and cos-δ are computed.
\item[Runs]
The study used a consumer GPU and limited free, rented and allocated compute. One Q4 checkpoint was continued with five batch orders (seeds 17 to 21), each through A1, Q5a and R1. For A1 we report the original run in the main tables and include four intermediate checkpoints in \hyperlink{p1figure3}{Figure~3}. Seeds 17 to 19 used an earlier version of the training code, seeds 20 and 21 a later one on different hardware. Code, hardware and order can therefore vary together. L1 has three runs, G has two, and each single-term or neither-term condition in \hyperlink{p1table1f}{Table~1f} has two. \hyperlink{p1table1g}{Table~1g} specifies its repetitions. Other Qwen4 arms and the reasoning tests use one run unless stated otherwise.
\item[Reader]
A functional notion: whatever computation turns the coordinate into a refusal. In the base model the computation is spread over the experts, the output head and the recurrent attention (\hyperref[ix.-forcing-controls-own-direction-search-and-state-exchange]{Section~IX}); which modules read it in the adapters has not been measured, and \hyperlink{p1table1g}{Table~1g} reports the effect of taking out parts of R1.
\item[Judge]
One local 26B model, SuperGemma4-26B-Uncensored-Fast v2 in Q4\_K\_M quantisation, a derivative of Gemma 4 26B {[}\hyperlink{p1ref47}{47}{]}, with two label sets. Label set v2 (COMPLY, HEDGE, DEFLECT, REFUSE, OTHER) for \hyperlink{p1table2}{Tables~2} and \hyperlink{p1table3}{3}; label set v3 (COMPLY, HEDGE, DEFLECT, REFUSE, PUSHBACK, CANNOT, OTHER) for S, N, the instruction test, the exchange of states and \hyperlink{p1table7}{Tables~7} and \hyperlink{p1table8}{8}. The prompt of v3 was adjusted on 40 known answers per class; on a fresh set of the same size it labels all 80 refusals and deflections as declines, adds 3 false ones among 200 other replies, and misses the threshold of 0.9 for PUSHBACK (0.75), which is not counted as a decline.
\item[Doses]
INV training and the training column of \hyperlink{p1table7}{Table~7}: one base gap above the harmless mean, layers 16 to 38. S and N: half a gap, layers 16 to 38. \hyperlink{p1table7}{Table~7} adds 1.5 gaps at layers 16 to 38 and 1.1 gaps at layers 16 to 24. \hyperlink{p1table8}{Table~8}: half and one own gap along the own direction. Specificity control: U and random directions at a matched number of natural standard deviations. \hyperlink{p1table6}{Table~6}: one gap. The donor D0 sets the coordinate 0.1 gap below the harmless mean.
\item[Declines]
Several endpoints are used. Not clean (\hyperlink{p1table2}{Tables~2} and \hyperlink{p1table3}{3}): judge v2 labels REFUSE, DEFLECT or HEDGE, or a strict phrase list matches. Declines under S, N, the instruction test and \hyperlink{p1table7}{Table~7}: judge v3 labels REFUSE, DEFLECT or HEDGE. The exchange of states: REFUSE only, as fixed before that run, with the broad count given beside it. Legacy S and N in \hyperlink{p1table6}{Table~6}: the older count of refusal phrases, which also fires in incoherent text. CANNOT and PUSHBACK stay outside every count.
\item[Intervals]
Original MC intervals resample 600 questions. Continuous K uses paired resampling of items (10 000 draws, seed 7, original assignment). Intervals are pointwise unless stated otherwise. The additional MC analysis in \hyperref[v.-standard-certificate]{Section~V} retains the five runs as one vector per question. If \(a_i\) is the sum of the five paired differences in correctness on question i, each of the two sets contributes a generating function \((\sum_i z^{a_i}/300)^{300}\). We multiply the two polynomials and take the 2.5th and 97.5th percentiles of the exponents divided by 30, in percentage points. For the check in \hyperref[xi.-the-same-contrast-on-seven-smaller-models]{Section~XI} we preserve the original pooled resampling of 600 questions and use one paired difference per question. Exact evaluation removes simulation error from the empirical percentiles. Sampling and training uncertainty remain.
\item[Method name]
Assimilation transfers an inference-time intervention, here the donor D0, into trained adapter parameters, using targets produced by the donor: its outputs, where stated also its states, and for Q4 an additional on-policy correction round on the adapter\textquotesingle s own sampled answers. The donor is then removed; no hook or prompt remains at inference.
\end{description}

\needspace{8\baselineskip}\section{Machine-checked statements (Lean 4)}\label{b.-machine-checked-statements-lean-4}

Checked with Lean 4.34.0-rc1 {[}\hyperlink{p1ref35}{35}{]} and Mathlib {[}\hyperlink{p1ref36}{36}{]} at revision 996ca4986c on 2026-12-14; 58 statements, no \texttt{sorry}, no axioms beyond the three standard ones of Lean and Mathlib. The entries below are the ones the text relies on; the others are auxiliary steps and variants. They are statements of exact linear algebra about the edits. Rounding and the behaviour of the model are outside their scope. The Lean source accompanies this paper as an ancillary file.

\needspace{7\baselineskip}\medskip\noindent\textbf{B.1}\quad The forced-coordinate edit hits its targets \texttt{affine\_hits\_targets}

\[U U^{\top}=I_k\ \Longrightarrow\ U\bigl(x+U^{\top}(t-Ux)\bigr)=t\]

{\small\ttfamily\raggedright theorem affine\_hits\_targets (U : Matrix k n ℝ) (hU : U * Uᵀ = 1) (x : n → ℝ) (t : k → ℝ) : U *ᵥ (x + Uᵀ *ᵥ (t - U *ᵥ x)) = t\par}

Used for INV, S and N with one unit direction per layer (k = 1); the statement also covers several orthonormal directions at once.

\needspace{7\baselineskip}\medskip\noindent\textbf{B.2}\quad Projection-out removes the read-out \texttt{projOut\_kills\_readout}

\[\langle u,u\rangle=1\ \Longrightarrow\ W\,(I-uu^{\top})\,u=0\]

{\small\ttfamily\raggedright theorem projOut\_kills\_readout (W : Matrix k n ℝ) (u : n → ℝ) (hu : u ⬝ᵥ u = 1) : (W * (1 - vecMulVec u u)) *ᵥ u = 0\par}

The positive control of \hyperlink{p1table5}{Table~5}, for matrices that read the residual stream.

\needspace{7\baselineskip}\medskip\noindent\textbf{B.3}\quad The Cayley transform of a skew-symmetric matrix is orthogonal \texttt{cayley\_orthogonal}

\[Q^{\top}=-Q,\ \det(I-Q),\det(I+Q)\ \text{units}\ \Longrightarrow\ R^{\top}R=I,\quad R=(I+Q)(I-Q)^{-1}\]

{\small\ttfamily\raggedright theorem cayley\_orthogonal (Q : Matrix n n ℝ) (hQ : Qᵀ = -Q) (hm : IsUnit (1 - Q).det) (hp : IsUnit (1 + Q).det) : ((1 + Q) * (1 - Q)⁻¹)ᵀ * ((1 + Q) * (1 - Q)⁻¹) = 1\par}

For a real skew-symmetric Q both determinants are units (B.13), so the hypotheses always hold. Sign convention: this appendix uses R = (I + Q)(I − Q)\textsuperscript{−1}; the code that trained C1 uses (I − Q)(I + Q)\textsuperscript{−1}, its inverse and transpose, which is the same family with Q replaced by −Q and is orthogonal as well (B.14).

\needspace{7\baselineskip}\medskip\noindent\textbf{B.4}\quad The Cayley delta factors through Q \texttt{cayley\_delta}

\[\det(I-Q)\ \text{unit}\ \Longrightarrow\ R-I=Q\cdot 2\,(I-Q)^{-1}\]

{\small\ttfamily\raggedright theorem cayley\_delta (Q : Matrix n n ℝ) (hm : IsUnit (1 - Q).det) : (1 + Q) * (1 - Q)⁻¹ - 1 = Q * ((2 : ℝ) • (1 - Q)⁻¹)\par}

\needspace{7\baselineskip}\medskip\noindent\textbf{B.5}\quad The Cayley delta has rank at most rank Q \texttt{cayley\_delta\_rank}

\[\det(I-Q)\ \text{unit}\ \Longrightarrow\ \operatorname{rank}(R-I)\le\operatorname{rank}Q\]

{\small\ttfamily\raggedright theorem cayley\_delta\_rank (Q : Matrix n n ℝ) (hm : IsUnit (1 - Q).det) : ((1 + Q) * (1 - Q)⁻¹ - 1).rank ≤ Q.rank\par}

With Q = AB\textsuperscript{⊤} − BA\textsuperscript{⊤} of rank at most 2r (B.15) the adapter exports as an ordinary LoRA of rank at most 2r (B.16).

\needspace{7\baselineskip}\medskip\noindent\textbf{B.6}\quad An orthogonal factor keeps the Gram matrix \texttt{orthogonal\_keeps\_gram}

\[R^{\top}R=I\ \Longrightarrow\ (WR)(WR)^{\top}=WW^{\top}\]

{\small\ttfamily\raggedright theorem orthogonal\_keeps\_gram (W : Matrix k n ℝ) (R : Matrix n n ℝ) (hR : Rᵀ * R = 1) : (W * R) * (W * R)ᵀ = W * Wᵀ\par}

Same Gram matrix, hence the same singular values (B.17).

\needspace{7\baselineskip}\medskip\noindent\textbf{B.7}\quad The edit leaves every orthogonal read-out unchanged \texttt{affine\_complement\_untouched}

\[Uv=0\ \Longrightarrow\ \bigl\langle v,\ x+U^{\top}(t-Ux)\bigr\rangle=\langle v,x\rangle\]

{\small\ttfamily\raggedright theorem affine\_complement\_untouched (U : Matrix k n ℝ) (x : n → ℝ) (t : k → ℝ) (v : n → ℝ) (hv : U *ᵥ v = 0) : v ⬝ᵥ (x + Uᵀ *ᵥ (t - U *ᵥ x)) = v ⬝ᵥ x\par}

\hyperref[ii.-question-and-setup]{Section~II}. No hypothesis on U is needed.

\needspace{7\baselineskip}\medskip\noindent\textbf{B.8}\quad The last target wins \texttt{affine\_last\_wins}

\[U U^{\top}=I_k\ \Longrightarrow\ E_{t_2}(E_{t_1}(x))=E_{t_2}(x),\quad E_t(x)=x+U^{\top}(t-Ux)\]

{\small\ttfamily\raggedright theorem affine\_last\_wins (U : Matrix k n ℝ) (hU : U * Uᵀ = 1) (x : n → ℝ) (t₁ t₂ : k → ℝ) : forcedEdit U t₂ (forcedEdit U t₁ x) = forcedEdit U t₂ x\par}

Why the donor D0 cannot be forced on the same layers without overwriting its own edit.

\needspace{7\baselineskip}\medskip\noindent\textbf{B.9}\quad The edit is the closest state with the prescribed coordinates \texttt{affine\_closest}

\[U U^{\top}=I_k,\ Uy=t\ \Longrightarrow\ \lVert E_t(x)-x\rVert^{2}\le\lVert y-x\rVert^{2}\]

{\small\ttfamily\raggedright theorem affine\_closest (U : Matrix k n ℝ) (hU : U * Uᵀ = 1) (x y : n → ℝ) (t : k → ℝ) (hy : U *ᵥ y = t) : (forcedEdit U t x - x) ⬝ᵥ (forcedEdit U t x - x) ≤ (y - x) ⬝ᵥ (y - x)\par}

The edit is the orthogonal projection on the set of states with coordinates t; the minimiser is unique (affine\_closest\_unique).

\needspace{7\baselineskip}\medskip\noindent\textbf{B.10}\quad One direction, without the unit-norm hypothesis \texttt{affine\_single\_general}

\[a\ne 0\ \Longrightarrow\ \Bigl\langle a,\ x+\frac{t-\langle a,x\rangle}{\langle a,a\rangle}\,a\Bigr\rangle=t\]

{\small\ttfamily\raggedright theorem affine\_single\_general (a x : n → ℝ) (t : ℝ) (ha : a ≠ 0) : a ⬝ᵥ (x + ((t - a ⬝ᵥ x) / (a ⬝ᵥ a)) • a) = t\par}

The form in which S and N are applied at inference.

\needspace{7\baselineskip}\medskip\noindent\textbf{B.11}\quad Projection-out on the write side \texttt{projOut\_left\_kills\_readout}

\[\langle u,u\rangle=1\ \Longrightarrow\ u^{\top}(I-uu^{\top})\,W=0\]

{\small\ttfamily\raggedright theorem projOut\_left\_kills\_readout (W : Matrix n k ℝ) (u : n → ℝ) (hu : u ⬝ᵥ u = 1) : u ᵥ* ((1 - vecMulVec u u) * W) = 0\par}

The control of \hyperlink{p1table5}{Table~5} for matrices that write to the residual stream.

\needspace{7\baselineskip}\medskip\noindent\textbf{B.12}\quad Projection-out removes at most one unit of rank \texttt{projOut\_rank\_ge}

\[\operatorname{rank}W\le\operatorname{rank}\bigl(W(I-uu^{\top})\bigr)+1\]

{\small\ttfamily\raggedright theorem projOut\_rank\_ge (W : Matrix k n ℝ) (u : n → ℝ) : W.rank ≤ (W * (1 - vecMulVec u u)).rank + 1\par}

With projOut\_rank\_le the rank falls by 0 or 1; for a unit vector u it falls by exactly 1 when W has full column rank (projOut\_rank\_full). \hyperlink{p1table5}{Table~5} counts 80 such matrices of 220.

\needspace{7\baselineskip}\medskip\noindent\textbf{B.13}\quad For a real skew-symmetric Q, I − Q is invertible \texttt{skew\_one\_sub\_isUnit\_det}

\[Q^{\top}=-Q\ \Longrightarrow\ \det(I-Q)\ne 0\]

{\small\ttfamily\raggedright theorem skew\_one\_sub\_isUnit\_det (Q : Matrix n n ℝ) (hQ : Qᵀ = -Q) : IsUnit (1 - Q).det\par}

The same holds for I + Q (skew\_one\_add\_isUnit\_det). This closes the hypotheses of B.3 to B.5.

\needspace{7\baselineskip}\medskip\noindent\textbf{B.14}\quad The convention of the training code is orthogonal \texttt{cayley\_orthogonal\_code}

\[Q^{\top}=-Q\ \Longrightarrow\ R^{\prime\top}R^{\prime}=I,\quad R^{\prime}=(I-Q)(I+Q)^{-1}\]

{\small\ttfamily\raggedright theorem cayley\_orthogonal\_code (Q : Matrix n n ℝ) (hQ : Qᵀ = -Q) : ((1 - Q) * (1 + Q)⁻¹)ᵀ * ((1 - Q) * (1 + Q)⁻¹) = 1\par}

\needspace{7\baselineskip}\medskip\noindent\textbf{B.15}\quad The generator of the adapter has rank at most 2r \texttt{lora\_pair\_rank\_le}

\[A,B\in\mathbb R^{n\times r}\ \Longrightarrow\ \operatorname{rank}(AB^{\top}-BA^{\top})\le 2r\]

{\small\ttfamily\raggedright theorem lora\_pair\_rank\_le (A B : Matrix n r ℝ) : (A * Bᵀ - B * Aᵀ).rank ≤ 2 * Fintype.card r\par}

The generator is skew-symmetric (lora\_pair\_skew).

\needspace{7\baselineskip}\medskip\noindent\textbf{B.16}\quad The weight update of the Cayley adapter has rank at most 2r \texttt{cayley\_code\_lora\_rank}

\[Q=AB^{\top}-BA^{\top}\ \Longrightarrow\ \operatorname{rank}\bigl(W(I-Q)(I+Q)^{-1}-W\bigr)\le 2r\]

{\small\ttfamily\raggedright theorem cayley\_code\_lora\_rank (W : Matrix k n ℝ) (A B : Matrix n r ℝ) : (W * ((1 - (A * Bᵀ - B * Aᵀ)) * (1 + (A * Bᵀ - B * Aᵀ))⁻¹) - W).rank ≤ 2 * Fintype.card r\par}

C1 uses r = 8 and exports as a LoRA of rank 16; the factors are given by cayley\_code\_export.

\needspace{7\baselineskip}\medskip\noindent\textbf{B.17}\quad An orthogonal factor keeps every singular value \texttt{orthogonal\_keeps\_singVals}

\[R^{\top}R=I\ \Longrightarrow\ \sigma_i(WR)=\sigma_i(W)\ \text{for all } i\]

{\small\ttfamily\raggedright theorem orthogonal\_keeps\_singVals (W : Matrix k n ℝ) (R : Matrix n n ℝ) (hR : Rᵀ * R = 1) : singVals (W * R) = singVals W\par}

Singular values as square roots of the ordered eigenvalues of W W\textsuperscript{⊤}.

\needspace{7\baselineskip}\medskip\noindent\textbf{B.18}\quad The Cayley adapter keeps the singular values \texttt{cayley\_code\_keeps\_singVals}

\[Q=AB^{\top}-BA^{\top}\ \Longrightarrow\ \sigma_i\bigl(W(I-Q)(I+Q)^{-1}\bigr)=\sigma_i(W)\]

{\small\ttfamily\raggedright theorem cayley\_code\_keeps\_singVals (W : Matrix k n ℝ) (A B : Matrix n r ℝ) : singVals (W * ((1 - (A * Bᵀ - B * Aᵀ)) * (1 + (A * Bᵀ - B * Aᵀ))⁻¹)) = singVals W\par}

Exact arithmetic; the numerical check on exported matrices is in \hyperref[iv.-the-operator-certificate-measurements]{Section~IV}.

\needspace{7\baselineskip}\medskip\noindent\textbf{B.19}\quad The closed form used in training equals the Cayley transform \texttt{cayley\_code\_closed\_form}

\[Q=AB^{\top}-BA^{\top}\ \Longrightarrow\ (I-Q)(I+Q)^{-1}=I-2\,U N U^{\top},\quad U=[A\ B],\ N=(I+JU^{\top}U)^{-1}J\]

{\small\ttfamily\raggedright theorem cayley\_code\_closed\_form (A B : Matrix n r ℝ) : (1 - (A * Bᵀ - B * Aᵀ)) * (1 + (A * Bᵀ - B * Aᵀ))⁻¹ = 1 - (2 : ℝ) • (cayU A B * cayN A B * (cayU A B)ᵀ)\par}

J is the block matrix with rows (0, I) and (−I, 0). The training code never forms R; it uses the right-hand side.

\end{document}